\pdfoutput=1
\ifdefined\pdfinfoomitdate\pdfinfoomitdate=1\fi
\ifdefined\pdftrailerid\pdftrailerid{}\fi
\documentclass[11pt,a4paper]{suchenl-preprint}
\ifdefined\pdfgentounicode\pdfgentounicode=1\fi
\ifdefined\pdfglyphtounicode\input{glyphtounicode}\fi
\usepackage[T1]{fontenc}
\usepackage{microtype}
\usepackage{placeins}
\usepackage{multirow}
\usepackage{tabularx}
\usepackage{makecell}
\usepackage{xspace}
\xspaceaddexceptions{\%}
\usepackage{pifont}
\usepackage{xcolor}
\usepackage{colortbl}
\usepackage{booktabs}
\usepackage{amsmath,amssymb}
\usepackage{array}
\usepackage{graphicx}
\usepackage{caption}
\usepackage{xfp}
\definecolor{mwink}{HTML}{12161D}\definecolor{mwmuted}{HTML}{6B7585}
\definecolor{mwok}{HTML}{1F9D63}\definecolor{mwbad}{HTML}{D1403A}
\definecolor{mwuniform}{HTML}{8C95A6}\definecolor{mwsource}{HTML}{6F86B8}
\definecolor{mwverifier}{HTML}{2C5DB2}
\newcommand{\armV}{Verified}
\newcommand{\cival}[3]{\mbox{#1\textsubscript{\normalfont\fpeval{#3-#2}}}}
\newcommand{\thresholdends}[3]{\mbox{#1\textsubscript{\normalfont\fpeval{abs(#3-#2)}}}}
\newcommand{\resultcell}[2]{\makecell{#1\\{\scriptsize #2}}}
\newcommand{\cinote}{Gray subscripts give interval length (upper minus lower).}
\newif\ifpaperfloatinline
\newenvironment{paperfloat}[3][!htbp]{%
  \def\paperfloatenv{#2#3}%
  \ifpaperfloatinline
    \begin{minipage}{\linewidth}\captionsetup{type=#2}%
  \else
    \csname\paperfloatenv\endcsname[#1]%
  \fi
}{%
  \ifpaperfloatinline\end{minipage}%
  \else\csname end\paperfloatenv\endcsname\fi
}
\newcommand{\cmark}{\ding{51}}
\newcommand{\xmark}{\ding{55}}

\newcommand{\nGen}{129{,}272\xspace}
\newcommand{\nRel}{80{,}894\xspace}
\newcommand{\nRelK}{81\xspace}

\newcommand{\pRel}{62.6\xspace}

\newcommand{\nSrcRel}{6{,}414\xspace}
\newcommand{\nEmb}{25\xspace}

\newcommand{\nCombo}{11{,}689\xspace}
\newcommand{\nRelCombo}{6{,}396\xspace}

\newcommand{\pRelPerTraj}{12.6\xspace}

\newcommand{\nRelSim}{20{,}030\xspace}
\newcommand{\nRelReal}{60{,}864\xspace}

\newcommand{\nRelHours}{162\xspace}

\newcommand{\nAttempts}{141{,}525\xspace}

\newcommand{\nSuperseded}{5{,}689\xspace}
\newcommand{\nRenderLogged}{141{,}522\xspace}

\newcommand{\nGPUhExact}{4{,}508.6\xspace}
\newcommand{\nGPUhRender}{2{,}349.9\xspace}
\newcommand{\nGPUhVerify}{2{,}158.7\xspace}

\newcommand{\nSPerAtt}{115\xspace}
\newcommand{\nPerGPUh}{17.9\xspace}

\newcommand{\nUnitsPerGPUh}{28.7\xspace}

\newcommand{\pAllChecks}{78.5\xspace}
\newcommand{\pPartial}{21.5\xspace}
\newcommand{\pStrict}{25.9\xspace}

\newcommand{\nFrame}{30{,}914\xspace}
\newcommand{\nFrameRel}{19{,}010\xspace}

\newcommand{\nFrameScored}{30{,}619\xspace}
\newcommand{\genFamilyRows}{%
Scene & 20{,}177 & 10{,}232 & 50.7 & 72 & 45 & 34 & 6 & \textbf{70} & 61 & 1 & 4 & 3 & 25 & 0 \\
Lighting & 20{,}306 & 11{,}253 & 55.4 & 40 & 70 & 57 & 7 & 23 & 34 & 1 & \textbf{45} & 2 & 16 & 2 \\
Material & 20{,}176 & 13{,}290 & 65.9 & 73 & 66 & 59 & 9 & 25 & 37 & 1 & 10 & 3 & \textbf{47} & 0 \\
Distract. & 20{,}204 & 14{,}774 & 73.1 & 73 & 74 & 72 & 11 & 15 & \textbf{61} & 2 & 7 & 10 & 29 & 0 \\
Robot app. & 20{,}070 & 13{,}939 & 69.5 & 72 & 67 & 69 & 15 & 8 & \textbf{48} & 1 & 9 & 22 & 19 & 0 \\
Object & 16{,}650 & 11{,}010 & 66.1 & 72 & 64 & 60 & 16 & 4 & 40 & 4 & \textbf{42} & 2 & 16 & 0 \\
Compositional & 11{,}689 & 6{,}396 & 54.7 & -- & -- & -- & 7 & \textbf{49} & 45 & 1 & 34 & 13 & 24 & 0 \\
\midrule
All & 129{,}272 & 80{,}894 & 62.6 & 67 & 64 & 58 & 10 & 31 & 47 & 1 & 21 & 7 & 25 & 0 \\}
\newcommand{\genCoverageRows}{%
RoboTwin & 15{,}905 & 99.6 & 41.2 \\
RoboCasa & 4{,}125 & 97.2 & 69.8 \\
\midrule
RoboCOIN & 14{,}487 & 76.5 & 0.0 \\
Table30 & 8{,}148 & 69.2 & 50.3 \\
RH20T & 7{,}622 & 73.3 & 0.0 \\
DROID & 4{,}384 & 72.5 & 46.3 \\
OXE-Fractal & 4{,}129 & 79.1 & 57.0 \\
YAM (MolmoAct2) & 4{,}080 & 82.6 & 0.0 \\
AgiBot & 3{,}646 & 81.3 & 0.0 \\
Dexora & 3{,}472 & 49.0 & 0.0 \\
RealSource & 3{,}318 & 69.3 & 50.6 \\
OXE-Bridge & 3{,}142 & 62.9 & 44.2 \\
Galaxea & 2{,}659 & 40.5 & 0.0 \\
RoboMIND 2.0 & 1{,}777 & 85.2 & 0.0 \\
\midrule
Simulated & 20{,}030 & 99.1 & 47.1 \\
Real & 60{,}864 & 71.7 & 19.0 \\
All & 80{,}894 & 78.5 & 25.9 \\}

\newcommand{\nRealDemos}{110}
\newcommand{\nRealVariants}{1{,}481}
\newcommand{\nRealStarts}{10}
\newcommand{\RealRobotResults}{Across the three shifts, mean success rises from 35.6\% with Unverified to 45.0\% with Verified (Table~\ref{tab:real-robot}). Under new lighting the two arms reach 38.3\% and 48.3\%. Changing the background gives Verified its largest advantage over 2D Aug (41.7\% versus 16.7\%). Adding 2D Aug to Verified gives one more success in each shifted setting.}

\newcommand{\ftNov}{99\xspace}
\newcommand{\ftAgree}{70\xspace}
\newcommand{\ftKappa}{0.38\xspace}

\newcommand{\devN}{400\xspace}
\newcommand{\devNgpt}{150\xspace}

\newcommand{\auditNpass}{231\xspace}

\newcommand{\auditGain}{4.5 points (signed change: $-4.5$ points, interval from $-7.5$ to $-1.4$)\xspace}

\newcommand{\auditKappa}{0.52\xspace}
\newcommand{\auditKappaTest}{0.31\xspace}

\newcommand{\nHiddenArm}{981\xspace}
\newcommand{\nRtSrc}{1{,}500\xspace}

\AtBeginEnvironment{table}{\renewcommand{\arraystretch}{1.08}}
\AtBeginEnvironment{table*}{\renewcommand{\arraystretch}{1.08}}
\AtBeginEnvironment{paperfloat}{\renewcommand{\arraystretch}{1.08}}

\usepackage{dblfloatfix}
\title{One Trajectory, Many Worlds}
\preprintsubtitle{Scaling Robot Video-Action Data with \mbox{Quality-Aware Generative Re-Rendering}}
\preprintdate{27 December 2026}
\preprintshorttitle{One Trajectory, Many Worlds}
\preprintlabel{ManyWorlds}
\preprintmark
\author{%
  {\sffamily\fontsize{9.55}{12.8}\selectfont\color{scink}%
  {\bfseries Yuzhuo Chen$^{1,\dagger}$\quad Xinyu Wang$^{2,\dagger}$\quad Huafeng Shi$^{3,\dagger,\star,\ddagger}$\quad Haoqin Hong$^{1,4,\dagger}$\quad Jiahang Tu$^{5}$\quad Yucheng Wang$^{6}$}\\[2.2pt]
  {\bfseries Shujuan Li$^{2}$\quad Zhiyuan Song$^{2,7}$\quad Teng Xi$^{3}$\quad Guoxin Zhang$^{3}$\quad Zehua Ma$^{1,\star}$\quad Weiming Zhang$^{1}$}}\\[4.8pt]
  {\sffamily\fontsize{7.75}{10.35}\selectfont\color{scmuted}%
  $^{1}$University of Science and Technology of China\hspace{0.7em}$^{2}$Tsinghua University\hspace{0.7em}$^{3}$Independent Researcher\hspace{0.7em}$^{4}$City University of Hong Kong\\
  $^{5}$Zhejiang University\hspace{0.7em}$^{6}$The Hong Kong University of Science and Technology\hspace{0.7em}$^{7}$Harbin Institute of Technology}%
}
\preprintroles{$^{\dagger}$Co-first authors\qquad $^{\star}$Co-corresponding authors\qquad $^{\ddagger}$Project leader}

\abstract{%
Can one recorded grasp teach a robot to pick up a bottle in many kitchens? A video generator can change the lighting yet show the bottle rising before the fingers close. \textbf{ManyWorlds} keeps the recorded actions as labels. We check that the edit took effect and compare visible robot and object tracks at corresponding times in the source and edited videos. In a human audit, screening reduced the estimated share of action-incompatible videos from 23.9\% to 3.3\%. With equal numbers of variants per demonstration from the same pool, mean RoboTwin success rose from 29.2\% with random selection to 38.3\% with screening. Screening also helped under three visual shifts on a real robot. Screened videos outperformed our strongest 2D augmentation on two of four RoboTwin tasks. We release \nRel video-action pairs across \nEmb embodiments.%
}

\preprintlinks{%
  \linkchip{\faGlobe}{Project Page}{https://suchenl.github.io/ManyWorlds/}\hspace{0.45em}%
  \linkchip{\faGithub}{Code}{https://github.com/Suchenl/ManyWorlds}\hspace{0.45em}%
  \linkchip{\faDatabase}{Dataset (HF)}{https://huggingface.co/datasets/Suchenl/ManyWorlds-81K}\hspace{0.45em}%
  \linkchip{\faDatabase}{Dataset (ModelScope)}{https://modelscope.cn/datasets/suchenl/ManyWorlds-81K}%
}
\preprintmetrics{%
  \metric[scaccent]{23.9\%\,$\rightarrow$\,3.3\%}{action-incompatible videos after screening}%
  \hfill\metric{29.2\%\,$\rightarrow$\,38.3\%}{mean RoboTwin success across six settings}%
  \hfill\metric{80{,}894}{released video-action pairs across 25 embodiments}%
}
\preprintteaser{\begin{center}
\includegraphics[width=0.90\textwidth]{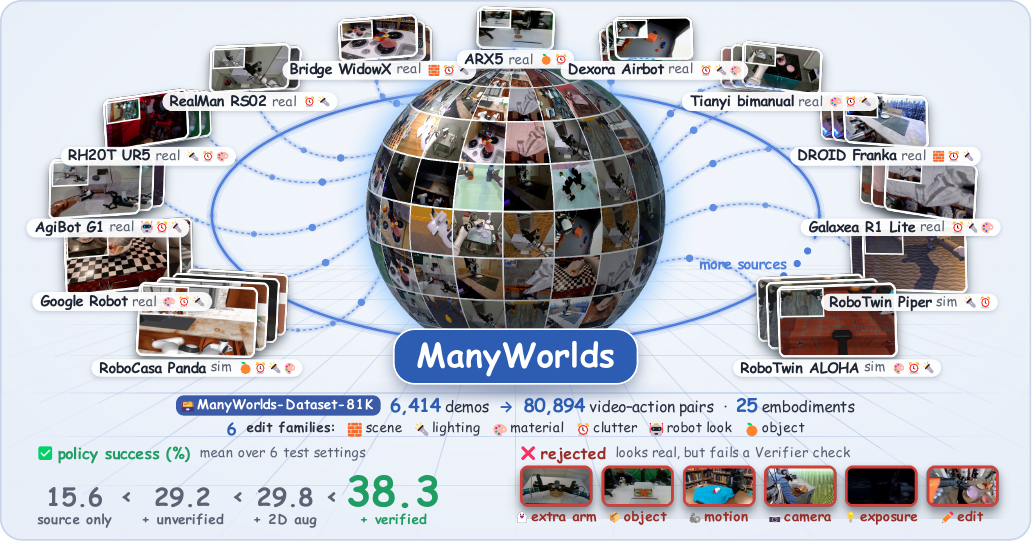}
\captionsetup{hypcap=false}
\captionof{figure}{\textbf{One trajectory, many worlds.} Each stack pairs a recorded demonstration (inset) with edits that preserve its actions. Icons identify the edit families. The globe shows accepted videos from the source collections around the ring. Realistic videos can still fail verification (bottom right, Table~\ref{tab:verifier}). Bottom left: mean RoboTwin success across six settings for four ways of training with the same actions (Table~\ref{tab:policy-main}).}
\label{fig:teaser}
\end{center}
}
\begin{document}
\maketitle
\clearpage
\pdfbookmark[1]{Contents}{mw.contents}
\phantomsection\section*{Contents}\label{mw:contents}
\noindent\textbf{Reader's guide.}
Follow the bottle from a \hyperref[fig:temporal]{mistimed lift} to \hyperref[fig:bottle-futures]{three possible futures} in the same kitchen. For policy results, jump to the \hyperref[sec:main-results]{RoboTwin} or \hyperref[sec:real-robot]{real-robot} experiments.

\begingroup
\definecolor{guideblue}{HTML}{1E5686}
\newcommand{\guideentry}[2]{%
  \par\bigskip
  \noindent\makebox[2em][l]{\hyperref[#1]{\textcolor{guideblue}{\textbf{\ref*{#1}}}}}%
  \hyperref[#1]{\textcolor{guideblue}{\textbf{\nameref*{#1}}}}%
  \,{\color{scmuted}\dotfill}\,\pageref{#1}\\*
  \hspace*{2em}{\color{scbody}#2}\par
}
\newcommand{\guidejump}[2]{\hyperref[#1]{\ref*{#1}~#2}}
\newcommand{\guidemore}[1]{\noindent\hspace*{2em}{\small\sffamily #1}\par}
\newcommand{\guideback}[2]{%
  \par\medskip\noindent\hyperref[#1]{\textcolor{guideblue}{\textbf{#2}}}%
  \,{\color{scmuted}\dotfill}\,\pageref{#1}\par
}
\guideentry{sec:intro}{Can one recorded grasp teach a robot to pick up a bottle in many kitchens?}
\guideentry{sec:motivation}{Why can a convincing edit still give a policy the wrong action label?}
\guideentry{sec:exploration}{What does the generator need to see, and how should we choose among models?}
\guidemore{\guidejump{sec:motivation-inputs}{Input video}\qquad\guidejump{sec:motivation-generators}{Generator choice}\qquad\guidejump{sec:pilot-lessons}{Design decisions}}
\guideentry{sec:related}{How do existing approaches vary the scene and check the resulting demonstrations?}
\guideentry{sec:problem}{What makes one edit usable, a dataset useful, and a policy worth training?}
\guidemore{\guidejump{sec:sample-quality}{Sample quality}\qquad\guidejump{sec:set-quality}{Dataset coverage}\qquad\guidejump{sec:policy-utility}{Learning and economic utility}}
\guideentry{sec:pipeline}{How do we generate variants of a demonstration and decide which ones to keep?}
\guidemore{\guidejump{sec:evidence}{Evidence}\qquad\guidejump{sec:planning}{Requests}\qquad\guidejump{sec:rerender}{Generation}\qquad\guidejump{sec:metrics}{Verification}}
\guideentry{sec:dataset}{How did \nSrcRel demonstrations yield \nRel video-action pairs across \nEmb embodiments?}
\guideentry{sec:experiments}{Does screening help a policy learn when we hold the number of added videos fixed?}
\guidemore{\guidejump{sec:exp-setup}{Setup}\qquad\guidejump{sec:main-results}{RoboTwin}\qquad\guidejump{sec:real-robot}{Real robot}\qquad\guidejump{sec:verifier}{Video audits}}
\guidemore{\guidejump{sec:generator-choice}{Generators}\qquad\guidejump{sec:mechanisms}{Checks and timing}\qquad\guidejump{sec:utility}{Quality and coverage}\qquad\guidejump{sec:mix}{Learning and cost}}
\guideentry{sec:discussion}{Can we predict when generated videos will help a policy on a new task?}
\guideentry{sec:conclusion}{What did screening achieve with the same actions and the same number of videos?}
\guideentry{sec:limitations}{Which results depend on the task, the camera, or access to a complete recording?}
\guideentry{sec:future}{If the robot chooses a different action, can a model predict how the bottle responds?}
\guideback{mw:references}{References}
\guideback{mw:appendix}{Appendix}
\guidemore{\guidejump{app:edit-design}{Verifier}\quad\guidejump{app:dataset}{Data}\quad\guidejump{app:audits}{Audits}\quad\guidejump{app:policy-root}{Policies}\quad\guidejump{app:checks}{Ablations}\quad\guidejump{app:generators}{Generators}}
\endgroup

\clearpage
\section{Introduction}
\label{sec:intro}

As we scale up robot learning, does every new setting require a new demonstration? Consider a robot that picks up a bottle in a kitchen. Move the bottle to the other end of the counter and the robot has to reach somewhere else. Turn on a light or change the color of the cabinets and the same reach may still work. Yet the policy has to recognize where the bottle is and when to close the gripper in each of these unfamiliar views. The camera records just one of the many kitchens in which this grasp could have worked. We ask how to turn those other views into training examples while keeping every recorded action fixed (Fig.~\ref{fig:teaser}).

To give a policy more varied observations, we can collect demonstrations across robots and environments~\cite{openx2023,khazatsky2024droid,hou2025robomind2} or randomize a simulator and record new trajectories~\cite{nasiriany2024robocasa,chen2025robotwin2}. Once we have a recording, we can edit individual frames~\cite{yu2023rosie,chen2023genaug} or replace the background~\cite{teoh2024greenaug,yuan2025roboengine}. Video generators can redraw the entire interaction~\cite{kim2026reshoot,liu2025robotransfer,huang2026roborender}, down to the surface the hand reaches across and the bottle it touches. The generator can also change how the hand moves. A generated grasp can look natural from start to finish even if the fingers close a few frames too soon. At the instant the training label tells the policy to close the gripper, the image may already show the bottle held firmly between the fingers.

Judging an edit by how real it looks can steer us toward a different generator. In a pilot, we tested four systems on the same 200 RoboCasa edit requests. Each system used its native inputs. We ranked the systems by how much their edits raised the score of a classifier trained to distinguish real from simulated footage. We then asked how often each system both preserved the motion and made the requested change. The two rankings were exact opposites (Fig.~\ref{fig:generator-tradeoff}). Our local version of RoboTransfer gained the most, yet only 13\% of its outputs passed both pilot checks. MiniMax-H3 with 40 steps gained the least and passed both checks on 63\% of requests.

The demonstration itself gives us a way to check each new video. The actions supply the labels. The video shows how the world responded. Rendering the robot from its actions can show where the fingers went, but we need the recording to see whether the bottle went with them. In \textbf{ManyWorlds}, we give a frozen video generator the recording and a request to change its appearance. We compare visible robot and object tracks at corresponding times in the two videos and separately check whether the requested change took effect. Each passing edit inherits the recorded actions. A hand can still hide the instant of contact.

When are these edits good enough for robot learning? A generator could produce hundreds of valid edits of well-lit scenes and fail on every grasp in the dark. We therefore ask which demonstrations gain new views and what the policy learns from the views we keep. We hold the video pool and training schedule fixed. For each demonstration, one policy sees the variants that pass screening. The other sees just as many variants drawn at random. To decide whether the gains justify the cost, we also need to know where the robot will work and what else the same budget could buy. A fair comparison would include what we spend to generate and check even the videos we discard. We make four contributions.
\begin{itemize}
\item We define criteria at three levels. We ask whether a video shows the requested change and still fits its action labels, which demonstrations gain usable variants in each setting, and how much a policy gains over an alternative at a given budget (Sec.~\ref{sec:problem}).
\item We develop a method that uses the source video to plan and verify edits, checking motion and timing against the recording and visual changes against the request (Fig.~\ref{fig:pipeline}).
\item We release \nRel video-action pairs across \nEmb embodiments, with source-frame indices, edit requests and per-pair verification records (Fig.~\ref{fig:dataset}, App.~\ref{app:format}).
\item We find that mean RoboTwin success rises from 29.2\% with random selection to 38.3\% with screening (Table~\ref{tab:policy-main}). Screened videos beat our strongest 2D augmentation on two of four tasks (Table~\ref{tab:task-utility}). On a real robot, screening improves mean success under changes in lighting, background and nearby objects (Table~\ref{tab:real-robot}).
\end{itemize}

\clearpage
\section{Motivation}
\label{sec:motivation}

Consider the two demonstrations in the lighting row of Fig.~\ref{fig:family-pipelines}. On the left, the generator turns day into night and casts a pool of light on the work surface. On the right, we asked for a slight tint. The result looks just like the original. Even if the arm follows its path perfectly, this copy gives the policy no new example of the requested lighting.

\par\medskip
\begingroup
\paperfloatinlinetrue
\noindent%
\begin{paperfloat}[!t]{figure}{}
\centering
\includegraphics[width=\textwidth]{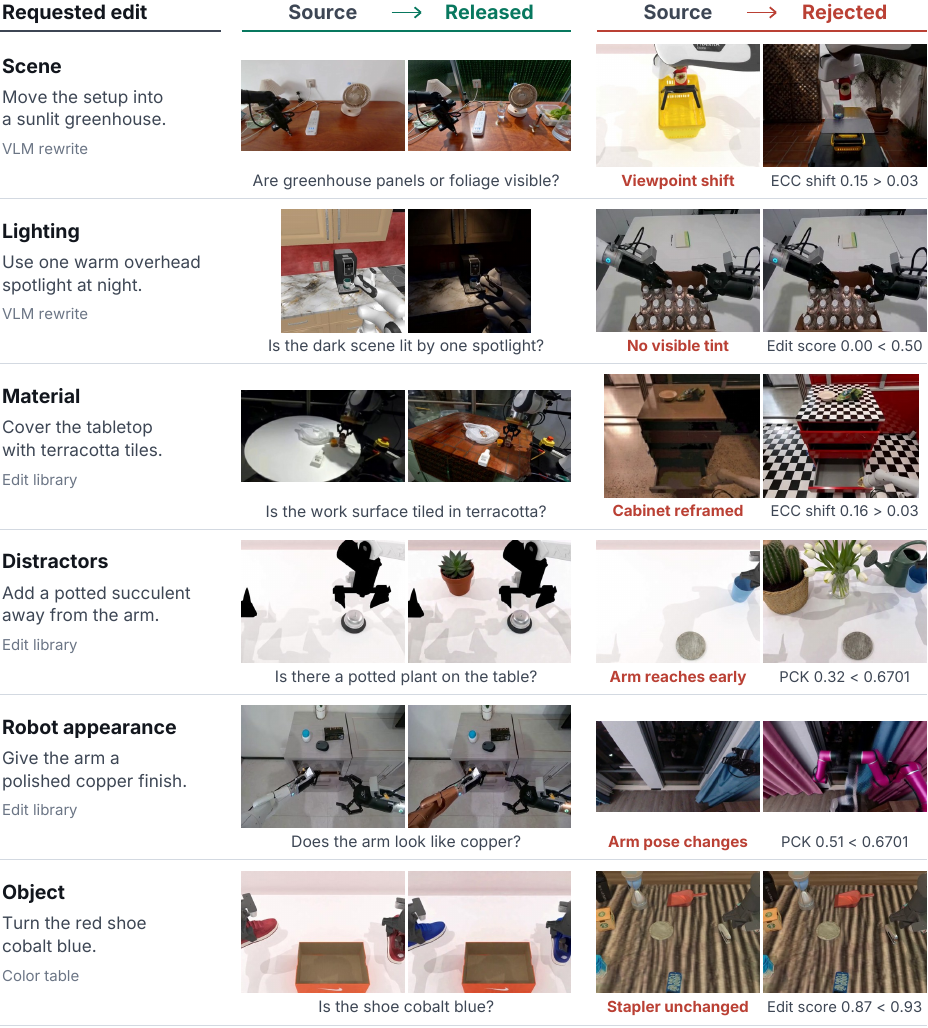}
\caption{\textbf{A visible edit can still change the viewpoint or robot motion.} Each row shows two different source videos with their time-aligned H3-turbo renders. The abbreviated request and question apply only to the released pair. The right pair shows one failed check. The early reach also fails the robot warp check ($24.7>20$). Tables~\ref{tab:thresholds} and~\ref{tab:family-gate} give thresholds and release rates.}
\label{fig:family-pipelines}
\end{paperfloat}
\par
\endgroup
\medskip

A visible change can also spoil the demonstration. In the rejected scene edit, the generator redraws the background from a new viewpoint. The reach shifts in the image. We release videos for 34\% of strong scene requests and 40\% of mild lighting requests (Fig.~\ref{fig:dataset}).

\begin{figure}[t]
\centering
\includegraphics[width=\textwidth]{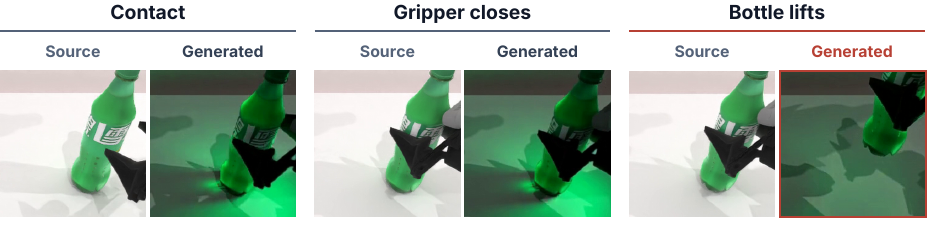}
\caption{\textbf{Plausible frames, wrong interaction.} A lighting edit of a bimanual bottle pick at three source events and the time-aligned generated frames. Every frame looks realistic, but the bottle is already lifted when the source only begins to lift it; the Verifier rejects it on the robot-motion check.}
\label{fig:temporal}
\end{figure}

The camera can stay fixed while the bottle moves too soon. In Fig.~\ref{fig:temporal}, the edited bottle is already in the air when the source bottle begins to lift. We reject this video on the robot-motion check. Section~\ref{sec:mechanisms} examines smaller shifts that survive screening.

\begin{figure}[t]
\centering
\includegraphics[width=\textwidth]{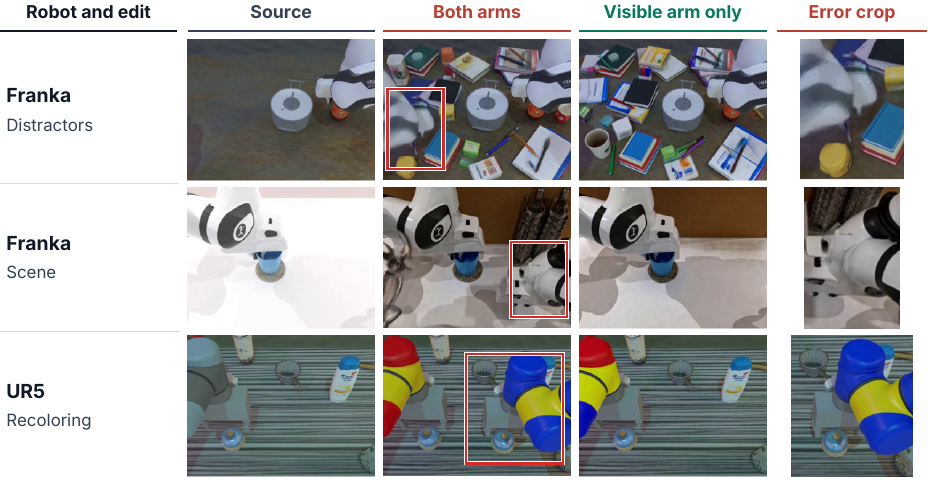}
\caption{\textbf{Describing an unseen arm can make it appear in the video.} Each row compares two prompts for the same RoboTwin edit and seed. Red boxes mark extra structure in the both-arm render, enlarged at right. Ghost arms appeared in 4 of 5 cases with both arms described and 1 of 5 with only the visible arm described. These cases illustrate the failure mechanism. They do not estimate its frequency.}
\label{fig:ghost-arm}
\end{figure}

\Needspace{5\baselineskip}
A side camera may see only one arm of a bimanual robot. Describing both arms can prompt the model to draw the hidden arm in the image. With seeds matched, we saw extra arms in four of five cases when we described both arms and in one when we described only visible parts (Fig.~\ref{fig:ghost-arm}). We therefore describe only visible parts and check for extra ones.

\section{Exploration}
\label{sec:exploration}

We ran two pilots before fixing the screening rule. We varied the input to one model, then compared four generators on a separate set of shared requests.

\subsection{What Does the Generator Need to See?}
\label{sec:motivation-inputs}

From the recorded trajectory and camera calibration, we rendered the robot alone using forward kinematics (FK). MiniMax-H3~\cite{minimaxh3} received this render or the original RGB video with the same edit request. In both cases we kept the action sequence separate as labels.

\begin{figure}[!ht]
\centering
\includegraphics[width=\linewidth]{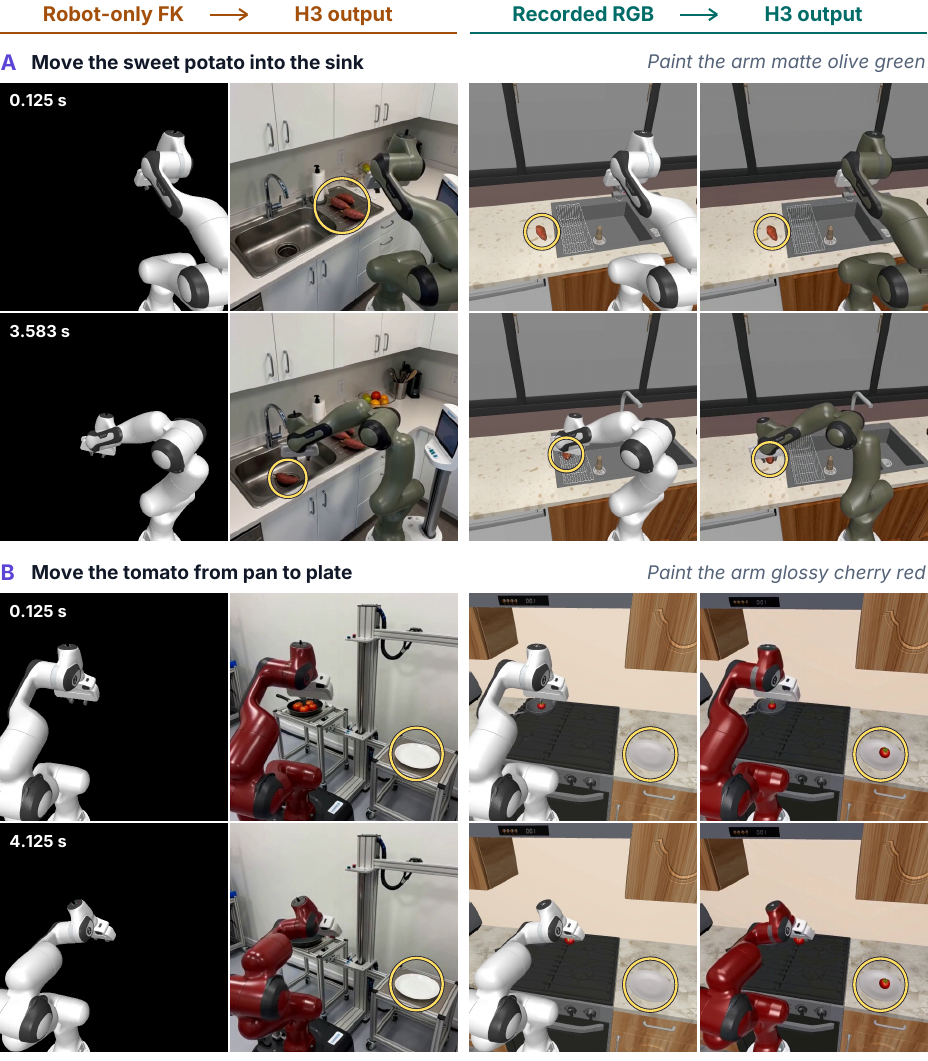}
\caption{\textbf{The arm motion leaves the object state ambiguous.} Each arrow pairs an input with its MiniMax-H3 output at the same video time (40 steps, seed 42). Both routes describe the same task and edit (\emph{italics}, shortened). The prompt identifies the input as a robot render or a full scene. Circles mark the sweet potatoes in A and the plate in B. We selected these RoboCasa clips for visible object errors. They come from a different experiment than the 180 pairs in Table~\ref{tab:conditioning-route}.}
\label{fig:input-routes}
\end{figure}

With FK, H3 sometimes drew misplaced arms or fingers that appeared to pass through objects. We did not measure 3D penetration. The pilot rule accepted 5 of 180 FK outputs and 128 of 180 RGB outputs (Table~\ref{tab:conditioning-route}). Figure~\ref{fig:input-routes} shows a separate arm recoloring pilot on RoboCasa.

\clearpage

In Fig.~\ref{fig:input-routes}A, the recorded clip starts with one sweet potato to the left of the sink. From the robot alone, H3 draws several to its right. By the time the recorded gripper lifts the sweet potato, one already lies in the generated sink. With RGB as input, the generated gripper still holds the sweet potato above the counter at that same instant.

Consider the plate in Fig.~\ref{fig:input-routes}B. The RGB edit already shows a tomato on the plate while the original one is still in the pan. Checking the arm alone would miss the extra tomato. ManyWorlds therefore keeps the source video, compares object paths and checks for signs of premature progress at the start of the clip. Section~\ref{sec:future} asks what the model would have to predict if we stopped the video before contact and changed the next action.

\clearpage
\subsection{Choosing a Video Generator}
\label{sec:motivation-generators}

Which generator would we choose if we cared only about making simulated footage look real? We tested four systems on 200 RoboCasa requests. In Fig.~\ref{fig:qual-compare}B, the same request for checkerboard tiles and red lacquer illustrates two pitfalls. Cosmos-Transfer2.5 misses the requested edit. Wan2.1-VACE changes the appearance but fails the motion check.

\begin{figure}[!htbp]
\centering
\includegraphics[width=\textwidth]{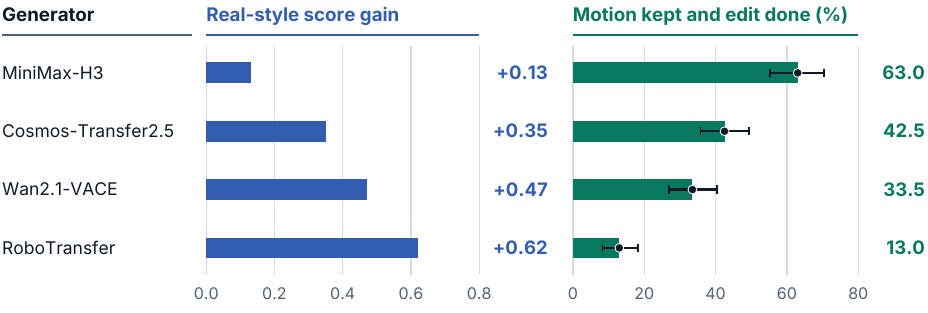}
\caption{\textbf{The two rankings reverse.} Each row shows one system in the 200-request pilot. The left panel measures the change in a classifier score for real versus simulated footage. The right panel shows the share passing both preservation and edit checks under the pilot rule. Whiskers give 95\% bootstrap intervals over source trajectories. Each system used its native inputs.}
\label{fig:generator-tradeoff}
\end{figure}

Figure~\ref{fig:generator-tradeoff} shows why the choice of criterion matters. RoboTransfer gained the most on a classifier of real versus simulated footage. Cosmos-Transfer2.5 preserved motion most often. MiniMax-H3 most often preserved motion \emph{and} completed the edit. Section~\ref{sec:generator-choice} reports the component scores and the cost of switching to four-step H3-turbo.

\begin{paperfloat}[t]{figure}{}
\centering
\includegraphics[width=\textwidth]{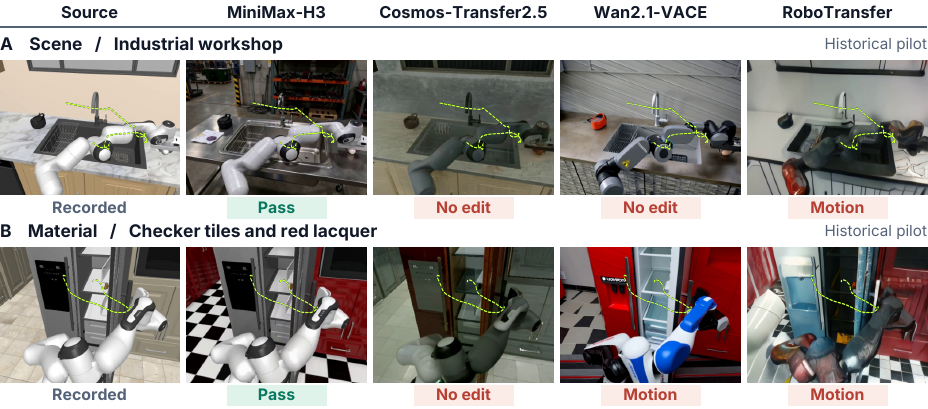}
\caption{\textbf{Each row shows four generators for one source and request.} The dashed curve traces the recorded end-effector path. Each system uses its native inputs. The labels report a historical pilot that used different checks from the final release rule. \emph{Pass} means that the camera, robot keypoints and object passed preservation checks and the edit scored $p_{\mathrm{edit}}\ge0.5$. \emph{No edit} and \emph{Motion} identify the first failed check. We selected these requests to illustrate failures. They do not estimate how often each system fails.}
\label{fig:qual-compare}
\end{paperfloat}

\subsection{What Did the Pilots Tell Us?}
\label{sec:pilot-lessons}
We keep the source video because it shows how the object responds to the hand. H3 passed both checks most often, yet it could still miss an edit or change the grasp. We therefore compare each output with both the source video and the edit request (Sec.~\ref{sec:metrics}).

\clearpage
\section{Related Work}
\label{sec:related}
\begin{table}[!ht]
\centering
\caption{\textbf{Inputs and selection criteria for robot data augmentation.} S/R: simulated or real source; FT: robot-specific fine-tuning; MV: joint multi-view generation; P+E QC: source-relative preservation and edit-completion checks; --: not reported, not verified here, or not applicable. All methods listed here either edit the source footage or use it to guide generation.}
\label{tab:method-compare}
\footnotesize
\setlength{\tabcolsep}{4pt}
\renewcommand{\arraystretch}{1.10}
\begin{tabularx}{\textwidth}{@{}>{\raggedright\arraybackslash}p{0.235\textwidth} >{\raggedright\arraybackslash}X >{\centering\arraybackslash}p{0.065\textwidth} >{\centering\arraybackslash}p{0.055\textwidth} >{\centering\arraybackslash}p{0.07\textwidth} >{\raggedright\arraybackslash}p{0.125\textwidth}@{}}
\toprule
\rowcolor{scpaper}
\textbf{Method} & \textbf{Input evidence} & \textbf{Source} & \textbf{FT} & \textbf{MV} & \textbf{Selection} \\
\midrule
\rowcolor{scpaper}\multicolumn{6}{@{}l}{\emph{Image-space / frame-level augmentation}} \\
ROSIE~\cite{yu2023rosie} & Images + text & R & -- & -- & -- \\
GenAug~\cite{chen2023genaug} & Images + text & R & -- & -- & -- \\
GreenAug~\cite{teoh2024greenaug} & Green-screen frames & R & -- & -- & -- \\
RoboEngine~\cite{yuan2025roboengine} & Segmented frames + text & R & -- & -- & -- \\
RoboAug~\cite{wang2026roboaug} & RGB-D + keyframe & R & -- & -- & -- \\
\midrule
\rowcolor{scpaper}\multicolumn{6}{@{}l}{\emph{Robot video re-rendering}} \\
ReShoot~\cite{kim2026reshoot} & Edges + text & S/R & -- & Yes & -- \\
RoboTransfer~\cite{liu2025robotransfer} & Reference + depth/normal & S/R & Yes & Yes & -- \\
RoboRender~\cite{huang2026roborender} & Depth + mask + text & S & Yes & Yes & -- \\
SRS~\cite{hui2026seeingrealism} & Simulation + depth + caption & S & -- & -- & Coreset \\
AnchorDream~\cite{ye2026anchordream} & Four views + EE path & S & Yes & Yes & -- \\
RoboDream~\cite{ye2026robodream} & Compositional synthesis & -- & -- & -- & -- \\
\midrule
\rowcolor{scpaper}\multicolumn{6}{@{}l}{\emph{General controllable video backbones}} \\
VACE~\cite{jiang2025vace} & Source video + text & S/R & No & No & -- \\
Wan-Animate~\cite{cheng2025wananimate} & Source video + reference & S/R & No & No & -- \\
Kling-Omni~\cite{klingomni2025} & Source video + text & S/R & No & No & -- \\
\mbox{Cosmos-Transfer2.5}~\cite{cosmostransfer25} & Source video + control maps & S/R & No & No & -- \\
MiniMax-H3~\cite{minimaxh3} & Source video + text & S/R & No & No & -- \\
\midrule
\rowcolor{scaccentsoft}
\textbf{ManyWorlds} & RGB video + edit text & S/R & No & No & \textbf{P+E QC} \\
\bottomrule
\end{tabularx}
\end{table}

\paragraph{Robot video re-rendering.}
Table~\ref{tab:method-compare} compares conditioning inputs. ReShoot randomizes visual domains, RoboTransfer conditions on geometry, and RoboRender targets visual transfer from simulation~\cite{kim2026reshoot,liu2025robotransfer,huang2026roborender}. Seeing Realism from Simulation selects source demonstrations for transfer~\cite{hui2026seeingrealism}. AnchorDream and RoboDream explore embodiment-aware and compositional synthesis~\cite{ye2026anchordream,ye2026robodream}. General generators~\cite{minimaxh3,wan2025,klingomni2025} and controllable models~\cite{jiang2025vace,cheng2025wananimate,cosmostransfer25} accept different inputs. We compare each output with its source at matched times and check the edit separately.

\paragraph{Visual augmentation.}
Frame editing and background replacement expand the range of observations paired with a demonstration~\cite{yu2023rosie,chen2023genaug,teoh2024greenaug}. Other approaches generate scene variants using reconstruction~\cite{yuan2025roboengine} or annotations on a keyframe~\cite{wang2026roboaug}. Generative editing also supports scene augmentation for driving~\cite{tu2025driveditfit}. When we let a model redraw both the robot and the scene throughout a video, we also have to check their relative motion during the interaction.

\paragraph{World models and supervision.}
Robot video models can synthesize training data~\cite{jang2025dreamgen,chen2026craft,lang2026vag} or predict futures given actions or instructions~\cite{zhou2026tau0wm,zhang2026qwenrobotworld}. Recent designs use robot factors, expert mixtures, or skeleton conditioning~\cite{kim2026rofacto,ma2026lingbot,wu2026oscar}. Other work studies physical reconstruction and causal reasoning~\cite{hong2026pidg,lu2026tokenpredictors} or generates touch signals~\cite{tu2025texttoucher,tu2026unitac}. Evaluation ranges from distributional similarity and plausibility~\cite{unterthiner2018fvd,bansal2025videophy2} to embodied dynamics~\cite{liu2026kinebench,jiang2026robowmbench,fan2026wowwoval} and generated-video detection~\cite{deng2026rbench,ma2026aigvdbench}. Action recovery offers another test~\cite{deng2026video2robo,kim2026robocurate,lin2026phyground}. RoboCurate, for instance, evaluates inferred actions in simulation~\cite{kim2026robocurate}. We know each action and ask whether it still fits the edited video.

\section{Problem Formulation}
\label{sec:problem}

When is a video generator \emph{good enough} for robot learning? A convincing grasp can carry the wrong labels. A thousand correct grasps can all show the same kitchen. We ask what each edit preserves, which variations survive screening and what the policy learns.

\subsection{Sample Quality}
\label{sec:sample-quality}
A demonstration $\tau=(V_{1:T},a_{1:T},x_{1:T})$ contains RGB observations, actions and any available robot or object state at source times $t=1,\ldots,T$. An admissible edit $e$ changes appearance while preserving reachability, grasp affordances and the task goal. The generator renders $\hat V^{(k)}=G(V,e,\xi_k)$ with seed $\xi_k$. We keep $a_{1:T}$ fixed.

A successful edit must preserve the interaction at the time of each action ($\mathcal P$) and complete the requested change ($\mathcal E$). For a candidate $\hat V$ the joint target is
\begin{equation}
\label{eq:fixed-action}
  \mathcal P(\hat V;V,a)\land\mathcal E(\hat V;V,e).
\end{equation}
An early lift violates $\mathcal P$. A copy violates $\mathcal E$. Table~\ref{tab:sample-quality} separates six ways to examine the same clip. For example, the fingers can close at exactly the right time and still pass through the bottle.

\par\medskip
\noindent\begin{minipage}{\linewidth}
\captionsetup{type=table}
\caption{\textbf{Six questions about one edit.} The request changes the lighting over a bottle. Above the divider we give examples of release checks. Below it we ask what those checks can miss. We audit event timing, contact and physical plausibility separately (Apps.~\ref{app:metrics} and~\ref{app:temporal}).}
\label{tab:sample-quality}
\small
\setlength{\tabcolsep}{5pt}
\renewcommand{\arraystretch}{1.12}
\begin{tabularx}{\linewidth}{@{}>{\raggedright\arraybackslash}p{.222\linewidth}>{\raggedright\arraybackslash}p{.331\linewidth}>{\raggedright\arraybackslash}X@{}}
\toprule
\rowcolor{scpaper}
\textbf{Property} & \textbf{What to look for} & \textbf{What we can measure} \\
\midrule
\textbf{Visual fidelity} & Do the hand and its shadows look natural under the new light? & We check exposure and look for extra robot parts. These checks cover only some visible defects. \\
\addlinespace[5pt]
\textbf{Instruction following} & Did a single overhead light replace the daylight? & We compare the two views and ask whether the requested light is visible in the edit. \\
\addlinespace[5pt]
\textbf{Action consistency} & Does the recorded reach still bring the fingers to the bottle? & We compare camera alignment and the paths of visible robot keypoints and objects against the source. \\
\arrayrulecolor{scrule}\midrule\arrayrulecolor{black}
\textbf{Temporal consistency} & Do closure and lift occur at the recorded times? & We estimate motion lag around events. Smooth motion can start early even if the whole clip has zero lag. \\
\addlinespace[5pt]
\textbf{Contact consistency} & Does the bottle move with the fingers until they let go? & We track relative motion where visible. The fingers can hide the instant of first contact. \\
\addlinespace[5pt]
\textbf{Physical consistency} & Does the bottle rest on the table without sinking into it or floating above it? & We check for changes in shape and drift at rest. A single view leaves depth and contact forces uncertain. \\
\bottomrule
\end{tabularx}
\end{minipage}\par\medskip

We estimate both conditions with the checks in Sec.~\ref{sec:metrics}. With up to $K$ attempts per new request, we select the first candidate that passes all applicable checks.
\begin{equation}
\label{eq:first-pass}
k^\star=\min\{1\le k\le K:\hat{\mathcal P}_k\land\hat{\mathcal E}_k\}.
\end{equation}
If no attempt passes, we release nothing. Otherwise we release $(\hat V^\star,a_{1:T})$ with $\hat V^\star=\hat V^{(k^\star)}$. We call this pair \emph{verified}. We record gaps in the evidence. For example, when the hand hides the bottle, a passing pair can still have an unresolved contact time.

\clearpage
\suppressfloats[t]
\subsection{Dataset Quality and Coverage}
\label{sec:set-quality}
Suppose we keep only brightly lit grasps. Each may meet both conditions, yet a policy intended for dim kitchens loses the examples it needs. In a fixed pool, $S$ indicates selection. As a proxy for Eq.~\eqref{eq:fixed-action}, we set $H=1$ when a reviewer judges the actions compatible and the edit complete. We measure precision and recall against this joint judgment.
\begin{equation}
\label{eq:selection-quality}
  \mathrm{Precision}=\Pr(H=1\mid S=1),\qquad
  \mathrm{Recall}=\Pr(S=1\mid H=1).
\end{equation}
For a given budget, specify how precise selection must be and what fraction of demonstrations must gain a variant in each target condition. Both criteria must hold. Counting each source once per condition keeps repeated views of one grasp from hiding gaps in coverage.

\subsection{Learning and Economic Utility}
\label{sec:policy-utility}

Fix the learner and training schedule. Let $J_w(\mathcal D)$ be expected success after training on $\mathcal D$, averaging over training seeds and a target distribution $w$ of tasks and conditions. We define \emph{learning utility} as the gain in success probability relative to an alternative training set $\mathcal D_0$.
\begin{equation}
\label{eq:learning-utility}
  \Delta_w=J_w(\mathcal D)-J_w(\mathcal D_0).
\end{equation}
A decision requires a target mix $w$, a feasible alternative and a minimum worthwhile gain $\epsilon>0$, chosen in advance. To test selection, we match variant counts per source. For \emph{economic utility}, we ask whether $\Delta_w\geq\epsilon$ when both methods face the same total budget for collection, generation, failed attempts, verification and training. Section~\ref{sec:mix} examines how much extra spending the observed gains could justify for a given task mix.

\section{Method}
\label{sec:pipeline}
\begin{figure*}[t]
\centering
\includegraphics[width=\textwidth]{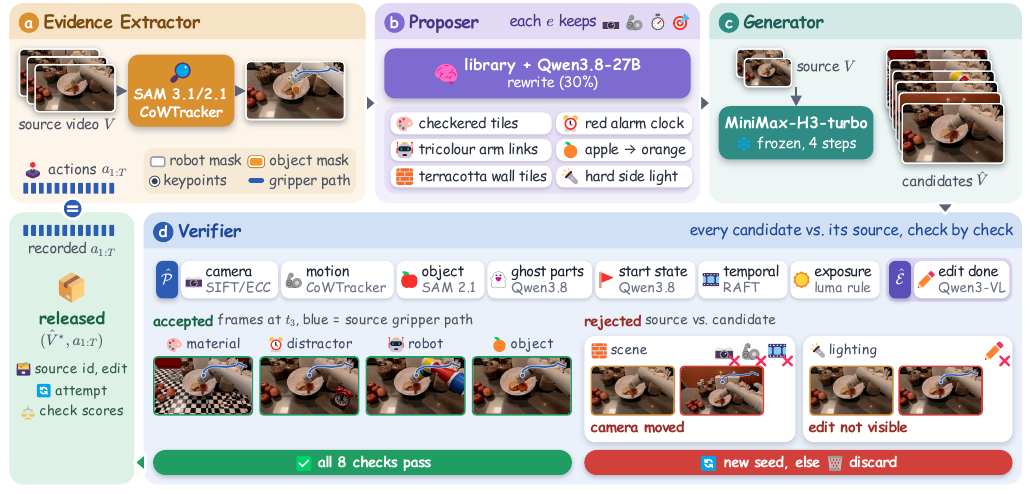}
\caption{\textbf{ManyWorlds releases a re-rendering only if every applicable check against its source passes.} A real Google Robot demonstration; panels (a)--(d) follow Secs.~\ref{sec:evidence}--\ref{sec:metrics}. (a)~The Evidence Extractor segments the robot and object and tracks keypoints in source video $V$; this evidence conditions the Proposer and is the Verifier's reference. (b)~The Proposer writes edit requests $e$ keeping camera, motion, timing, and contacts. (c)~The frozen Generator renders candidate $\hat V$ from $V$ and $e$; recorded actions $a_{1:T}$ bypass generation. (d)~The Verifier compares each candidate with its source using preservation checks $\hat{\mathcal P}$ and the edit check $\hat{\mathcal E}$ (Table~\ref{tab:verifier}). Four candidates pass all eight checks (frames at $t_3$; blue: source gripper path); scene moved the camera and lighting changed nothing visible. Rejected candidates get bounded retries (Table~\ref{tab:abl-retry}); a released pair keeps its source id, edit request, seed, and check scores.}
\label{fig:pipeline}
\end{figure*}

Figure~\ref{fig:pipeline} follows a real Google Robot demonstration through ManyWorlds. The \emph{Evidence Extractor} processes the source once. The \emph{Proposer} uses this evidence to describe what may change, and the \emph{Verifier} uses it to check what stayed the same and whether the edit succeeded. Between them, a frozen \emph{Generator} renders candidates from RGB video and text. The action sequence bypasses it and supplies the labels for candidates we keep.

\subsection{Evidence Extractor}
\label{sec:evidence}

For each collection, an adapter retains the RGB observations, frame indices, actions, and available robot and object states. We extract robot keypoints and masks, track the manipulated object, and record contact indicators when available. Where calibration and state information permit, we project the state into the camera view. Otherwise, we segment the robot and object with box and text prompts using SAM~3.1, with SAM~2.1 propagation as a fallback, and track robot keypoints with CoWTracker~\cite{carion2025sam3,ravi2024sam2,lai2026cowtracker}. We record visibility and applicability for each signal so that the Verifier can distinguish an unobservable feature from a visible discrepancy.

\subsection{Proposer: Action-Compatible Edit Requests}
\label{sec:planning}

Each request $e$ specifies what to change, what to preserve, and a question for checking the edit. We ask the generator to keep the camera, robot motion, timing and contacts fixed. A scene edit must leave the task goal unchanged and the interaction within reach. A replacement object must support the same grasp geometry and contacts. We describe only the robot parts visible from the source camera to avoid prompting the generator to draw an arm outside that view.

The library supports three edit strengths and combinations of compatible edits (App.~\ref{app:edit-families}). In addition to object replacements, it covers five appearance families: scene, lighting, material, distractors and robot appearance. These families use 180 audited texts, 12 per family at each strength. For a fixed, hash-selected 30\% of appearance requests, we ask Qwen3.8-27B to adapt the text to the scene, for example by naming visible surfaces~\cite{qwen38}. We discard rewrites that fail deterministic library checks. The remaining 70\% use the original texts. We fixed this split before comparing the two request sources under matched conditions (App.~\ref{app:ablations}).

\subsection{Generator: A Frozen Video Model}
\label{sec:rerender}

The Proposer compiles the edit, visible robot structure and preservation constraints into a text prompt. The Generator receives this prompt and the source RGB video. It neither reads nor predicts actions. We use the frozen four-step MiniMax-H3-turbo model with its general distillation LoRA~\cite{minimaxh3,lightx2v2026h3turbo}, without fine-tuning on robot data. Section~\ref{sec:exploration} explains this choice. Section~\ref{sec:generator-choice} compares input routes, generators and throughput.

We map image coordinates back through the resize and crop operations. For each generated frame, the stored source frame index identifies the corresponding action on the original control clock. For sources that record only states, we use the next state as the action target. The index still points to that action if the generated motion starts too early.

\subsection{Verifier: Screening Candidate Pairs}
\label{sec:metrics}

\begin{table}[t]
\centering
\caption{\textbf{Verifier checks.} Each compares the candidate with its source; a candidate is released only if every applicable check passes. $\mathcal P$: preservation; $\mathcal E$: edit completion; sym.: symmetric; obj.: object family. Below mean luma $L=15$, visibility requires $L\ge8$ and a robot luma range of at least 25. Temporal screening also checks background warp. Full rules: Table~\ref{tab:thresholds}.}
\label{tab:verifier}
\footnotesize
\setlength{\tabcolsep}{3pt}
\begin{tabularx}{\linewidth}{@{}>{\centering\arraybackslash}X>{\raggedright\arraybackslash}X>{\raggedright\arraybackslash}X>{\centering\arraybackslash}X@{}}
\toprule
\rowcolor{scpaper}
& Check & Model & Pass if \\
\midrule
\multirow{7}{*}{$\mathcal P$} & Camera pose & SIFT / ECC & $\le0.10$ / $\le0.03$ \\
& Robot motion & CoWTracker & sym.\ PCK $\ge0.6701$ \\
& Object path & SAM 2.1 / 3.1 & $E_{\mathrm{obj}}\le0.30$ \\
& Ghost parts & Qwen3.8-27B & $p_{\mathrm{arm}}<0.2$ or $0.5$ \\
& Start state & Qwen3.8-27B & $p_{\mathrm{leak}}<0.3$ \\
& Temporal & RAFT warp & robot $\Delta$warp\ $\le20$ \\
& Exposure & luma rule & $L\ge15$ or visible \\
\midrule
$\mathcal E$ & Requested edit & Qwen3-VL-32B & $p_{\mathrm{yes}}\ge0.5$ (obj.\ 0.93) \\
\bottomrule
\end{tabularx}
\end{table}

Table~\ref{tab:verifier} lists the checks we use to estimate the two conditions in Eq.~\eqref{eq:fixed-action}. After temporal resampling, we check camera registration with SIFT and ECC~\cite{lowe2004sift,evangelidis2008ecc}. We track robot keypoints in both videos with CoWTracker and compute the symmetric percentage of correct keypoints (PCK)~\cite{lai2026cowtracker}. We also compare object paths, seeding the track with the source mask~\cite{ravi2024sam2} or locating the replacement object when the request specifies an object swap.

Even when the robot follows the source path, the object may already be at the goal in the first frame. Qwen3.8-27B compares two frames from each video to detect premature progress. A separate check looks for robot parts absent from the source view~\cite{qwen38}. We check exposure and use RAFT warp error to detect temporal artifacts~\cite{teed2020raft}. A smooth lift can still start late. We estimate delays from keypoint tracks on a sample, then compare the amount and location of motion across all released pairs (Apps.~\ref{app:phase} and~\ref{app:timing-audit}). Both audits leave the frozen release rule (v11) unchanged. Appendix~\ref{app:edit-design} describes each check and when it applies.

The preservation checks alone can favor near-copies. To test edit completion, Qwen3-VL-32B compares source and generated frames using the Proposer's question~\cite{qwen3vl}. Every applicable check in Table~\ref{tab:thresholds} must pass. A missing required score blocks release. When we cannot track the robot or the object reliably, we record which check we skipped. The per-pair record distinguishes a skipped check from a passing score. We use finer keypoint and mask accuracy, contact, shape, stability and reference fidelity to diagnose failures after screening.

\begin{table}[!htbp]
\centering
\caption{\textbf{Release thresholds} for the frozen production rule. Gated checks determine release; reported-only metrics do not. The material-background threshold was tightened from 0.0861 to 0.043. Camera shift is the mean image-corner displacement divided by the image diagonal; robot warp error is the candidate\textquoteright s mean absolute flow-warping error inside the robot mask minus the source\textquoteright s, both computed with the source optical flow on the 0--255 intensity scale.}
\label{tab:thresholds}
\footnotesize
\setlength{\tabcolsep}{3pt}
\begin{tabularx}{\linewidth}{@{}>{\raggedright\arraybackslash}p{0.47\columnwidth}>{\centering\arraybackslash}X>{\raggedright\arraybackslash}X@{}}
\toprule
\rowcolor{scpaper}
Check & Pass if & $\theta_m$ \\
\midrule
\multicolumn{3}{@{}l}{\emph{Gated}} \\
Symmetric PCK$_{0.03}$ (coverage $\ge0.3$) & $\ge\theta_m$ & 0.6701 \\
\quad fallback: PCK$_{0.05}$ vs.\ source keypoints & $\ge\theta_m$ & 0.628 by default \\
$E_{\mathrm{obj}}$ & $\le\theta_m$ & 0.30 \\
Camera, SIFT (match fraction $\ge0.5$) & $\le\theta_m$ & 0.10 \\
Camera, ECC fallback & $\le\theta_m$, corr.\ $\ge0.3$ & 0.03 \\
Edit, object family ($p_{\mathrm{yes}}$) & $\ge\theta_m$ & 0.93 \\
Edit, other families ($p_{\mathrm{yes}}$) & $\ge\theta_m$ & 0.5 \\
Ghost $p_{\mathrm{arm}}$, hidden-arm sources / others & $<\theta_m$ & 0.2 / 0.5 \\
Robot warp error (gen.\ $-$ source) & $\le\theta_m$ & 20 \\
Background warp (other / material) & $\le\theta_m$ & 0.0861 / 0.043 \\
Mean luma (of 255); if $<15$: robot luma range & $\ge\theta_m$ & 15; 8 and 25 \\
Start state $p_{\mathrm{leak}}$ (Qwen3.8-27B) & $<\theta_m$ & 0.3 \\
\midrule
\multicolumn{3}{@{}l}{\emph{Reported only}} \\
PCK$_{0.02}$ / robot mask IoU & $\ge\theta_m$ & 0.093 / 0.014 \\
Contact F1 / object presence & $\ge\theta_m$ & 0.82 / 0.00 \\
$E_{\mathrm{shape}}$ & $\le\theta_m$ & 0.68 \\
Passive displacement / background drift & $\le\theta_m$ & 0.073 / 0.00076 \\
$Q_{\mathrm{fid}}$ & $\ge\theta_m$ & $-0.024$ \\
\bottomrule
\end{tabularx}

\end{table}

\paragraph{Motion check design.}
We score a match when the two tracks lie less than $0.03D$ apart. If the symmetric score is missing or coverage falls below 0.3, we use one-way $\mathrm{PCK}_{0.05}$ against source keypoints. The default cutoff is 0.628. If the tracker scores $0.3\le c<0.628$ on the source itself, the cutoff becomes $0.85c$. For $c<0.3$ we skip the check and record the missing evidence (App.~\ref{app:motion}).

The symmetric threshold 0.6701 maximizes balanced accuracy between usable labeled videos and controlled large errors subject to passing at least 90\% of edited positives and usable videos (App.~\ref{app:motion}). In an earlier rule, rejection by motion alone outside well-tracked two-finger third-person or head-camera sources, or for robot-appearance edits, required a Qwen3.8-27B side-by-side judgment that the motions differ ($p_{\mathrm{same}}\le0.1483$). This override reduced false rejections from 30 to 15 and raised misses from 15 to 18 (Table~\ref{tab:motion-rules}). We removed it after the development audit (Table~\ref{tab:v10-dev}). The motion check can miss small shifts in finger closure, even with a VLM judgment or a dynamic time warping (DTW) veto. Short windows caught only 3 of 936 controlled shifts. Appendix~\ref{app:timing-audit} also tests a diagnostic that uses measured gripper opening.

We calibrate thresholds on reference videos with known outcomes (App.~\ref{app:reference}): edited replays serve as positives, while offsets, time warps, mismatched sources and camera perturbations serve as negatives. Candidate rule changes and thresholds are validated on the development audit described in Sec.~\ref{sec:verifier} (App.~\ref{app:audits}); the frozen rule is then tested once on fresh samples with no overlap with development sources (App.~\ref{app:human}). The camera and object thresholds deliberately catch only gross errors; sensitivity of the motion bar and release rate is reported in App.~\ref{app:ablations}.

After a rejection we can retry the same request with a new seed, up to $K$ attempts in total (Sec.~\ref{sec:problem}). In the retry study, one retry raised cumulative acceptance from 67.7\% to 72.7\%. Only 40 candidates received a second retry (Table~\ref{tab:abl-retry}).

Each accepted pair $(\hat V^{\star},a_{1:T})$ provides the generated video, action labels, source identifier, edit request and selected seed, along with available scores, thresholds and skipped checks; the public data exclude source videos and the full attempt history (Sec.~\ref{sec:dataset}). Direct gripper-state readers were unreliable at generated-video resolution (best balanced accuracy 0.76 across six embodiments, App.~\ref{app:metrics}), so contact is scored through its visible consequences and reported only. Separate audits examine contact events and timing shifts (Apps.~\ref{app:temporal} and~\ref{app:timing-audit}).

\section{Dataset}
\label{sec:dataset}
\label{sec:feasibility}

\begin{figure}[t]
\centering
\includegraphics[width=\textwidth]{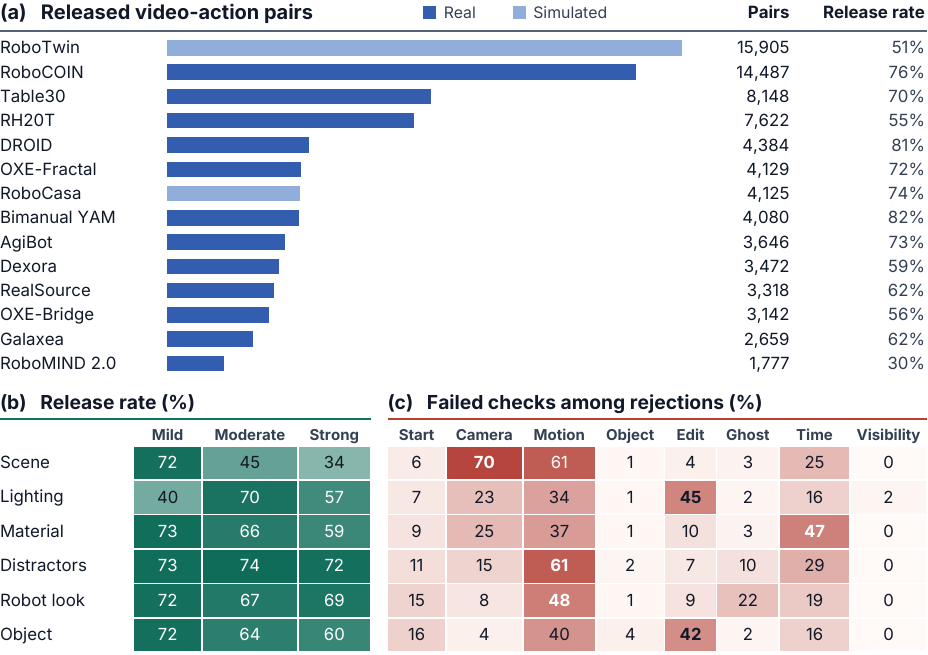}
\caption{\textbf{ManyWorlds-Dataset-81K.} (a)~Released pairs and release rates by collection. (b)~Release rates by edit family and strength. (c)~Within each family, a rejected unit can fail multiple checks. Camera changes account for 70\% of scene rejections and incomplete edits for 45\% of lighting rejections.}
\label{fig:dataset}
\end{figure}

ManyWorlds-Dataset-81K contains \nRel verified video-action pairs (\nRelHours{} hours) from \nSrcRel demonstration records. The source datasets identify \nEmb embodiments. Real demonstrations supply \nRelReal pairs and simulation supplies \nRelSim (Fig.~\ref{fig:dataset}a). The merged records cover \nGen requests and \nAttempts render attempts. We retain \pRel\% of requests, including \nRelCombo compositional edits. Generation and verification cost an estimated \nGPUhExact GPU-hours (Table~\ref{tab:throughput}). Among released pairs, \pAllChecks\% have all four core scores and \pStrict\% meet the strict motion criteria.

Yield depends on what an edit asks the generator to change (Fig.~\ref{fig:dataset}b,c). Strong scene edits are released least often (34\%) and mild lighting edits 40\% of the time; Sec.~\ref{sec:motivation} illustrates the corresponding failure modes. Edits in every family can change the robot motion, so we check it even when the request concerns only the background.

\paragraph{Release format and action alignment.}
The archive contains accepted pairs only, each linking one generated video to one source record. The JSONL and Parquet indices identify the source collection, episode, clip range, edit request, generator, available check scores, thresholds, and skipped checks; tar shards store the state and action arrays once per distinct source trajectory (App.~\ref{app:format}). Of the 6,414 demonstration records, two are byte-identical, leaving 6,413 distinct sources; we retain all 80,894 pairs and mark four repeated requests on the duplicate source. Users obtain source footage from the original collections under their respective terms.

For each generated frame, the stored source-frame index selects its action, proprioception, and timestamp on the original control clock; a shorter generated clip therefore does not imply a slower robot. H3 renders at most 243 frames and records their indices. For state-only sources (RoboTwin, ARX5, and RH20T), the next state serves as the action. The index tells us which label to pair with a frame, but it cannot force the generated motion to follow that label.

\paragraph{Evidence tiers and the strict subset.}
The object check needs an object pseudo-GT track, and the motion check falls back to the one-way source-PCK check or has no evidence when too few keypoints are tracked; any missing required score blocks release. The \emph{all-checks} flag requires camera, motion, object, and edit all scored, while the \emph{strict} flag additionally requires the symmetric motion check to lie inside its validated domain (Table~\ref{tab:coverage}). Strict is empty for multi-finger hands, robot-appearance edits, and collections or compositional requests on which the domain test was not run, so it trades coverage for stronger evidence (Sec.~\ref{sec:metrics}). On the fresh tests, strict-tier pairs are judged unusable less often than all-check non-strict pairs (Table~\ref{tab:precision-tiers}). Filtering to the strict subset changes which robots and edits are represented; to compare training sets, report both pair counts and the number of distinct source trajectories, and keep all variants of one trajectory in one split. App.~\ref{app:more-results} gives the complete coverage table and additional visual galleries.

\paragraph{Visual coverage.}
Figure~\ref{fig:gallery-full} shows what a policy can see at the same instant in nine demonstrations. Each row pairs all six edit families with the same recorded actions. Figure~\ref{fig:gallery} includes motion-based rejections. Appendix~\ref{app:more-results} illustrates variants for six more embodiments.

\begin{paperfloat}[!t]{figure}{*}
\centering
\includegraphics[width=\textwidth]{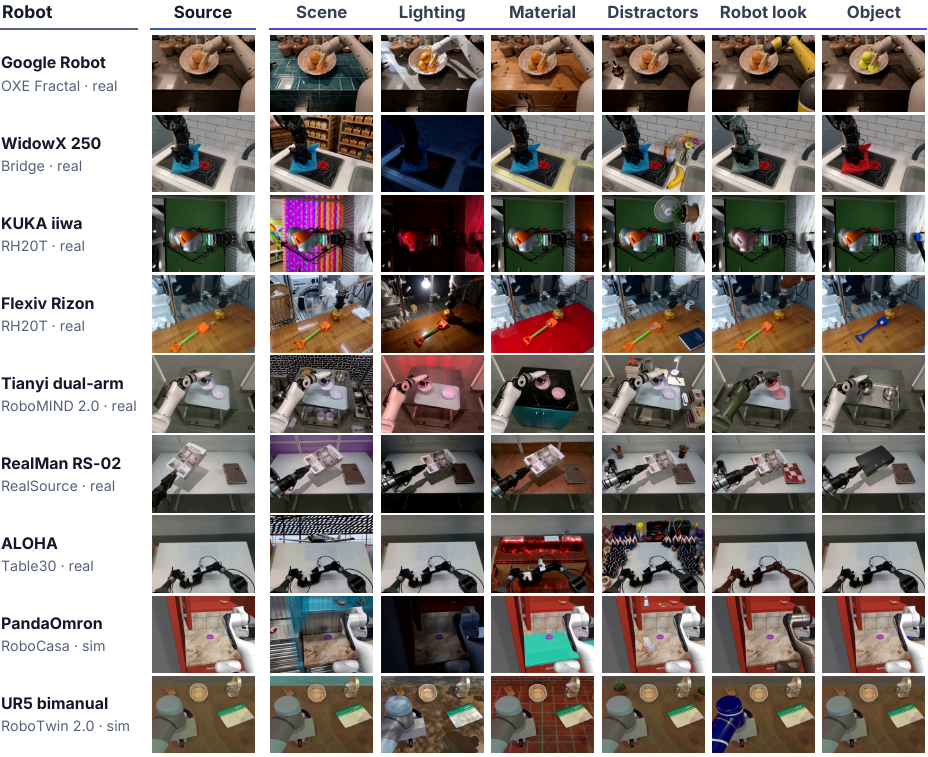}
\caption{\textbf{Six edits of the same moment across nine embodiments.} Each row shows a source frame and six released variants paired with the same recorded actions. Figure~\ref{fig:gallery} also shows rejected variants. These still frames illustrate appearance changes. We evaluate timing separately in App.~\ref{app:phase}.}
\label{fig:gallery-full}
\end{paperfloat}

\FloatBarrier
\section{Experiments}
\label{sec:experiments}

\subsection{Setup and Protocols}
\label{sec:exp-setup}

To isolate the effect of selecting variants, we hold the source demonstrations, the number of variants per source and the optimizer updates fixed. We also test a physical robot, audit the videos and compare generators and screening rules.

\paragraph{One candidate pool.}
\label{sec:policy-eval}
We train Diffusion Policy~\cite{chi2023diffusionpolicy} on four RoboTwin 2.0 tasks~\cite{chen2025robotwin2}, each with 50 original demonstrations. The tasks are Hammer, Bell, Pot, and Bottles. We have 1{,}104 first attempts covering scene, lighting, material, and distractor edits. For each demonstration, \emph{Verified} adds the variants that passed screening. \emph{Unverified} draws the same number uniformly from all its candidates, including those that passed. Both arms add 625 videos in total. Neither gets another generation or retry. Sources with no accepted variant contribute only their original observations to both arms.

We designed the comparison after training Verified. We checked the training sets and recipes for those runs, then trained Unverified for the same number of epochs on each task (App.~\ref{app:policy-all}). \emph{Source} uses the demonstrations alone. \emph{2D Aug} adds color changes and crops, and \emph{2D Aug+} adds illumination changes and shadows. We also combine 2D Aug with Verified at fixed updates. The image controls match the number of added videos for each task. We use one random draw for all three training seeds, matching the screened count for each demonstration.

\paragraph{Evaluation.}
We match task, training seed and test seed across all six training sets within each setting (Table~\ref{tab:policy-main}). For each task, we pool 50 episodes per seed over three training seeds with DDIM-10 inference and weight tasks equally. We test on Clean, Mixed and four variations of Clean. Two change lighting (2\% or 30\% extreme light), one changes the background, and one changes robot appearance, an edit absent from training. Mixed varies appearance and physics. Randomization can change initial object states across settings (App.~\ref{app:policy}).

\subsection{Does Screening Improve Policy Learning?}
\label{sec:main-results}
\label{sec:policy-main-results}
\label{sec:selection}

\begin{figure*}[t]
\centering
\includegraphics[width=\textwidth]{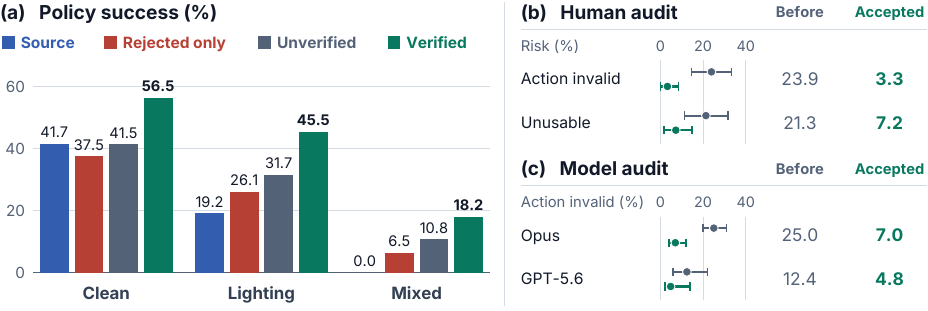}
\caption{\textbf{Screening improves policy success and reduces visible label errors.} (a)~Diffusion Policy success averaged over four tasks and three training seeds. Source uses 50 demonstrations per task. The other arms draw from one pool of first attempts. Rejected only uses rejected candidates, Unverified samples uniformly to match the Verified count, and Verified uses released candidates. Rejected only has fewer candidates for some sources and fewer evaluable episodes (Tables~\ref{tab:all-clean}--\ref{tab:all-randomized}). (b,c)~Separate audits compare risk before screening and among accepts. A human reviewed 100 videos, Opus 300 and GPT-5.6 a subset of 100. Bars show 95\% sampling intervals.}
\label{fig:results}
\end{figure*}

\begin{table}[t]
\centering
\caption{\textbf{Screening improves on random selection in all six settings.} RoboTwin success (\%, higher is better) over four tasks, three training seeds and 50 test episodes per seed and task. Within each setting we match 600 trials per training set by task and seed. The mean weights settings equally. Bold marks the best value in each column and underlining the second best.}
\label{tab:policy-main}
\footnotesize
\setlength{\tabcolsep}{3pt}
\renewcommand{\arraystretch}{1.14}
\begin{tabularx}{\linewidth}{@{}l*{7}{>{\centering\arraybackslash}X}@{}}
\toprule
\rowcolor{scpaper}
Training set & Clean & Lighting & \makecell{Strong\\light} & \makecell{New\\background} & \makecell{New robot\\look} & Mixed & Mean~$\uparrow$ \\
\midrule
Source & 41.7 & 19.2 & 12.5 & 0.0 & 20.3 & 0.0 & 15.6 \\
2D Aug & \underline{57.0} & 42.3 & 28.7 & 7.0 & 42.3 & 1.2 & 29.8 \\
2D Aug+ & \textbf{58.0} & 44.8 & \textbf{37.8} & 12.0 & 42.7 & 2.2 & 32.9 \\
\arrayrulecolor{scrule}\midrule\arrayrulecolor{black}
2D Aug + Verified & \underline{57.0} & \textbf{46.3} & \underline{36.0} & \underline{29.0} & \underline{43.0} & \underline{15.8} & \underline{37.9} \\
Unverified & 41.5 & 31.7 & 28.7 & 26.7 & 36.0 & 10.8 & 29.2 \\
\rowcolor{scaccentsoft!66!white}
\textbf{Verified} (ours) & 56.5 & \underline{45.5} & 35.3 & \textbf{30.7} & \textbf{43.8} & \textbf{18.2} & \textbf{38.3} \\
\bottomrule
\end{tabularx}
\end{table}

\paragraph{Selection at fixed data volume.}
Mean success rises from 29.2\% with random selection to 38.3\% with screening (Table~\ref{tab:policy-main}). Verified leads Unverified in all six settings. Clean makes the distinction particularly clear. Adding random variants yields 41.5\%, close to the original demonstrations alone (41.7\%). Screening raises success to 56.5\% with the same actions and video count.

Training on rejected videos alongside the originals gives 37.5\% on Clean, below Source, yet beats Source on Lighting and Mixed (Fig.~\ref{fig:results}a). Some rejected edits still add useful variation. This comparison has fewer variants for some sources and fewer evaluable episodes (Tables~\ref{tab:all-clean}--\ref{tab:all-randomized}).

\begin{figure}[t]
\centering
\includegraphics[width=\textwidth]{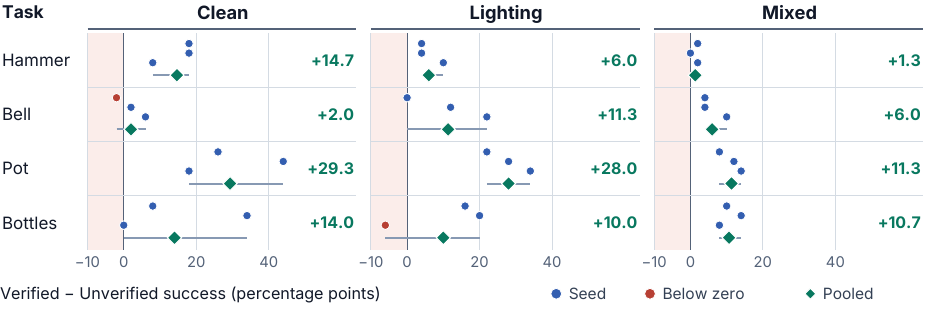}
\caption{\textbf{Verified leads in all 12 comparisons across the three original settings.} Diamonds give gains over Unverified in percentage points. Dots and lines show the values and range across three training seeds. Two of 36 differences are negative (red). Table~\ref{tab:policy-task-seed} gives the counts for these three settings. Figure~\ref{fig:utility-heat} extends the comparison to all six settings.}
\label{fig:policy-variation}
\end{figure}

\paragraph{Variation across tasks and seeds.}
On Clean, Lighting, and Mixed, the pooled difference favors Verified for every task (Fig.~\ref{fig:policy-variation}). Gains range from 1.3 points on Hammer under Mixed to 29.3 on Pot under Clean. Two of 36 individual seed differences are negative. On Hammer and Bell, raising the cap from one to six verified variants per source takes Clean success from 68.3\% to 72.0\%. Combining multiple edits in a single video yields 42.7\% across four tasks on Clean, below single-family training. Appendix~\ref{app:policy-all} gives the counts and reduced-data controls.

\paragraph{Where re-rendering helps.}
On Clean and Strong light, 2D Aug+ leads Verified (Table~\ref{tab:policy-main}). A new background reverses the ordering. Success reaches 12.0\% with 2D Aug+, 26.7\% with random video selection and 30.7\% with screening. Combining 2D Aug with Verified gives a similar mean to Verified alone.

\begin{table}[!t]
\centering
\caption{\textbf{The two training sets share 400 of 625 generated videos.} Each source contributes the same number to each set. Counts refer to first attempts on RoboTwin. The last two columns count videos that appear in just one set and therefore distinguish the two training conditions.}
\label{tab:selection-mix}
\footnotesize
\setlength{\tabcolsep}{3pt}
\renewcommand{\arraystretch}{1.14}
\begin{tabularx}{\linewidth}{@{}l*{4}{>{\centering\arraybackslash}X}rr@{}}
\toprule
\rowcolor{scpaper}
Edit & Pool & Unverified & Verified & Shared & Unverified only & Verified only \\
\midrule
Scene & 368 & 195 & 114 & 72 & 123 & 42 \\
Lighting & 368 & 211 & 253 & 155 & 56 & 98 \\
Material & 184 & 111 & 114 & 79 & 32 & 35 \\
Distractors & 184 & 108 & 144 & 94 & 14 & 50 \\
\midrule
\rowcolor{scaccentsoft!66!white}
\textbf{Total} & 1,104 & 625 & 625 & 400 & 225 & 225 \\
\bottomrule
\end{tabularx}
\end{table}

\paragraph{Which videos change?}
Screening replaces 225 videos across 164 demonstrations (Table~\ref{tab:selection-mix}). Scene edits fall from 195 to 114. The mix changes even within this family. Requests for strong scene edits fall from 66 to two, while mild requests rise from 69 to 98. Our comparison measures the benefit of the entire selection rule. It includes the effect of these changes in the mix of requests. Matching the counts of each request variant within each family and task, while keeping source quotas fixed, would allow at most 77 of the 625 videos to change (App.~\ref{app:selection}).

\paragraph{Changing the action budget or the camera.}
Simulator domain randomization (DR) collects new expert trajectories. It beats Verified in five settings (Table~\ref{tab:drmw}). Adding verified variants to DR helps under both lighting shifts and a new robot look, but lowers success elsewhere. Our edits target appearance, and the gains have a clear boundary. Under a new camera pose Verified trails 2D Aug (47.3\% versus 50.1\%), and at a new table height both reach 23.0\% (Table~\ref{tab:extra-conditions}).

\begin{table}[!t]
\centering
\caption{\textbf{Additional-trajectory reference.} Four-task macro success (\%). Simulator DR adds new expert action trajectories and shares the mixed evaluation randomization family. DR\,+\,MW adds the verified variants to the DR training data. The DR columns use separate evaluations with 600 episodes per cell except for Simulator DR on Mixed (488). Bold and underline indicate the two highest scores in each row.}
\label{tab:policy-dr}
\label{tab:drmw}
\footnotesize
\setlength{\tabcolsep}{3pt}
\renewcommand{\arraystretch}{1.14}
\begin{tabularx}{\linewidth}{@{}>{\raggedright\arraybackslash}p{.235\linewidth}*{4}{>{\centering\arraybackslash}X}@{}}
\toprule
\rowcolor{scpaper}
Setting & Source & \armV & Sim.\ DR & DR\,+\,MW \\
\midrule
Clean & 41.7 & 56.5 & \textbf{66.5} & \underline{62.8} \\
Lighting & 19.2 & 45.5 & \underline{48.2} & \textbf{55.5} \\
Strong light & 12.5 & 35.3 & \underline{41.2} & \textbf{48.5} \\
New background & 0.0 & 30.7 & \textbf{49.5} & \underline{43.8} \\
New robot look & 20.3 & \underline{43.8} & 38.7 & \textbf{47.2} \\
Mixed & 0.0 & 18.2 & \textbf{46.9} & \underline{41.5} \\
\bottomrule
\end{tabularx}
\end{table}

\begin{table*}[!t]
\centering
\caption{\textbf{Tests beyond the six main settings.} Four-task mean success (\%); parentheses give the number of evaluated episodes. Verified trails 2D Aug under a new camera pose and ties it under a new table height (25 episodes per task). The original clutter and background settings did not produce the intended visual change, so we exclude them from our claims. The earlier Unfiltered arm used a different sampling rule from the count-matched Unverified arm in Table~\ref{tab:policy-main}.}
\label{tab:extra-conditions}
\footnotesize
\setlength{\tabcolsep}{4pt}
\renewcommand{\arraystretch}{1.15}
\begin{tabularx}{\linewidth}{@{}>{\raggedright\arraybackslash}p{.232\linewidth}*{6}{>{\raggedleft\arraybackslash}X}@{}}
\toprule
\rowcolor{scpaper}
Condition & Source & 2D Aug & Unfiltered & \armV & Compos. & Sim.\ DR \\
\midrule
New camera pose & 27.0\,{\scriptsize\color{scmuted}(429)} & 50.1\,{\scriptsize\color{scmuted}(483)} & 29.6\,{\scriptsize\color{scmuted}(506)} & 47.3\,{\scriptsize\color{scmuted}(513)} & 35.0\,{\scriptsize\color{scmuted}(100)} & 43.0\,{\scriptsize\color{scmuted}(169)} \\
New table height & 20.0\,{\scriptsize\color{scmuted}(100)} & 23.0\,{\scriptsize\color{scmuted}(100)} & 17.0\,{\scriptsize\color{scmuted}(100)} & 23.0\,{\scriptsize\color{scmuted}(100)} & 14.0\,{\scriptsize\color{scmuted}(100)} & 33.0\,{\scriptsize\color{scmuted}(100)} \\
\midrule
\textcolor{scmuted}{Clutter (unrealized)} & 42.3\,{\scriptsize\color{scmuted}(600)} & 57.7\,{\scriptsize\color{scmuted}(600)} & 40.3\,{\scriptsize\color{scmuted}(600)} & 56.2\,{\scriptsize\color{scmuted}(600)} & 42.7\,{\scriptsize\color{scmuted}(600)} & 66.0\,{\scriptsize\color{scmuted}(600)} \\
\textcolor{scmuted}{Background (unrealized)} & 0.8\,{\scriptsize\color{scmuted}(600)} & 8.5\,{\scriptsize\color{scmuted}(600)} & 23.7\,{\scriptsize\color{scmuted}(600)} & 35.0\,{\scriptsize\color{scmuted}(600)} & 24.2\,{\scriptsize\color{scmuted}(595)} & 55.0\,{\scriptsize\color{scmuted}(600)} \\
\bottomrule
\end{tabularx}
\end{table*}

\subsection{Real-Robot Evaluation}
\label{sec:real-robot}

In one lab, we recorded \nRealDemos{} demonstrations of shoe packing and block stacking by teleoperating a Franka FR3 with a Robotiq 2F-85 gripper. For each data condition we fine-tuned $\pi_{0.5}$~\cite{intelligence2025pi05} from the same DROID checkpoint and trained Diffusion Policy~\cite{chi2023diffusionpolicy} and Fast-WAM~\cite{yuan2026fastwam}. Each multi-task policy ran \nRealStarts{} trials per task in the collection setting and under changes in lighting, distractors, and background, with randomized arm order.

Unverified and Verified each add \nRealVariants{} third-person videos across six families. We kept the recorded wrist view because only 2 of 410 attempts passed screening. The 2D control changes illumination as well as color and cropping (App.~\ref{app:policy}).

\begin{table}[t]
\centering
\caption{\textbf{Screening improves success under each visual shift on the real robot.} Success (\%), 60 trials per cell (2 tasks $\times$ 10 trials $\times$ 3 policies); the best value per row is bold and the second best is underlined.}
\label{tab:real-robot}
\footnotesize
\setlength{\tabcolsep}{3pt}
\renewcommand{\arraystretch}{1.2}
\begin{tabularx}{\linewidth}{@{}>{\raggedright\arraybackslash}p{.176\linewidth}*{4}{>{\centering\arraybackslash}X}>{\centering\arraybackslash}p{.206\linewidth}@{}}
\toprule
\rowcolor{scpaper}
Condition & Source & 2D Aug & Unverified & \armV & 2D Aug\,+\,\armV \\
\midrule
Clean       & 73.3 & \underline{76.7} & 71.7 & \underline{76.7} & \textbf{78.3} \\
Lighting    & 23.3 & 45.0 & 38.3 & \underline{48.3} & \textbf{50.0} \\
Distractors & 18.3 & 28.3 & 35.0 & \underline{45.0} & \textbf{46.7} \\
Background  & 10.0 & 16.7 & 33.3 & \underline{41.7} & \textbf{43.3} \\
\bottomrule
\end{tabularx}
\end{table}

\begin{figure}[t]
\centering
\includegraphics[width=\textwidth]{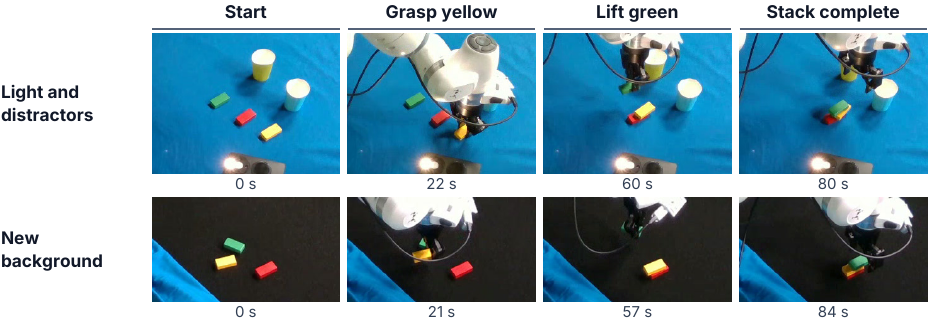}
\caption{\textbf{A verified-data policy stacks under unseen light and distractors (top) and on a new background (bottom).} We trained $\pi_{0.5}$ on 2D Aug\,+\,Verified. All demonstrations used a blue cloth. The lower sequence shows the robot stacking blocks on a black table.}
\label{fig:real-robot}
\end{figure}

\RealRobotResults{} Figure~\ref{fig:real-robot} shows two successful stacks.

\subsection{How Reliable Are the Screened Videos?}
\label{sec:verifier}
\label{sec:validation}

The policy experiment measures the usefulness of a training set. A separate audit asks whether the actions fit individual videos (Fig.~\ref{fig:results}b,c). We chose the checks for the production rule (v11) on development data and tested the frozen rule on new source trajectories. The audit includes rejected candidates and retry histories that the public dataset omits.

\paragraph{Human audit.}
A reviewer inspected a stratified sample of 100 H3 videos from distinct sources, including 60 accepted videos, 25 rejected only by the start-state check, and 15 other rejections. We weight the sample back to its population and use stratified bootstrap intervals. The estimated share of videos incompatible with the source actions falls from 23.9\% before screening to 3.3\% among accepted videos (95\% interval from 0.0\% to 8.5\%). The estimate of overall unusability falls from 21.3\% to 7.2\%. We asked separate questions about action compatibility, premature task progress, edit completion, and overall usability. The reviewer rated 10.6\% of accepted edits as incomplete when partial edits counted as failures (Table~\ref{tab:human-calibration}).

An independent reviewer assessed a stratified subset of 40 videos. Agreement was high for action compatibility ($\kappa=0.92$) and lower for edit completion and overall usability ($\kappa=0.26$ each). For overall usability, agreement with the primary reviewer was similar for the Verifier ($\kappa=0.39$) and Claude Opus 5.5 ($0.42$). Appendix~\ref{app:people} reports uncertainty for each judgment.

\paragraph{How we kept the final test separate.}
We compared candidate rules on a development audit and checked thresholds across 12 held-out collection folds. On the first test of 300 candidates, Opus flagged 22 accepted videos as action-incompatible. In 14 of those, the task was already under way in the first frames. We designed a start-state check, chose its threshold on development data, and drew a second fresh test of 300 units from 288 new sources. We used only this second sample to evaluate the final rule. It contains 200 accepts, 50 start-state-only rejects, and 50 other rejects. Table~\ref{tab:snapshots} in App.~\ref{app:snapshots} lists the checks we added or removed at each stage.

\paragraph{Model audits.}
We sent all 300 videos to Opus and a stratified sample of 100 to GPT-5.6. Neither judge saw the generator identity, check scores, or release decision. We specified in advance that adding the start-state check had to lower the Opus action-invalid estimate with a paired 95\% upper bound on the change below zero and no increase in the GPT point estimate. The additional check met both criteria on the new trajectories (App.~\ref{app:human}).

\begin{table}[!htbp]
\centering
\caption{\textbf{Held-out precision and coverage} on fresh test 2 (300 units; GPT-5.6 judges 100). Coverage uses all \nFrame requests. All rates are percentages. Screening rules, fresh test 1, and judge-overlap results are in Tables~\ref{tab:snapshots} and~\ref{tab:precision-full}. \cinote}
\label{tab:precision}
\footnotesize
\setlength{\tabcolsep}{3pt}
\renewcommand{\cival}[3]{\mbox{#1\textsubscript{\normalfont\color{scmuted}\fpeval{#3-#2}}}}
\begin{tabularx}{\linewidth}{@{}>{\hsize=1.75\hsize\raggedright\arraybackslash}X >{\hsize=0.85\hsize\centering\arraybackslash}X >{\hsize=0.85\hsize\centering\arraybackslash}X>{\hsize=0.85\hsize\centering\arraybackslash}X >{\hsize=0.85\hsize\centering\arraybackslash}X>{\hsize=0.85\hsize\centering\arraybackslash}X@{}}
\toprule
\rowcolor{scpaper}
 & & \multicolumn{2}{c}{Unusable} & \multicolumn{2}{c}{Action-invalid} \\
\cmidrule(lr){3-4}\cmidrule(lr){5-6}
\rowcolor{scpaper}
Screening condition & Coverage & Opus & GPT & Opus & GPT \\
\midrule
No screening & 99.0 & \cival{34.3}{28}{41} & \cival{26.5}{17}{38} & \cival{25.0}{20}{31} & \cival{12.4}{6}{22} \\
Basic + motion rescue & 75.3 & \cival{24.3}{19}{31} & \cival{21.6}{13}{33} & \cival{13.7}{10}{19} & \cival{6.1}{2}{15} \\
\rowcolor{scaccentsoft!66!white}
\textbf{Full screening} & 61.5 & \cival{15.8}{11}{22} & \cival{19.8}{11}{32} & \cival{7.0}{4}{12} & \cival{4.8}{2}{14} \\
\bottomrule
\end{tabularx}

\end{table}

\begin{figure}[!t]
\centering
\includegraphics[width=\textwidth]{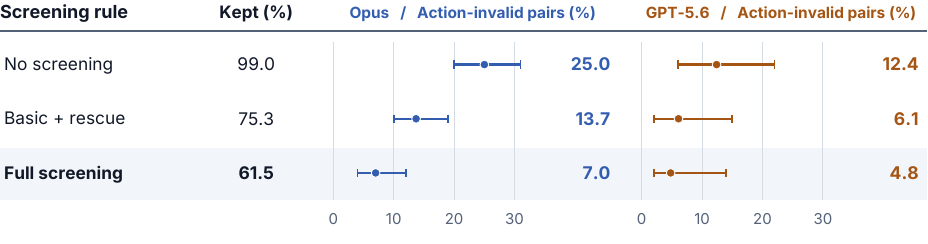}
\caption{\textbf{Screening reduces the share of released pairs judged action-invalid.} The second column uses all \nFrame requests. Fresh test 2 covers 300 units from 288 held-out trajectories. Opus received all 300 and GPT-5.6 a stratified sample of 100. The 95\% intervals capture sampling uncertainty and exclude judge error. Table~\ref{tab:precision} also reports the share of videos judged unusable overall.}
\label{fig:qc-tradeoff}
\end{figure}

The audit population contains \nFrame requests. Of these, \nFrameScored received scores and \nFrameRel passed. This gives 61.5\% coverage across all requests and 62.1\% among scored requests. The first rate counts requests for which no video could be scored as unsuccessful. The second describes the population from which we sampled videos for review.

The estimated share of action-invalid pairs falls from 25.0\% to 7.0\% under Opus and from 12.4\% to 4.8\% under GPT-5.6 (Table~\ref{tab:precision}). Figure~\ref{fig:qc-tradeoff} shows the coverage cost of successively stricter rules. Opus estimates that 15.8\% of accepted videos are unusable overall, compared with 19.8\% for GPT. Table~\ref{tab:precision-full} reports the uncertainty of these estimates and shows how often the two judges agreed on the videos they both reviewed.

\subsection{Generator Inputs, Quality, and Throughput}
\label{sec:generator-choice}
\label{sec:generator-ablations}

Both pilots in Sec.~\ref{sec:exploration} used an earlier screening rule that relied in part on model judgments. We held the generator fixed to test which input it needed, then held requests fixed to compare generators. We measured throughput separately on paired runs of the two H3 variants.

\paragraph{Recorded footage or a rendered robot.}
H3 benefits from seeing what surrounds the arm. The early rule accepted 71.1\% of source-video edits and 2.8\% of FK edits. Depth correlation near the mask rises from 0.242 with the FK rendering to 0.607 with the recorded video (Table~\ref{tab:conditioning-route}). Robot-mask overlap changes less, from 0.670 to 0.731. Seeing the arm follow its path tells us little about whether the scene around it is consistent with that path. The paired advantage of recorded footage is 68.3 percentage points, with a 95\% bootstrap interval from 61.7 to 75.0 points (App.~\ref{app:conditioning-route}).

\begin{table}[!htbp]
\centering
\caption{\textbf{H3 inputs on 180 matched requests.} The last row gives paired differences, in percentage points for pass rate. Gray subscripts show 95\% bootstrap interval lengths. Both inputs include the edit text. We scored both with the same early version of the screening rule.}
\label{tab:conditioning-route}
\footnotesize
\setlength{\tabcolsep}{3pt}
\renewcommand{\arraystretch}{1.16}
\renewcommand{\cival}[3]{\mbox{#1\textsubscript{\normalfont\color{scmuted}\fpeval{#3-#2}}}}
\begin{tabularx}{\linewidth}{@{}>{\raggedright\arraybackslash}p{.235\linewidth}*{4}{>{\centering\arraybackslash}X}@{}}
\toprule
\rowcolor{scpaper}
H3 input & \shortstack{Robot-mask\\IoU $\uparrow$} & \shortstack{Depth-ring\\corr. $\uparrow$} &
 \shortstack{VLM edit\\score $\uparrow$} & \shortstack{Prior-gate\\pass (\%) $\uparrow$} \\
\midrule
Source RGB + text & 0.731 & 0.607 & 0.916 & 71.1 \\
Robot-only render (FK) & 0.670 & 0.242 & 0.714 & 2.8 \\
\rowcolor{scaccentsoft!66!white}
Source $-$ FK & \cival{+0.061}{0.019}{0.101} & \cival{+0.365}{0.332}{0.398} &
 \cival{+0.202}{0.152}{0.251} & \cival{+68.3}{61.7}{75.0} \\
\bottomrule
\end{tabularx}

\end{table}

\paragraph{Comparing generators on shared requests.}
We tested four systems with their native inputs on 200 RoboCasa requests from 149 trajectories across five edit families. A classifier of real versus simulated footage ranks the four systems in exactly the reverse order of their joint pass rates (Fig.~\ref{fig:generator-tradeoff}). Our local RoboTransfer wrapper gains the most on that classifier but passes both checks on only 13.0\% of requests. Cosmos-Transfer2.5 preserves motion on 85.0\%, yet completes the edit on just 51.5\%. The 40-step MiniMax-H3 passes both checks on 63.0\% (Table~\ref{tab:generator-choice}). Its advantage over Cosmos on the joint test is 20.5 percentage points (95\% bootstrap interval from 12.9 to 27.9). We resample whole trajectories because a source can appear in several requests. These rankings apply to the tested configurations. Appendix~\ref{app:generators} gives the individual metrics (App.~\ref{app:rvbench-history}) and explains which inputs and checkpoints were available for each system (App.~\ref{app:external-engine-audit}).

\begin{table}[!htbp]
\centering
\caption{\textbf{Four generators on the same 200 RoboCasa requests.} Motion requires camera, robot-keypoint and object preservation. Both also requires a completed edit. Gray subscripts give 95\% bootstrap interval lengths in points. Real style gives the change in classifier score from source to edit. G/S/R identify general, sim-to-real and robot-trained systems, respectively.}
\label{tab:generator-choice}
\footnotesize
\setlength{\tabcolsep}{3pt}
\renewcommand{\arraystretch}{1.39}
\renewcommand{\cival}[3]{\mbox{#1\textsubscript{\normalfont\color{scmuted}\fpeval{#3-#2}}}}
\begin{tabularx}{\linewidth}{@{}>{\hsize=1.9\hsize\raggedright\arraybackslash}X>{\hsize=0.5\hsize\centering\arraybackslash}X>{\hsize=0.9\hsize\centering\arraybackslash}X>{\hsize=0.9\hsize\centering\arraybackslash}X>{\hsize=0.9\hsize\centering\arraybackslash}X>{\hsize=0.9\hsize\centering\arraybackslash}X@{}}
\toprule
\rowcolor{scpaper}
Generator & Type & \makecell{Motion\\kept (\%)} & \makecell{Edit\\done (\%)} & \makecell{Both\\(\%)} & \makecell{Real\\style} \\
\midrule
MiniMax-H3 & G & 67.0 & \textbf{92.5} & \textbf{\cival{63.0}{55.3}{70.4}} & +0.13 \\
Cosmos-Transfer2.5 & S & \textbf{85.0} & 51.5 & \cival{42.5}{35.8}{49.3} & +0.35 \\
Wan2.1-VACE & G & 54.0 & 65.5 & \cival{33.5}{26.9}{40.3} & +0.47 \\
RoboTransfer & R & 56.0 & 21.5 & \cival{13.0}{8.3}{18.2} & \textbf{+0.62} \\
\bottomrule
\end{tabularx}
\end{table}

\paragraph{Throughput.}
With prompts and seeds matched on 72 requests, the four-step model releases 8.0 clips per GPU-hour and the 40-step model releases 1.1 (Table~\ref{tab:throughput}). We chose four steps for production. Across the merged records, generation accounts for \nGPUhRender GPU-hours and verification for \nGPUhVerify. Verification alone costs almost as much as rendering. The production rate describes this mix of requests and retries. Only the paired rows compare step counts.

\begin{paperfloat}[!htbp]{table}{}
\centering
\caption{\textbf{Four steps yield more releases per GPU-hour on matched requests.} Times include verification. We count seconds per render attempt and releases per request. Production estimates include retries on a different request mix, including 583 previously accepted edits (App.~\ref{app:format}).}
\label{tab:throughput}
\footnotesize
\setlength{\tabcolsep}{3pt}
\renewcommand{\arraystretch}{1.25}
\begin{tabularx}{\linewidth}{@{}>{\raggedright\arraybackslash}p{.235\linewidth}*{4}{>{\centering\arraybackslash}X}@{}}
\toprule
\rowcolor{scpaper}
Model & GPU-s/attempt & Requests/GPU-h & Kept (\%) & Released/GPU-h \\
\midrule
\multicolumn{5}{@{}l}{\emph{Same 72 requests, one attempt each}} \\
H3 (40 steps) & 1767 & 2.0 & 53 & 1.1 \\
H3 turbo (4 steps) & 260 & 13.8 & 58 & 8.0 \\
\midrule
\rowcolor{scaccentsoft!66!white}
H3 turbo (production) & \nSPerAtt & \nUnitsPerGPUh & \pRel & \nPerGPUh \\
\bottomrule
\end{tabularx}

\end{paperfloat}

\subsection{Which Checks Matter?}
\label{sec:ablations-main}
\label{sec:mechanisms}

\begin{figure*}[!htbp]
\centering
\includegraphics[width=\textwidth]{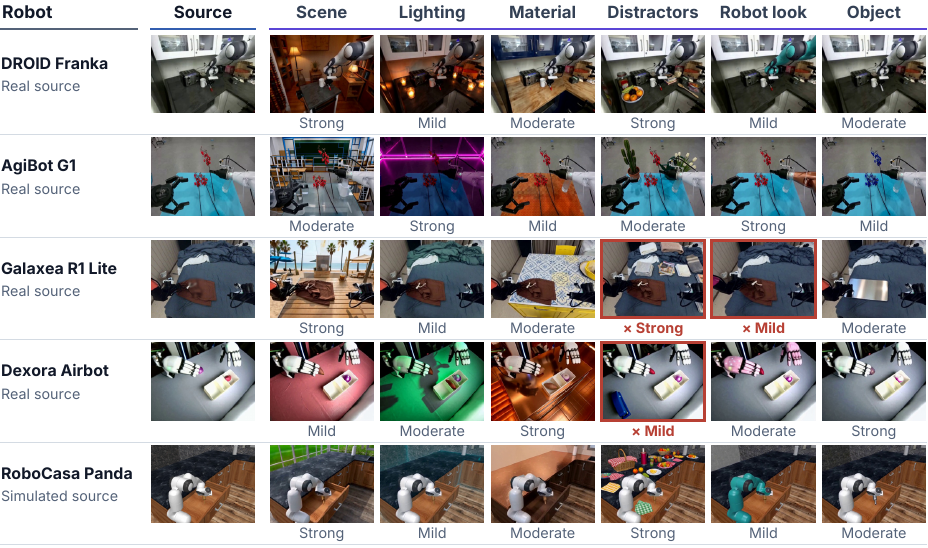}
\caption{\textbf{Five demonstrations, six edit families.} Labels beneath the frames give the requested edit strength for four real sources and one simulated source. Three plausible edits (red crosses) fail the robot-motion check. All other candidates pass and retain the source actions. Figure~\ref{fig:gallery-full} shows released variants from all six edit families for nine other source demonstrations.}
\label{fig:gallery}
\end{figure*}

\paragraph{Motion and edit completion.}
Three plausible edits in Fig.~\ref{fig:gallery} fail the robot-motion check. To measure the role of each check, we replayed the recorded decisions on the human audit, removing one check at a time (Table~\ref{tab:abl-main}). Removing motion raises the share of action-incompatible videos among accepted candidates from 3.3\% to 11.8\%. Removing the edit check has a different effect. The share of incomplete edits that the rule rejects drops from 57.9\% to 3.8\%. Without the edit check, the estimated action error actually falls from 3.3\% to 2.9\%, yet overall unusability rises from 7.2\% to 10.5\%. A copy can preserve every action and add no new information.

\begin{table}[!htbp]
\centering
\caption{\textbf{Removing any of these six checks raises the unusable share among accepted videos.} We replay each decision on the fresh human audit ($n=100$) using recorded check failures. Release rates use sampling weights. The last column measures how often each rule rejects edits that the reviewer marked incomplete. Full screening uses the released rule. The object and exposure checks never fire in this sample. Table~\ref{tab:abl-human} gives intervals and model judgments.}
\label{tab:abl-main}
\footnotesize
\setlength{\tabcolsep}{3pt}
\renewcommand{\arraystretch}{1.17}
\begin{tabularx}{\linewidth}{@{}>{\raggedright\arraybackslash}p{.235\linewidth}*{4}{>{\centering\arraybackslash}X}@{}}
\toprule
\rowcolor{scpaper}
Rule & \makecell{Release\\rate (\%)} & \makecell{Action-invalid\\among kept (\%)} & \makecell{Unusable\\among kept (\%)} & \makecell{Incomplete edits\\rejected (\%)} \\
\midrule
No screening & 100.0 & 23.9 & 21.3 & 0.0 \\
\rowcolor{scaccentsoft!66!white}
\textbf{Full screening} & \textbf{60.7} & \textbf{3.3} & \textbf{7.2} & \textbf{57.9} \\
\midrule
Without camera & 65.6 & 7.4 & 11.0 & 57.9 \\
Without motion & 66.5 & 11.8 & 9.8 & 57.9 \\
Without ghost & 62.8 & 6.6 & 10.4 & 57.9 \\
Without temporal & 65.8 & 6.6 & 10.9 & 57.9 \\
Without edit & 70.0 & 2.9 & 10.5 & 3.8 \\
Without start state & 64.8 & 4.6 & 9.0 & 54.0 \\
\bottomrule
\end{tabularx}
\end{table}

Removing any of the six active checks raises estimated unusability among accepts from 7.2\% to between 9.0\% and 11.0\%. An earlier study isolated motion and camera errors (Table~\ref{tab:checks-main}). Of 304 archived outputs, 253 passed preservation. The edit check rejected 23 of these, including 13 of 18 ineffective mild-lighting edits (App.~\ref{app:checks}).

\begin{table}[!htbp]
\centering
\caption{\textbf{Each check catches a different failure} (leave-one-out on a development snapshot that predates the final release rule). Gross motion faults: controlled replays with wrong robot motion; unusable accepts: of 29 model-labeled unusable videos. The edit check acts on near-copies instead (Sec.~\ref{sec:mechanisms}).}
\label{tab:checks-main}
\footnotesize
\setlength{\tabcolsep}{3pt}
\renewcommand{\arraystretch}{1.22}
\begin{tabularx}{\linewidth}{@{}>{\raggedright\arraybackslash}X>{\centering\arraybackslash}X>{\centering\arraybackslash}X>{\centering\arraybackslash}X@{}}
\toprule
\rowcolor{scpaper}
Checks & \shortstack{Release\\rate (\%)} & \shortstack{Gross motion\\faults caught (\%) $\uparrow$} & \shortstack{Unusable\\accepts (of 29) $\downarrow$} \\
\midrule
\rowcolor{scaccentsoft!66!white}
Historical rule & 71.3 & 60.0 & 2 \\
Without camera & 75.5 & 60.0 & \textbf{8} \\
Without motion & 83.7 & \textbf{8.9} & 2 \\
Without edit & 76.6 & 60.0 & 2 \\
\bottomrule
\end{tabularx}

\end{table}

\paragraph{Residual timing errors.}
We sampled 432 accepted videos by family and domain. Tracks were too short in 25. Among the remaining 407, an estimated 28\% lead or lag by at least two source frames after weighting by stratum (App.~\ref{app:phase}). The estimate is 12\% in simulation and 36\% in real footage. In real footage, tracking just one or two points per arm can make drift hard to distinguish from delay.

A separate audit compared when and where motion occurred in all 80,894 pairs. In 3,726 pairs (4.6\%), both signals indicated a shift of at least four \emph{render} frames from the expected lag of $-1$ frame. Short windows flagged another 5,998 pairs. In 11 of the 24 we inspected, the arm moved too little to judge whether the timing had changed. These counts tell us how many pairs warrant review. We kept the original release decisions (App.~\ref{app:timing-audit}).

\begin{figure}[!htbp]
\centering
\includegraphics[width=\textwidth]{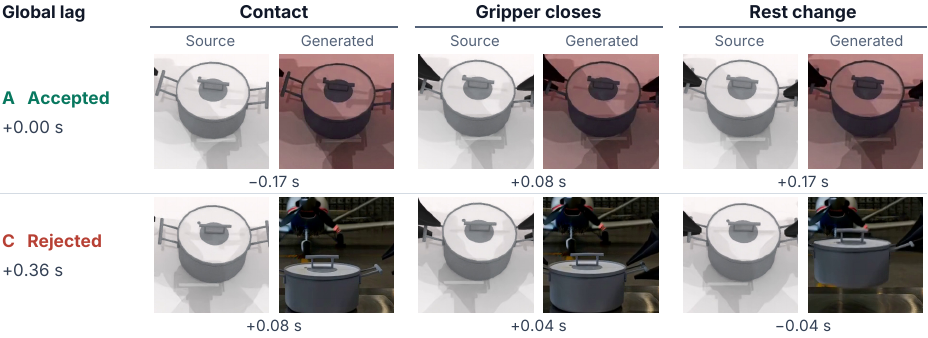}
\caption{\textbf{Source and generated frames at three interaction events.} The frozen rule accepted A and rejected C for incompatible actions. Figure~\ref{fig:temporal} shows case B. We chose these head-camera crops for legibility from 826 screened units in one run. They do not estimate error rates. The left column gives the global lag from cross-correlation. Each pair shows the lag of the pixel-change peak on the resampled source grid within a $\pm5$-frame window. Timing is qualitative. This signal distinguishes controlled replays shifted by $\pm6$ or $\pm12$ frames with AUROC $\le 0.58$. The generator supplies no joint states. Appendix~\ref{app:temporal} explains the automatic decisions and the timing estimates.}
\label{fig:temporal-action}
\end{figure}

In Fig.~\ref{fig:temporal-action}A the whole clip has zero lag, yet local changes peak at different times around contact and closure. The simulator gives us event times. In the render, pixel changes give only a rough estimate of when the gripper closes (App.~\ref{app:temporal}).

\paragraph{Can we detect a mistimed grasp?}
We shifted finger motion by 3, 6 or 12 frames in either direction in simulator replays. On 26 held-out trajectories, short windows flagged just one of 468 shifts. Our second test uses measured gripper opening to predict when a shift would change the image (App.~\ref{app:timing-audit}). It flagged 186 shifts and 18 of 780 intact edits. When we also changed the appearance, it caught only 43 of 156 shifts. Clips without a lag estimate count as unflagged. Neither test affected release. The temporal check used for release measures image warping. It can miss a smooth grasp that starts too soon.

\FloatBarrier
\clearpage
\subsection{From Individual Edits to Policy Success}
\label{sec:utility}

For a lighting request, a video must show the new lighting and still match the recorded grasp. The reviewer judges both on the same clip. We then ask which demonstrations gain variants and how well the resulting policies perform (Fig.~\ref{fig:utility-studies}).

\par\medskip
\noindent\begin{minipage}{\linewidth}
\captionsetup{type=figure}
\includegraphics[width=\linewidth]{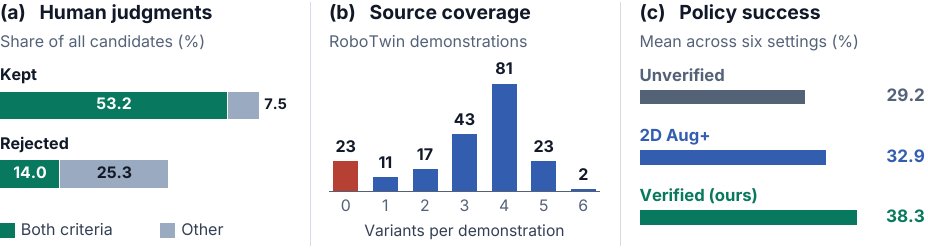}
\caption{\textbf{Screening misses some qualifying edits. On RoboTwin, 177 of 200 demonstrations gain a variant.} (a)~Weighted shares of the human audit population. Green marks videos that preserve the action labels and complete the edit. (b)~Number of verified variants per demonstration in a separate RoboTwin pool. (c)~Policy success over 3,600 trials per training set in that pool.}
\label{fig:utility-studies}
\end{minipage}\par

\paragraph{Which examples survive screening?}
The human audit holds one previously chosen attempt per request fixed, including start-state rejections. The estimated share meeting both criteria rises by 20.5 percentage points after screening (95\% interval from 11.0 to 29.2). We retain about four in five edits that the reviewer judged both action compatible and complete (Table~\ref{tab:joint-utility}).

\par\medskip
\noindent\begin{minipage}{\linewidth}
\captionsetup{type=table}
\caption{\textbf{Screening retains 79.2\% of the edits the reviewer judged compatible and complete.} Counts are raw. Estimates and 95\% bootstrap intervals use the sampling weights in App.~\ref{app:people}. The joint judgment differs from the reviewer's separate answer about overall usability.}
\label{tab:joint-utility}
\small
\setlength{\tabcolsep}{4pt}
\renewcommand{\arraystretch}{1.17}
\begin{tabularx}{\linewidth}{@{}Xrrrc@{}}
\toprule
\rowcolor{scpaper}
Reviewer judgment & Count & Total & Estimate (\%) & 95\% interval (\%) \\
\midrule
Joint rate before screening & 74 & 100 & 67.2 & 57.4 to 77.2 \\
Joint rate after screening (precision) & 53 & 60 & 87.7 & 78.4 to 95.9 \\
Share of qualifying clips kept (recall) & 53 & 74 & 79.2 & 69.7 to 89.2 \\
\bottomrule
\end{tabularx}
\end{minipage}\par

\paragraph{Which demonstrations gain a new view?}
On RoboTwin, 625 of 1,104 first attempts pass. Of 200 demonstrations, 16 have no candidate and seven have candidates that all fail. Both training sets retain the original observations of all 200 demonstrations. Pot and Bell each gain variants for 49 of 50 demonstrations. On Pot, even the largest gain over random selection leaves Verified behind 2D Aug+. On Bell, Verified leads 2D Aug+ by 24.1 points. Coverage alone would miss this difference (Table~\ref{tab:task-utility}).

\par\medskip
\noindent\begin{minipage}{\linewidth}
\captionsetup{type=table}
\caption{\textbf{Screening helps on all four tasks relative to random selection.} Sources count demonstrations with a verified edit out of 50 per task. We compute gains from unrounded counts over 900 episodes per task and arm. The 2D controls match counts by task, Unverified by source (App.~\ref{app:policy-all}).}
\label{tab:task-utility}
\small
\setlength{\tabcolsep}{3pt}
\renewcommand{\arraystretch}{1.15}
\begin{tabularx}{\linewidth}{@{}Xrrr*{3}{>{\centering\arraybackslash}p{.13\linewidth}}@{}}
\toprule
& \multicolumn{2}{c}{Training data} & \multicolumn{1}{c}{Verified} & \multicolumn{3}{c}{Gain over control (percentage points)} \\
\cmidrule(lr){2-3}\cmidrule(lr){4-4}\cmidrule(l){5-7}
Task & Sources & Variants & Success (\%) & Unverified & 2D Aug & 2D Aug+ \\
\midrule
Hammer & 43 & 187 & 15.8 & $+2.7$ & $+1.4$ & $-3.4$ \\
Bell & 49 & 165 & 77.7 & $+6.7$ & $+27.0$ & $+24.1$ \\
Pot & 49 & 182 & 31.0 & $+18.6$ & $-4.6$ & $-5.9$ \\
Bottles & 36 & 91 & 28.9 & $+8.6$ & $+10.4$ & $+6.9$ \\
\midrule
\rowcolor{scaccentsoft!66!white}
\textbf{All tasks} & 177 & 625 & 38.3 & $+9.1$ & $+8.6$ & $+5.4$ \\
\bottomrule
\end{tabularx}
\end{minipage}\par

\clearpage
\subsection{When Does Re-Rendering Help?}
\label{sec:mix}

If we already have the videos, which ones should we keep? If we have only the demonstrations, should we generate videos or use image augmentation? Figure~\ref{fig:utility-heat} compares the same screened videos with a random draw and with the strongest image augmentation we tested.

\par\medskip
\noindent\begin{minipage}{\linewidth}
\captionsetup{type=figure}
\includegraphics[width=\linewidth]{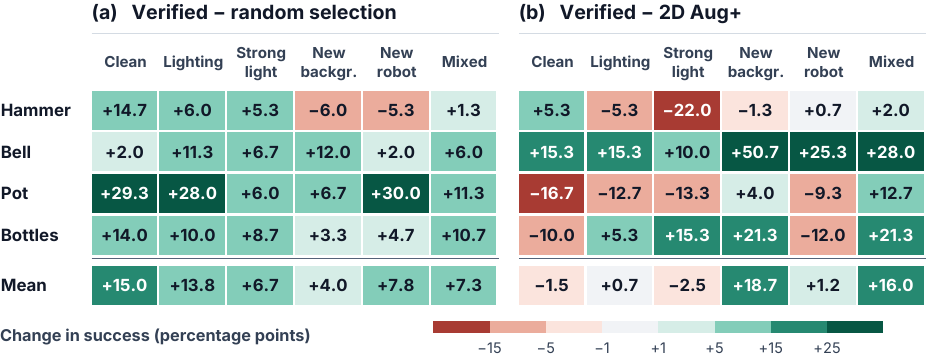}
\caption{\textbf{Verified wins 22 of 24 comparisons against random selection and 15 against 2D Aug+.} Each task uses 150 trials per training set and setting. The mean pools 600 trials. Positive values favor Verified. New robot changes appearance only. See Table~\ref{tab:utility-counts} for the counts.}
\label{fig:utility-heat}
\end{minipage}\par

\paragraph{Does one task explain the gains?}
Omitting any one task leaves a gain of 6.0 to 11.3 points over random selection. Against 2D Aug+, Bell alone contributes 217 extra successes, more than the net gain of 195. Without Bell, Verified trails by 0.8 points overall but still leads by 8.0 points on New background and 12.0 on Mixed. Both leads persist for each of the three training seeds. Across the other four settings, removing Bell leaves Verified 6.2 points behind 2D Aug+.

\par\medskip
\noindent\begin{minipage}{\linewidth}
\captionsetup{type=figure}
\includegraphics[width=\linewidth]{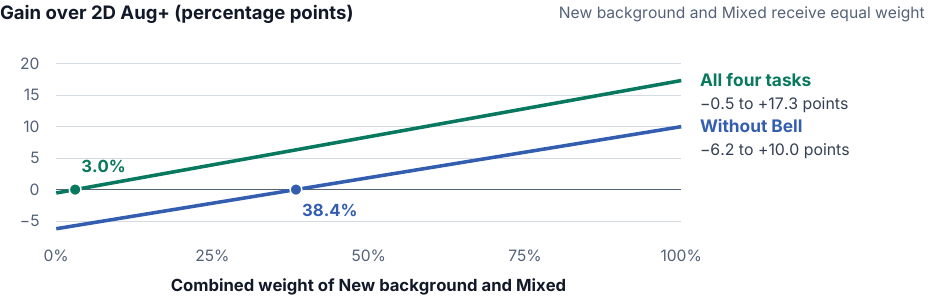}
\caption{\textbf{Omitting Bell moves the point of equal success from 3.0\% to 38.4\%.} We vary the combined weight of New background and Mixed, dividing the remaining weight equally among the four other settings. Each dot marks a tie with 2D Aug+ under that task mix (App.~\ref{app:utility}).}
\label{fig:utility-mix}
\end{minipage}\par

\paragraph{Would the improvement pay for generation?}
We chose these groups after seeing the results. Mixed also varies physics. The crossings in Fig.~\ref{fig:utility-mix} describe how the average changes with the weights we assign to the six settings. Neither crossing tells us when generation pays for itself.

Suppose the robot will make $N$ attempts, each success is worth $v$, and operating costs are equal. A positive gain $\Delta_w$ would justify spending up to $Nv\Delta_w$ more on data and training. With all tasks and settings weighted equally, Verified records 195 more successes than 2D Aug+ in 3,600 trials per arm. Without Bell, Verified records 22 fewer in 2,700 trials per arm. Table~\ref{tab:throughput} reports costs for a different pool. A comparison at equal total cost remains open.

\FloatBarrier
\section{Discussion}
\label{sec:discussion}

\paragraph{Would a realism score pick the right generator?}
A classifier may recognize a real kitchen without noticing that the bottle has left the table before the fingers close. In our pilot, ranking by the change in this score reversed the ranking by the share of edits that preserved motion and fulfilled the request (Fig.~\ref{fig:generator-tradeoff}).

\paragraph{What can one trajectory teach?}
Repainting a kitchen leaves the bottle within reach. Raising the table can put it above the grasp. ManyWorlds gained the most over 2D Aug+ on a new background. At a new table height or camera pose it did no better than 2D Aug (Tables~\ref{tab:policy-main} and~\ref{tab:extra-conditions}).

\paragraph{How much timing error can a policy tolerate?}
We can measure how often a check detects a shift (App.~\ref{app:timing-audit}). On Bottles, advancing the video by three frames during closure yielded 20 successes in 50 trials, the same count as aligned training and three fewer than shifting the approach (App.~\ref{app:interaction-probe}). One training seed and one shift size leave the tolerance threshold open.

\paragraph{How good is good enough?}
Consider a robot that works at a different counter each day. The new backgrounds may justify generating extra views even if a robot at a fixed station would gain little from them. On Pot, screening improves success by 18.6 points over random selection and still trails 2D Aug+ by 5.9 points. To predict which data to buy, we would measure the six properties in Table~\ref{tab:sample-quality}, coverage and cost, then test our prediction at equal budgets on held-out tasks.

\section{Conclusion}
\label{sec:conclusion}

ManyWorlds uses the recorded actions as labels and the video as evidence of how the scene responded. At fixed counts per demonstration, mean RoboTwin success rose from 29.2\% with random selection to 38.3\% with screening. On a real robot, screening improved success under three visual shifts. The gains over image augmentation depend on the tasks and conditions the robot faces. We release \nRel video-action pairs across \nEmb embodiments. Each pair links the edited frames to their source times and includes a record of the checks we applied.

\section{Limitations}
\label{sec:limitations}

We tested one policy architecture on four RoboTwin tasks with three seeds, reusing the Verified runs. We used one random draw for Unverified. The three training seeds measure variation in training on that draw. They do not measure variation across draws. The real-robot rates pool three policy families on two tasks in one lab. One success changes a pooled rate by 1.7 percentage points (Table~\ref{tab:real-robot}). Transfer to unseen robots remains untested.

We compared generators with their native inputs, so their rankings could change with the input format. We calibrated the release checks on single-view H3 outputs. The human audit covered 60 accepted clips, too few to estimate precision for every edit family. Reviewers agreed less often on edit completion than on action compatibility. The hand can hide the moment of contact (App.~\ref{app:interaction-probe}). Only two of 410 wrist-camera edits passed both checks, so we paired each edited external view with the original wrist view (App.~\ref{app:policy}).

For a recorded grasp, the video shows how the bottle responded when the fingers closed. If the robot chooses a different action, we have no such recording.

\clearpage
\section{Future Directions}
\label{sec:future}

\begin{figure}[!htb]
\centering
\includegraphics[width=\linewidth]{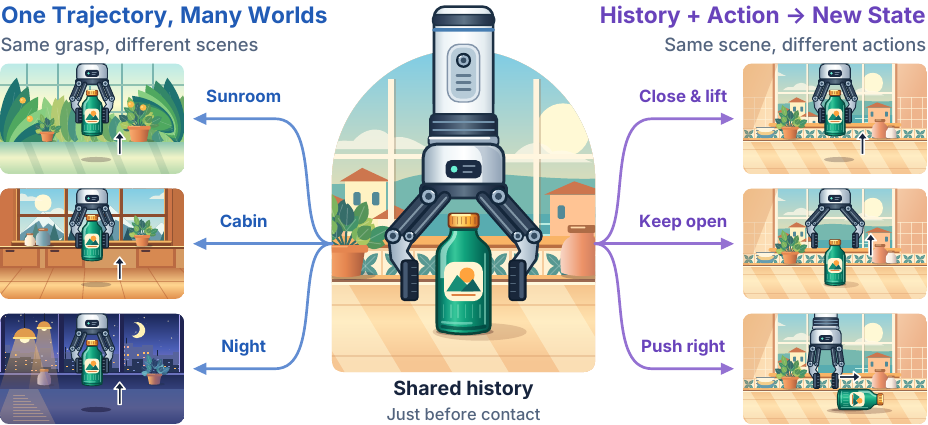}
\caption{\textbf{One world, many futures.} On the left, ManyWorlds edits a complete recording of a successful lift. On the right, given only the history and a new command, a future model would predict whether the bottle rises, stays put, or tips over. All scenes are illustrations.}
\label{fig:bottle-futures}
\end{figure}

Pause the demonstration just before the fingers close (Fig.~\ref{fig:bottle-futures}). ManyWorlds changes the kitchen while keeping the grasp fixed. What if we kept the kitchen fixed and changed the grasp?

\paragraph{Can the edited past give away the future?}
We could replay an identical history in simulation, choose one of the three actions at random and edit each complete video with the same request. On held-out scenes, could a classifier predict the choice above chance from edited frames \emph{before} the decision? Such a result would reveal clues a policy could use in training but never observe at execution.

\paragraph{From motion to contact.}
If the fingers close three frames later, will the bottle slip? We would track the fingertips and bottle to time first contact, lift and release. Touch sensors could verify contact during occlusion.

\paragraph{A cross-embodiment world model.}
Forward kinematics gives the finger positions (Sec.~\ref{sec:motivation-inputs}). We would extend action-conditioned video prediction~\cite{zhou2026tau0wm} to model physical state $s$, observations $o$, and contacts $c$ jointly,
\begin{equation}
\label{eq:future-transition}
  (s_{t+1},\,o_{t+1},\,c_{t+1}) \sim
  p_\theta(\,\cdot\mid h_t,a_t,b,\ell\,).
\end{equation}
Language $\ell$ and actions could seed a new scene. For this grasp, history $h_t$ supplies images, proprioception and past actions. Predicting how far the fingers close under $a_t$ requires the robot geometry and controls in $b$, which also specifies camera calibration.

\paragraph{Learning online from alternative actions.}
Following SuperMimic~\cite{liao2026supermimic}, we would train a policy in short rollouts of learned dynamics. A 3D scene would stream RGB and depth from wrist and external cameras. At each control step, predicted collisions and contact forces could help the policy respond to slip between frames.

With a held-out gripper~\cite{chen2026xeworld}, we would vary closure time along a fixed arm path and compare predicted contact times, bottle paths and success rates with robot measurements.

One trajectory lets us see the same grasp in many kitchens. We want to pause it, let the robot choose another action, and see the world respond.

\clearpage
{
\small
\pdfbookmark[1]{References}{mw.references}
\phantomsection\label{mw:references}
\bibliographystyle{ieeenat_fullname}
\bibliography{main}
}
\clearpage
\appendix
\setcounter{table}{0}
\setcounter{figure}{0}
\renewcommand{\thesection}{\Alph{section}}
\renewcommand{\thesubsection}{\thesection.\arabic{subsection}}
\renewcommand{\thetable}{S\arabic{table}}
\renewcommand{\thefigure}{S\arabic{figure}}
\pdfbookmark[1]{Appendix}{mw.appendix}
\phantomsection\section*{Appendix}\label{mw:appendix}
\noindent\textbf{Reader's guide.}
For policy results by task, see App.~\ref{app:policy-all}. For human judgments and timing errors, see Apps.~\ref{app:people}, \ref{app:phase}, and~\ref{app:timing-audit}. Appendix~\ref{app:conditioning-route} compares the inputs explored in Sec.~\ref{sec:motivation-inputs}. See the \hyperref[mw:contents]{main contents} for all sections or go directly to the \hyperref[sec:future]{world model proposal}.

\begingroup
\definecolor{appTocBlue}{HTML}{1E5686}
\newcommand{\apptocsec}[2]{%
  \noindent\makebox[1.5em][l]{\textbf{\textcolor{appTocBlue}{\ref{#1}}}}%
  \hyperref[#1]{\textbf{\textcolor{appTocBlue}{#2}}}\,\dotfill\,\pageref{#1}\par\vspace{2.5pt}%
}
\newcommand{\apptocsub}[2]{%
  \noindent\hspace*{1.5em}\makebox[2.2em][l]{\textcolor{appTocBlue}{\ref{#1}}}%
  \hyperref[#1]{\textcolor{appTocBlue}{#2}}\,\dotfill\,\pageref{#1}\par\vspace{1.5pt}%
}
{\footnotesize
\apptocsec{app:edit-design}{Detailed Verifier Implementation}
\apptocsub{app:edit-families}{Edit Families and Strengths}
\apptocsub{app:metrics}{Metric Implementation}
\apptocsub{app:motion}{Motion Check Redesign}
\apptocsec{app:dataset}{Dataset Schema and Additional Galleries}
\apptocsub{app:format}{Release Format}
\apptocsub{app:more-results}{Visual Examples and Dataset Coverage}
\apptocsec{app:audits}{Screening Rules and Independent Audits}
\apptocsub{app:snapshots}{Screening Conditions and Audit Splits}
\apptocsub{app:human}{Held-Out Audit}
\apptocsub{app:reference}{Controlled Reference Faults for Quality Screening}
\apptocsub{app:temporal}{Temporal and Contact Evidence}
\apptocsub{app:timing-audit}{Auditing Motion Timing in Accepted Pairs}
\apptocsec{app:policy-root}{Full Policy Tables and Auxiliary Protocols}
\apptocsub{app:policy}{Downstream Policy Evaluation: Protocol and Limits}
\apptocsub{app:policy-all}{Task Results and Auxiliary Comparisons}
\apptocsub{app:utility}{Policy Gains Across Tasks and Settings}
\apptocsub{app:selection}{How Many Videos Can a Matched Control Replace?}
\apptocsub{app:interaction-probe}{Does a Three-Frame Shift Matter More During Grasping?}
\apptocsec{app:checks}{Historical Ablations and Component Studies}
\apptocsub{app:ablations}{Verifier and Component Ablations}
\apptocsec{app:generators}{Generator Pilots and Multi-View Exploration}
\apptocsub{app:conditioning-route}{What H3 Sees in the Paired Input Study}
\apptocsub{app:rvbench-history}{Four Generators on Shared Requests}
\apptocsub{app:external-engine-audit}{External Engine Reproducibility and Applicability Audit}
\apptocsub{app:robot-mask-multiview}{Multi-View Conditioning Exploration: Source-Robot Masks}
}
\endgroup

\section{Detailed Verifier Implementation}
\label{app:edit-design}
We detail the requests, metrics and motion checks used in Sec.~\ref{sec:metrics}.
\subsection{Edit Families and Strengths}
\label{app:edit-families}

Moving the target or making a bottle wider than the gripper can open would invalidate the grasp. We reserve width changes for diagnostics. Table~\ref{tab:edit-strength} gives the requests by family and strength. For strong object edits we ask Qwen3.8-27B for a replacement that fits the grasp and check it before generation.

\paragraph{Compositional edits.}
We combine two or three families, choosing strength separately for each. For example, a kitchen can change along with the lighting and distractors. We apply the same release rule and report these requests separately from the six families. Of \nCombo combinations, \nRelCombo pass. Figures~\ref{fig:gallery-rest-a} and~\ref{fig:gallery-rest-b} show six more embodiments, including the UR5 with a WSG-50 gripper.

\subsection{Metric Implementation}
\label{app:metrics}

\paragraph{Robot keypoints.}
We use $J$ keypoints per robot: the origin of every arm link, the wrist, the gripper base, and the two fingertips. We project them with the calibrated camera and mark a keypoint invisible in frame $t$ when the robot itself or scene geometry occludes it according to the simulator depth buffer (on DROID, we check self-occlusion only). CoWTracker~\cite{lai2026cowtracker} is initialized in the first generated frame at the ground-truth positions; TAPNext++~\cite{jung2026tapnextpp}, whose re-detection handles the long occlusions of wrist views, repeats the measurement. We report $\mathrm{PCK}_\delta$ for $\delta\in\{0.01,0.02,0.05\}$, the mean normalized error, and, for the end-effector point, the mean error and the dynamic-time-warping distance between tracked and ground-truth trajectories, which separate constant offsets from timing errors.

\paragraph{Robot mask IoU.}
We prompt SAM~3.1~\cite{carion2025sam3} with the box of $M_1^{r}$ in the first generated frame, propagate forward, and report the mean IoU against $M_t^{r}$, which catches missing or extra robot parts that sparse keypoints miss. For comparison we also report masks from SAM~3.1's text-concept prompt (``robot arm''), which needs no ground-truth box.

\paragraph{Why no gripper-state metric.}
We tried to read the open/closed state of the gripper directly from video and validated every reader on source videos against the recorded finger joints: fingertip distance from the tracker, SAM~2.1 fingertip masks, LocateAnything~\cite{locateanything} finger boxes, Qwen3.8-27B on zoomed crops, and linear probes on DINOv3 features of the crops. At 480p a Panda fingertip spans about 10 pixels, and no reader reaches a balanced accuracy of 0.8 on any of the six embodiments with the inputs available on a generated video (best: 0.76, Aloha with the VLM). A silhouette probe reaches 0.84 on Panda only when given ground-truth masks and gripper centers, which a generated video does not provide. We therefore score the consequences of the grasp through contact F1 (Sec.~\ref{sec:metrics}), object trajectory, and passive stability rather than the finger state itself.

\paragraph{Limitation: gripper timing is not gated.}
We also tried a source-relative timing check that never reads the gripper state. It crops the gripper region in $V$ and $\hat V$ with identical per-frame geometry, computes a per-frame change signal (DINOv3 crop-feature distance to the previous frame, base-compensated optical flow, or pixel difference), and takes the cross-correlation lag of $\hat V$ against $V$ within $\pm 24$ frames of each source transition. On the reference videos, edited positives (612 arm tracks, including robot-appearance edits) are not separated from replays with the gripper shifted by 6 or 12 frames: AUROC $\le 0.53$ on RoboCasa and $\le 0.58$ on RoboTwin for every signal and crop size, and the median estimated lag of a 12-frame shift is 0. A 12-frame shift changes a gripper crop by at most $1.7/255$ on average, the change signal is dominated by arm and background motion, and lighting edits perturb its timing more than a real shift does. Because such replays leave object poses and contact unchanged, none of the gated metrics detects them either (AUROC 0.43--0.62). Gripper timing is therefore not gated.

\paragraph{Object trajectory and presence.}
With the SAM~2.1 object track that also feeds the contact metric, $E_{\mathrm{obj}}=\frac{1}{T}\sum_t\|\hat o_t-o_t\|/D$, and presence is the fraction of frames whose tracked mask has IoU $>0.1$ with $M_t^{o}$. The track is seeded once, on the first frame where $M_t^{o}$ is non-empty, with $M_t^{o}$ itself; if the prompt misses the object, presence records the failure; we never re-prompt later frames. A swap has no source mask of the new object, so SAM~3.1 is prompted on the render with the Proposer's name for it and the source object's box on that frame enlarged by 20\%, and its best-overlapping instance seeds the track; if it finds none, the text-only SAM~3.1 mask inside the enlarged source box is used, on the first frame from then on where it is non-empty, and if that is empty too the object counts as absent ($E_{\mathrm{obj}}=1$, rejected). Of the 985 scored production swaps, 764 are seeded from the box, 34 by the text fallback, and 17 find no object; the other 170 skip the object check, 166 of them because the real source's object mask failed its quality check, as in the other families.

\paragraph{Edit magnitude.}
We compute the mean per-frame DreamSim~\cite{fu2023dreamsim} distance inside the region $R_f$ that family $f$ should change, $Q_{\mathrm{str}}=\frac{1}{T}\sum_t d(V_t\odot R_f,\hat V_t\odot R_f)$: the full frame for lighting, everything outside the dilated robot and object masks for scene, material, and distractors, and the robot mask for robot appearance. Masked-out pixels are filled with mid-gray in both videos. A copy of the source scores zero.

\paragraph{Reference fidelity.}
In the source-plus-reference track we segment the referenced background or prop in the generated frames with SAM~3.1 text prompts and report the cosine similarity of DINOv3~\cite{simeoni2025dinov3} features between the segmented region and the reference image, $Q_{\mathrm{ref}}=\frac{1}{8}\sum_{i=1}^{8}\cos(\phi(\hat V_{t_i}\odot\hat M_{t_i}),\phi(I_{\mathrm{ref}}))$, with DreamSim as a second measure.

\paragraph{Generated-video detector.}
A video can escape the simulator look and still carry generator artifacts. We evaluate the strongest open detectors on AIGVDBench~\cite{ma2026aigvdbench}, all trained only on general-domain real and generated video, on held-out real robot footage and on robot videos generated by models outside our comparison, fix the most accurate one before scoring, and report its probability $p_{\mathrm{auth}}$ that a video is authentic. We feed it short-side center crops at 256 pixels with near-lossless encoding. Even the selected detector (UnivFD~\cite{ojha2023univfd}) separates real from generated robot video only moderately (AUROC 0.75 on 309 held-out real and 200 Wan2.2 videos), and its scores also differ between real sources, so we report $p_{\mathrm{auth}}$ only as a within-source difference between models, as a diagnostic, and exclude it from the usable-rate gate.

\paragraph{Set-level distance.}
Because every model receives identical sources and requests, generated sets are content-matched across models, and differences in distance to real footage reflect rendering. We report JEDi~\cite{luo2024jedi}, a polynomial-kernel MMD on V-JEPA~2.1~\cite{murlabadia2026vjepa21} ViT-L clip features, which tracks human judgments better and needs far fewer samples than I3D FVD~\cite{unterthiner2018fvd,ge2024contentbias}, between each model's outputs and the pooled real footage, with two anchors: the source simulator videos and two disjoint halves of the real pool. We use it only to compare models on the same sources and never in the usable decision.

\paragraph{Targeted physics checks.}
\emph{Shape consistency}: a rigid object changes its projected area only as geometry dictates, so $E_{\mathrm{shape}}=\frac{1}{T}\sum_t|\log(\hat A_t/\hat A_1)-\log(A_t/A_1)|$ with $\hat A_t$ and $A_t$ the tracked and ground-truth mask areas. \emph{Passive-object stability}: in frames where the ground-truth object moves less than 1\,mm per frame (before the grasp and after placement), we report the tracked centroid displacement divided by $D$. \emph{Background stability}: for fixed cameras we track a $16\times16$ grid outside the dilated robot and object masks with CoWTracker and report the mean displacement from the first frame divided by $D$; we skip wrist and moving cameras. \emph{Failure-mode checklist}: in the style of RBench~\cite{deng2026rbench}, Qwen3.8-27B answers whether parts float or penetrate and whether the robot structure is distorted. We run the VideoPhy-2~\cite{bansal2025videophy2} rater with its released prompt for comparison only; its automatic rater correlates weakly with human physical-commonsense ratings.

\paragraph{Preprocessing.}
Before any realism feature extraction we resize all videos, real, simulated, and generated, to a common resolution and frame rate and re-encode them with the same codec and bitrate, so that compression cannot separate classes: 10\,fps, center square crop, area downscale to 176 pixels (below the short side of every source) and upscale to 224, H.264 at a constant 400\,kbit/s, at most 10\,s. The probe is trained on 1{,}164 real videos from seven collections (DROID, RoboMIND 2.0, AgiBot World, BridgeData V2, and three Open X-Embodiment subsets) and 1{,}161 simulator videos from RoboCasa, RoboTwin, and LIBERO; 309 real and 289 simulator videos are held out by episode.

\subsection{Motion Check Redesign}
\label{app:motion}

The redesign below yields the motion rule in Sec.~\ref{sec:metrics} and Table~\ref{tab:thresholds}.

\paragraph{Why the first check failed.}
The first production pass compared the tracked render with the source keypoints $k_t^j$ ($\mathrm{PCK}_{0.05}$, Table~\ref{tab:thresholds}, fallback row). On real sources $k_t^j$ is itself a CoWTracker track, so every tracker failure on the source counts against the render, and a normalization by the tracker's ceiling on the source only partly corrects for it. Of 24 renders rejected by this check alone, the model-based annotator judged 14 usable.

\paragraph{Symmetric check.}
We track the same queries in $V$ and $\hat V$ (long side 448 pixels, up to 120 frames). We pair finite tracks by keypoint and direction. When both directions are available, the forward pass covers the first half and the backward pass the rest. A lone direction covers the full clip. We score only positions marked visible in the source. Coverage is the fraction of those positions with paired tracks. PCK is the fraction of scored positions with distance below $\delta D$. Among the variants we compared (Table~\ref{tab:motion-auroc}), $\delta=0.03$ separates edited positives from 8\,cm offsets and 0.3 time warps best and is close to the best on generated videos; filtering tracks by forward-backward consistency removes exactly the large errors the check should catch, and end-effector statistics are more sensitive to small offsets but weaker on generated videos. The threshold $0.6701$ maximizes balanced accuracy between usable labeled videos and the large reference errors subject to passing at least 90\% of edited positives and of usable videos (Sec.~\ref{sec:verifier}). If the score is unavailable or coverage falls below 30\%, we use the fallback in Sec.~\ref{sec:metrics}.

\begin{table}[!t]
\centering
\caption{\textbf{Motion-score performance} (AUROC) on edited positives, controlled perturbations, and model-labeled videos.}
\label{tab:motion-auroc}
\footnotesize
\setlength{\tabcolsep}{3pt}
\begin{tabularx}{\linewidth}{@{}>{\hsize=1.9\hsize\raggedright\arraybackslash}X>{\hsize=0.82\hsize\centering\arraybackslash}X>{\hsize=0.82\hsize\centering\arraybackslash}X>{\hsize=0.82\hsize\centering\arraybackslash}X>{\hsize=0.82\hsize\centering\arraybackslash}X>{\hsize=0.82\hsize\centering\arraybackslash}X@{}}
\toprule
\rowcolor{scpaper}
Motion score & 8\,cm & \makecell{Warp\\0.3} & 4\,cm & \makecell{Grip.\\$\pm$12} & Model \\
\midrule
PCK$_{0.05}$ vs.\ source keypoints & 0.93 & 0.88 & 0.65 & -- & 0.80 \\
\quad normalized by source ceiling & \textbf{1.00} & 0.93 & 0.76 & -- & 0.70 \\
Symmetric PCK$_{0.05}$ & 0.96 & 0.98 & 0.81 & 0.61 & \textbf{0.90} \\
Symmetric PCK$_{0.03}$ (used) & 0.97 & \textbf{1.00} & 0.85 & \textbf{0.65} & 0.88 \\
Symmetric, fwd-bwd filtered & 0.88 & 0.79 & 0.81 & 0.50 & 0.89 \\
End-effector median error & 0.96 & 0.95 & \textbf{0.98} & 0.24 & 0.87 \\
Flow in the robot mask & 0.84 & 0.71 & 0.82 & 0.35 & 0.82 \\
\bottomrule
\end{tabularx}

\end{table}

\noindent\textbf{Applicability domain and rescue.}\;The symmetric check errs mostly where few points are tracked. We define its domain from quantities available before labeling: at least five tracks, coverage at least 0.5, a two-finger gripper (not the multi-finger hands of RoboMIND 2.0, Dexora, or Galaxea), a third-person or head camera, and not a robot-appearance edit. On 225 labeled generated videos (118 model labels, 22 audited rejections, and 85 further production renders, all labeled by the same model-based annotator, Claude Opus 5.5, shown source and generated frames side by side with scores and decisions hidden), it falsely rejects 4 of 70 usable videos inside the domain and 26 of 102 outside. Outside the domain, a rejection by the motion check alone therefore also needs Qwen3.8-27B, shown eight source-render frame pairs side by side, to judge the motions different ($p_{\mathrm{same}}\le0.1483$); the threshold, chosen leave-one-dataset-out to keep at least 90\% of the rejections of unusable videos, is 0.148 in 9 of 12 folds. Table~\ref{tab:motion-rules} compares the rules. The pre-start-state screening rule drops the rescue: on the development audit (App.~\ref{app:human}), 45\% of rescued basic-rule accepts were judged unusable (18 of 41, Opus), against 16\% of accepts that passed the motion check. The domain was proposed after an error analysis of the first labels; on the labels added afterwards its in-domain false rejection is 3 of 22, not 1 of 48, and without the 85 production labels the rescue still halves false rejections (16 to 8) at three more misses (13 to 16).

\begin{table}[!htbp]
\centering
\caption{\textbf{Motion-rule comparison} on reference errors and generated-video audits.}
\label{tab:motion-rules}
\footnotesize
\setlength{\tabcolsep}{3pt}
\begin{tabularx}{\linewidth}{@{}>{\raggedright\arraybackslash}p{0.40\columnwidth}>{\centering\arraybackslash}X>{\centering\arraybackslash}X>{\centering\arraybackslash}X>{\centering\arraybackslash}X@{}}
\toprule
\rowcolor{scpaper}
Motion rule & \makecell{False rej.\\/ 172} & \makecell{Missed\\/ 53} & \makecell{Ref. missed\\/ 85} & Release \\
\midrule
One-way source PCK$_{0.05}$ & -- & -- & 18 & 22.8K \\
Symmetric PCK$_{0.03}$ (no rescue) & 30 & 15 & 37 & 21.8K \\
Symmetric PCK$_{0.03}$ + selective VLM rescue & \textbf{15} & 18 & 37 & 23.3K \\
\midrule
\multicolumn{5}{@{}l}{\emph{Rejected alternatives}} \\
Outside the domain: VLM only & 12 & 34 & -- & -- \\
$+$ DTW timing veto & 38 & 9 & 37 & 19.4K \\
$+$ VLM veto on accepted renders & 36 & 10 & -- & 21.4K \\
\bottomrule
\end{tabularx}

\end{table}

\paragraph{What the motion check cannot see.}
A veto on accepted renders by the timing offset of a dynamic-time-warping alignment, or by a VLM asked whether the motions agree or an extra arm appears, catches five or six more unusable renders but falsely rejects six to eight more usable ones, so neither is gated. Renders that pass the motion check but receive $p_{\mathrm{same}}<0.026$ (3 of 119 in the production sample, 2 of them unusable) illustrate a residual failure mode. This diagnostic neither determines release nor appears in the public metadata.

\section{Dataset Schema and Additional Galleries}
\label{app:dataset}
\subsection{Release Format}
\label{app:format}

Table~\ref{tab:public-schema} gives the fields distributed with each accepted pair in Sec.~\ref{sec:dataset}.

\begin{table}[!t]
\centering
\caption{\textbf{Public metadata schema} for ManyWorlds-Dataset-81K (80,894 accepted pairs across 6,413 distinct sources and 235 tar shards).}
\label{tab:public-schema}
\footnotesize
\setlength{\tabcolsep}{3pt}
\begin{tabularx}{\columnwidth}{@{}>{\raggedright\arraybackslash}p{0.40\columnwidth}X@{}}
\toprule
\rowcolor{scpaper}
Field / artifact & Stored contents and release scope \\
\midrule
\texttt{alignment.rule} & Resampling rule (\texttt{generator\_\-frame\_\-indices} for all pairs). \\
\texttt{alignment.source\_\-frame\_\-index} & Source frame index per generated frame; indexes actions on the original clock. \\
\texttt{gate.rule} & Frozen release verdict (\texttt{gate\_\-rule\_\-v11/accepted}). \\
\texttt{gate.scores}, \texttt{gate.thresholds} & Available per-check scores, thresholds, and skipped-check records. \\
\texttt{evidence.all\_checks} & True when camera, motion, object, and edit are all scored (63,512 pairs). \\
\texttt{evidence.strict} & True when symmetric motion also lies in its validated domain (20,990 pairs). \\
\texttt{evidence.motion} & Motion tier used (\texttt{v8}: 73,629; \texttt{v7}: 1,862; \texttt{off}: 5,403). \\
Source tar NPZ & Source state and action arrays stored once per distinct source trajectory. \\
Not distributed & Source RGB videos, rejected candidates, full retry chains, and post-hoc lag or \texttt{p\_\-same\_\-motion} flags. \\
\bottomrule
\end{tabularx}
\end{table}

\paragraph{From a shard to a training example.}
Retrieve the video and source arrays from the same index record. If a generated frame points to source frame 20, use action 20 even if the edited clip is shorter. Rescaling time again would shift the labels.

\paragraph{Choosing a subset.}
The release contains 80,894 accepted pairs. Of these, 63,512 have scores for every check and 20,990 also satisfy the strict motion-domain criterion (Table~\ref{tab:coverage}). Filtering to the strict subset changes which robots and edits are represented, so compare training sets by both pair counts and distinct source trajectories.

\paragraph{Scope of reproduction.}
We export LeRobot v2.1~\cite{cadene2024lerobot} or HDF5 internally. The public shards omit the rejected candidates, attempt histories, judgments and stratum weights needed for Tables~\ref{tab:precision} and~\ref{tab:precision-full}.

\paragraph{Production costs.}
Table~\ref{tab:throughput} combines logged render and tracking times with estimates for scoring. The base checks cost an estimated 43 GPU-seconds per attempt. We charge for temporal metrics at three processes per GPU, and for the extra-arm and start-state checks on the attempts they assess. Missing times contribute zero. We count \nRenderLogged render timings across \nAttempts attempts. Totals include retries and \nSuperseded renders superseded by later attempts. They exclude policy training.

Three denominators matter for interpreting throughput. We divide total GPU time by the number of attempts to estimate the cost of a render with its checks. For the release rate we count each request once, even when the generator makes several attempts. Finally, dividing the same total time by the number of released pairs gives about 201 GPU-seconds per pair. The merged records include 583 accepted policy variants added without their rejected counterparts. This accounting describes the merged collection and cannot price the separate selection experiment in Sec.~\ref{sec:utility}.

\paragraph{Temporal phase error.}
\label{app:phase}
A render that runs ahead of or behind its source pairs frames with the wrong actions. We estimate this from the keypoint tracks the motion check already computes on source and render (forward from the first and backward from the last frame, at the gate stride of $\lceil N/120\rceil$ source frames): per unit, the constant lag $L$ that minimizes the mean keypoint distance between render frame $t$ and source frame $t-L$ ($|L|\le 10$ tracker frames, sub-frame by a parabola), in source frames and in ms at the source rate, and a banded DTW alignment for offsets that vary along the clip. On replays with known offsets, all 147 edited positives (true lag 0) give $|L|<0.5$ frames (90th percentile 0.2), and the 56 0.3 time warps get the right sign and their mean offset to within 0.15 tracker frames (median). We sampled 432 accepted units by family and domain. Tracks were too short for 25 of them. The estimates below are post hoc and do not change the stored indices or the release decision.

Across the remaining 407 units, weighted by stratum (Table~\ref{tab:phase}), renders lead their labels by a median of one source frame (53\,ms); $|L|$ has median 1.3, 90th percentile 4.4, and 99th percentile 22 frames (258\,ms and 1.0\,s), and 28\% are off by two or more frames (12\% sim, 36\% real), against 82\% of motion-check rejects. The lead holds in every family and without resampling (sources of at most 120 frames), and grows along the clip (median DTW offset $-0.35$ frames in the first half, $-1.0$ in the second), consistent with motion that speeds up rather than a constant shift. On real sources the estimate rests on one or two end-effector keypoints per arm and has no known-answer test; a quarter of real units fail a consistency check (position and velocity lags differ by more than a tracker frame or hit the search bound), and without them the real 90th percentile is 3.4 frames. The estimates do not cover videos without usable tracks.

\begin{table}[!t]
\centering
\caption{\textbf{Temporal phase error} between rendered and source robot tracks, measured in source frames ($L<0$: render leads). Production values are population-weighted.}
\label{tab:phase}
\footnotesize
\setlength{\tabcolsep}{3pt}
\begin{tabularx}{\linewidth}{@{}>{\hsize=1.9\hsize\raggedright\arraybackslash}X>{\hsize=0.85\hsize\centering\arraybackslash}X>{\hsize=0.85\hsize\centering\arraybackslash}X>{\hsize=0.85\hsize\centering\arraybackslash}X>{\hsize=0.85\hsize\centering\arraybackslash}X>{\hsize=0.85\hsize\centering\arraybackslash}X>{\hsize=0.85\hsize\centering\arraybackslash}X@{}}
\toprule
\rowcolor{scpaper}
Set & $n$ & med.\ $L$ & med.\ $|L|$ & p90 $|L|$ & p90 ms & ${\geq}2$ fr. \\
\midrule
Edited replays (lag 0) & 147 & $-0.01$ & 0.03 & 0.20 & 12 & 0\% \\
\midrule
Released, sim & 216 & $-0.79$ & 0.90 & 2.21 & 130 & 12\% \\
Released, real & 191 & $-1.09$ & 1.61 & 5.84 & 327 & 36\% \\
Released, all & 407 & $-0.96$ & 1.26 & 4.39 & 258 & 28\% \\
\midrule
Rejected, motion passed & 143 & $-1.30$ & 2.10 & 10.1 & 986 & 54\% \\
Rejected by motion & 135 & $-1.73$ & 10.0 & 20.0 & 1226 & 82\% \\
\bottomrule
\end{tabularx}

\end{table}

\subsection{Visual Examples and Dataset Coverage}
\label{app:more-results}

We distinguish two kinds of coverage. Source coverage in Sec.~\ref{sec:utility} counts demonstrations with a selected variant. Evidence coverage in Table~\ref{tab:coverage} counts released pairs with the scores needed to evaluate them. Both can change when we restrict training to a subset.

Every released pair has scores for the camera, start state, extra robot parts, temporal artifacts, edit and exposure. The object check requires a reliable source track. The motion check can fall back to one-way keypoint agreement or lack evidence if tracking fails. Overall, \pAllChecks\% of pairs have all four core scores and \pPartial\% have partial evidence. Only \pStrict\% also meet the strict motion criterion. On the fresh tests the judges flag fewer unusable videos in the strict group than in the remaining group with all four scores (Table~\ref{tab:precision-tiers}).

\begin{table}[!t]
\centering
\caption{\textbf{Evidence coverage and release tiers} among pairs accepted by the final rule. All-check and strict columns are percentages of each row\textquoteright s released pairs. The strict flag requires the motion check\textquoteright s validated-domain test, which was run on the single-family requests of the first source pools; RoboCOIN and YAM, added later, and compositional requests carry no strict flag, and the other zero rows lie outside the domain (App.~\ref{app:motion}).}
\label{tab:coverage}
\footnotesize
\setlength{\tabcolsep}{4pt}
\begin{tabularx}{\linewidth}{@{}p{0.40\linewidth}>{\centering\arraybackslash}X>{\centering\arraybackslash}X>{\centering\arraybackslash}X@{}}
\toprule
\rowcolor{scpaper}
Collection & Released & \makecell{All checks\\(\%)} & \makecell{Strict\\(\%)} \\
\genCoverageRows
\bottomrule
\end{tabularx}

\end{table}

Figures~\ref{fig:family-pipelines} and~\ref{fig:gallery} show examples of both accepted and rejected edits. Figure~\ref{fig:gallery-full} covers nine embodiments. Figures~\ref{fig:gallery-rest-a} and~\ref{fig:gallery-rest-b} add six more. Tables~\ref{tab:family-gate} and~\ref{tab:edit-strength} give rates and requests by family. Table~\ref{tab:dataset-compare} compares datasets, and Table~\ref{tab:method-compare} compares methods. See Table~\ref{tab:throughput} for the cost of generation and verification and Table~\ref{tab:ablation} for component studies.

\begin{paperfloat}[!tbp]{table}{*}
\centering
\caption{\textbf{Release and rejection by edit family and strength} under the frozen production rule. Rates use all requests. A unit can fail multiple checks. Mod.\ denotes moderate strength, Start the start-state check and Time the temporal check. Bold marks the most frequent check failure per family.}
\label{tab:family-gate}
\scriptsize\setlength{\tabcolsep}{1.2pt}
\renewcommand{\arraystretch}{1.34}
\begin{tabularx}{\linewidth}{@{}lrrr*{7}{>{\centering\arraybackslash}X}c*{2}{>{\centering\arraybackslash}X}r@{}}
\toprule
\rowcolor{scpaper}
& & & & \multicolumn{3}{c}{Released (\%)} & \multicolumn{8}{c}{Check failures among rejected units (\%)} \\
\cmidrule(lr){5-7}\cmidrule(l){8-15}
\rowcolor{scpaper}
Family & Requests & Released & \makecell{Rate\\(\%)} & Mild & Mod. & Strong & Start & Camera & Motion & Object & Edit & Ghost & Time & Visibility \\
\midrule
\genFamilyRows
\bottomrule
\end{tabularx}

\end{paperfloat}

\begin{figure*}[!t]
\paperfloatinlinetrue
\input{fig/supplementary/dataset/gallery_rest_a}
\par\vspace{8pt}
\begin{minipage}[t]{\linewidth}
\begin{paperfloat}[!htbp]{table}{}
\centering
\caption{\textbf{Robot video-action dataset comparison.} Views count visual appearances per trajectory; S/R denotes simulated/real data; screened data pass automatic checks against recorded actions. Held-out model judges still flag 16--20\% of released pairs as unusable (Table~\ref{tab:precision}); ReShoot is compared in Table~\ref{tab:method-compare}.}
\label{tab:dataset-compare}
\footnotesize
\setlength{\tabcolsep}{3pt}
\begin{tabularx}{\linewidth}{@{}>{\raggedright\arraybackslash}p{0.26\columnwidth}>{\centering\arraybackslash}X>{\centering\arraybackslash}X>{\centering\arraybackslash}X>{\centering\arraybackslash}X>{\centering\arraybackslash}X@{}}
\toprule
\rowcolor{scpaper}
Dataset & Traj. & Robots & Domain & Views & Screened \\
\midrule
Open X-Embodiment~\cite{openx2023} & 1M+ & 22 & R & 1 / traj. & -- \\
DROID~\cite{khazatsky2024droid} & 76k & 1 & R & 1 / traj. & -- \\
RoboMIND 2.0~\cite{hou2025robomind2} & 310k & 6 & R & 1 / traj. & -- \\
RoboTwin 2.0~\cite{chen2025robotwin2} & 100k+ & 5 & S & Randomized & -- \\
\midrule
ManyWorlds-\nRelK{}K & \nSrcRel & \nEmb & S/R & \pRelPerTraj{} / traj. & per sample \\
\bottomrule
\end{tabularx}

\end{paperfloat}

\end{minipage}
\end{figure*}

\begin{figure*}[!t]
\paperfloatinlinetrue
\input{fig/supplementary/dataset/gallery_rest_b}
\par\vspace{8pt}
\begin{paperfloat}[!tbp]{table}{*}
\centering
\caption{\textbf{Edit families and strengths} used in the released request set.}
\label{tab:edit-strength}
\footnotesize
\setlength{\tabcolsep}{4pt}
\begin{tabularx}{\linewidth}{@{}>{\raggedright\arraybackslash}X>{\raggedright\arraybackslash}p{0.235\linewidth}>{\raggedright\arraybackslash}p{0.235\linewidth}>{\raggedright\arraybackslash}p{0.245\linewidth}@{}}
\toprule
\rowcolor{scpaper}
Family & Mild & Moderate & Strong \\
\midrule
Scene & walls and backdrop repainted (\eg, forest-green matte paint) & different room around the same work surface (\eg, red-brick farmhouse, home library) & different environment (\eg, industrial workshop, garden patio, restaurant kitchen) \\
Lighting & slight warm, cool, or pink tint, brightness almost unchanged & hard directional light (low sun, window blinds, side spotlight) & dim night scene lit by a single lamp \\
Material & work surface only (\eg, light oak, green marble) & work surface and cabinet fronts or table sides & every static surface \\
Distractors & one small object far from the robot and the task path & three everyday objects at the far edges of the work surface & many objects on the free work surface and in the background \\
Robot appearance & new matte color of the outer shells & new paint finish (gloss, two-tone, stripes) & new material (wood, copper, gold), geometry fixed \\
Object & new color, at least $60^\circ$ in hue from the source & new material (steel, oak, glazed porcelain) & different category, size ratio within 0.8--1.25 \\
\bottomrule
\end{tabularx}

\end{paperfloat}

\end{figure*}

\Needspace{11\baselineskip}
\paragraph{Reading the release and rejection rates.}
Table~\ref{tab:family-gate} uses two different denominators. For example, among scene requests we released about half of the videos. Of the requests we rejected, 70\% failed the camera check and 61\% failed the motion check. These percentages overlap because the same edit can move both the camera and the arm. In lighting edits the corresponding pattern is different. The edit check fires on 45\% of rejections, while the camera check fires on 23\%. In the lighting row of Fig.~\ref{fig:family-pipelines}, the two requests differ. The released video shows the requested spotlight. The rejected video lacks the slight tint we asked for in that scene. A high release rate for a family can hide poor coverage of requests at a particular strength. We report the rates by strength alongside each family total.

\FloatBarrier
\section{Screening Rules and Independent Audits}
\label{app:audits}
Section~\ref{sec:verifier} summarizes the frozen evaluation and its audit design. Here we record the full split construction, frozen-judge protocol, human calibration, historical development and pre-start-state snapshots, controlled reference faults, and temporal/contact evidence. The development set informed the design of the checks, and the controlled faults isolate individual failure modes.
\subsection{Screening Conditions and Audit Splits}
\label{app:snapshots}

For the comparison in Sec.~\ref{sec:verifier}, we distinguish the \emph{tests activated by a screening condition} from the historical order in which they were implemented. Table~\ref{tab:snapshots} gives the rule differences relevant to each reported comparison. The early ablation snapshot covers \nFrame requested source/edit units and includes units whose VLM rescue decision was still pending; it is a separate accounting frame from the final \nGen-request release. Consequently, do not compare its raw release counts with later frozen-release counts as though they were evaluated on identical complete attempts.

\begin{table}[!htbp]
\centering
\caption{\textbf{Screening-condition definitions} for the development and held-out comparisons.}
\label{tab:snapshots}
\footnotesize
\setlength{\tabcolsep}{3pt}
\begin{tabularx}{\columnwidth}{@{}>{\raggedright\arraybackslash}p{0.20\columnwidth}>{\raggedright\arraybackslash}p{0.30\columnwidth}>{\raggedright\arraybackslash}X@{}}
\toprule
\rowcolor{scpaper}
Condition & Motion decision & Other enabled / changed checks \\
\midrule
Basic + rescue & symmetric PCK with VLM override outside the well-tracked domain & camera, object motion, edit completion, exposure; no temporal/ghost/initial-state checks \\
Extended checks & same motion + rescue & adds hidden-arm ghost detection, temporal consistency, and visibility checks \\
Pre-start-state & symmetric PCK; \emph{no} rescue & ghost detection for all applicable sources; tightened material-background criterion, plus extended checks \\
\textbf{Full screening} & same, no rescue & all preceding checks plus detection of prematurely completed initial task state \\
\bottomrule
\end{tabularx}

\end{table}

\subsection{Held-Out Audit}
\label{app:human}

Claude Opus 5.5 supplied the first 120 calibration labels. We used these labels to choose checks, so performance on them is in-sample. We compared candidate rules on a separate development set, then evaluated a frozen rule on fresh test 1. Failures on that test motivated the start-state check. We chose its threshold on the development set and evaluated the final rule on fresh test 2. Each fresh sample excludes every source trajectory used in earlier audits. Human reviewers assessed a stratified sample from fresh test 2 (Table~\ref{tab:human-calibration}).

\paragraph{Judges and prompt.}
Claude Opus 5.5 judges every unit and GPT-5.6 a stratified subset, independently and blind to the generator, the scores, and the gate decision. Both use one frozen annotation prompt and see one contact sheet per unit: 8 time-aligned source/generated frame pairs, a robot-crop strip with the source end-effector marked, the task, and the requested edit. They answer, for gross failures only (offsets of a few cm or lags of a few frames count as the same), whether the robot, the camera, and the manipulated object behave as in the source, whether a ghost, extra, or vanishing robot part appears, and whether the edit is applied; a unit is usable only if all of these hold and the action is visible. Fine motion is evaluated only on the known-answer replays of Sec.~\ref{sec:verifier}.

\paragraph{Development audit (calibrates the pre-start-state rule).}
\devN units (300 accepted by the basic rule with motion rescue, 100 rejected; GPT-5.6 on \devNgpt), drawn from 78 strata (decision $\times$ simulated or real $\times$ family $\times$ motion evidence) with all sources of earlier label sets excluded. Candidate modifications to the extended-checks baseline and their threshold grids were registered before any tradeoff was computed; grids were set by leave-one-collection-out validation over 12 collections, and a change was kept only if it lowered false accepts under both judges (Table~\ref{tab:v10-dev}). Removing the rescue, the ghost check on all sources ($p_{\mathrm{arm}}\ge0.5$), and the material background bar (0.043) were kept; an object bar of 0.10 was not (it lowers Opus but not GPT false accepts, as the residual object failures are appearance changes with tiny trajectory errors). A keep-region LPIPS bar added after this table (LPIPS-augmented candidate) is not released; the test reports it only as a declared ablation.

\begin{table}[!t]
\centering
\caption{\textbf{Development-set ablation of screening decisions.} All rates are percentages. FA: false accepts among released units; agreeing: restricted to judge agreement. Estimates are optimistic relative to held-out evaluation.}
\label{tab:v10-dev}
\footnotesize
\setlength{\tabcolsep}{3pt}
\begin{tabularx}{\linewidth}{@{}>{\raggedright\arraybackslash}p{0.35\columnwidth}>{\centering\arraybackslash}X>{\centering\arraybackslash}X>{\centering\arraybackslash}X>{\centering\arraybackslash}X>{\centering\arraybackslash}X@{}}
\toprule
\rowcolor{scpaper}
Condition & FA Opus & FA GPT & \makecell{FA\\agreeing} & Retained & Released \\
\midrule
Basic + rescue & 18.0 & 8.2 & 8.7 & 88.0 & 75.3\% \\
Extended checks & 15.6 & 8.2 & 8.5 & 85.3 & 70.1\% \\
\quad remove motion rescue & 14.3 & 7.8 & 7.9 & 82.0 & 66.6\% \\
\quad ghost check on all sources & 14.6 & 6.2 & 6.0 & 84.6 & 68.2\% \\
\quad material BG threshold 0.043 & 15.2 & 6.6 & 6.6 & 84.6 & 69.3\% \\
\quad object threshold 0.10 (rejected) & 14.9 & 8.4 & 8.6 & 84.8 & 68.9\% \\
\textbf{Pre-start-state (three changes)} & \textbf{13.1} & \textbf{4.0} & \textbf{3.1} & 80.6 & \textbf{64.2\%} \\
\quad + keep-region LPIPS (post hoc) & 11.6 & 1.8 & 2.1 & 79.3 & 62.2\% \\
\bottomrule
\end{tabularx}

\end{table}

\noindent\textbf{Fresh test 1 (tests the frozen pre-start-state rule).}\;With the pre-start-state screening rule frozen, 300 audit-frame units were drawn (seed fixed in advance) from the 18{,}700 scored units left after excluding every source trajectory of the development audit, the reserved calibration-source sets, the model labels, and the Sec.~\ref{sec:verifier} replays (2{,}307 trajectories; the sample has 286 distinct ones, none shared): 225 accepted and 75 rejected by the post-hoc LPIPS-augmented candidate, stratified by simulated or real source $\times$ family ($\times$ inside or outside the motion check's domain for accepts) with square-root allocation; the pre-start-state condition accepts \auditNpass of them. Opus judges all 300 (4 unsure, dropped), GPT-5.6 a stratified 100. Each stratum is weighted by $N_h/n_h$ onto the audit frame, with Wilson 95\% intervals on the Kish effective sample size and stratified paired bootstrap intervals for differences between rules on the same videos. \emph{Agreeing} rows give the failure rate among units on which both judges give the same usable answer (A if either says A); this is not an intersection and can exceed a judge's rate, so Table~\ref{tab:precision-full} gives the intersection (both flag) and union (either flags) bounds.

\paragraph{Results.}
Table~\ref{tab:fresh} lists false accepts for the basic-with-rescue, extended, and pre-start-state conditions on the same videos, split post hoc (after judging, not pre-registered) by their effect on the sample. To make the split, every false accept whose object answer was ``different'' was re-asked a two-part question (does the object \emph{behave} differently, or only \emph{look} different?), with the same sheets and judges. \emph{Action-invalid} (A): the robot, camera, robot parts, or object behavior differ, so the recorded action is a wrong label. \emph{Appearance-only} (B): an unrequested appearance change (recolor, identity swap with the same motion, scene change) or a missing edit, with the action intact. Relative to the basic rule with rescue, the pre-start-state condition lowers Opus false accepts by \auditGain, entirely in A (14.8 to 9.6); B is flat, as no check targets it. Under GPT ($+0.4$ points) and among agreeing units ($-0.8$) there is no measurable gain, and the development estimates (Table~\ref{tab:v10-dev}) did not hold out. The pre-start-state condition retains 80\% of the units Opus judges usable; 41.5\% of its rejects are usable under Opus (74\% under GPT). Opus and GPT agree on 76 of 100 units ($\kappa=$\auditKappaTest; \auditKappa on the development subset).

\begin{table}[!htbp]
\centering
\caption{\textbf{Fresh test 1 audit results.} All rates are percentages. A/B denotes action-invalid / appearance-only failures; the split is post hoc. Agreeing restricts to units where both judges agree. \cinote}
\label{tab:fresh}
\footnotesize
\setlength{\tabcolsep}{3pt}
\begin{tabularx}{\linewidth}{@{}>{\raggedright\arraybackslash}X>{\raggedright\arraybackslash}X>{\centering\arraybackslash}X>{\centering\arraybackslash}X>{\centering\arraybackslash}X@{}}
\toprule
\rowcolor{scpaper}
Rule & Judge & \makecell{False\\accept} & \makecell{A: action\\invalid} & \makecell{B: appearance\\only} \\
\midrule
basic + rescue & Opus & \cival{20.0}{15}{26} & \cival{14.8}{11}{20} & \cival{4.6}{3}{8} \\
 & GPT & \cival{15.1}{9}{25} & \cival{5.8}{2}{14} & \cival{6.9}{3}{15} \\
 & agreeing & \cival{9.4}{4}{19} & \cival{4.7}{2}{13} & \cival{4.7}{2}{13} \\
\midrule
extended checks & Opus & \cival{17.5}{13}{23} & \cival{12.1}{8}{17} & \cival{4.8}{3}{8} \\
 & GPT & \cival{14.2}{8}{24} & \cival{4.5}{2}{12} & \cival{7.1}{3}{16} \\
 & agreeing & \cival{7.8}{3}{18} & \cival{3.0}{1}{11} & \cival{4.8}{2}{14} \\
\midrule
\textbf{pre-start-state} & Opus & \cival{\textbf{15.5}}{11}{21} & \cival{\textbf{9.6}}{6}{14} & \cival{\textbf{5.2}}{3}{9} \\
 & GPT & \cival{\textbf{15.5}}{9}{26} & \cival{\textbf{4.9}}{2}{13} & \cival{\textbf{7.8}}{3}{17} \\
 & agreeing & \cival{8.6}{4}{19} & \cival{3.3}{1}{12} & \cival{5.2}{2}{15} \\
\bottomrule
\end{tabularx}

\end{table}

\paragraph{Goal-state leakage and the start-state check (final rule).}
Of the 22 Opus-judged action-invalid false accepts under the pre-start-state condition on fresh test 1, 14 (5.9 of the 9.6 weighted points) start with the task partly done: the manipulated object or a copy is at its goal from the first frames (flowers already in the vase, a pen in the holder, toast on the plate), or the robot and object run ahead of the source (5 of 10 on the development set). The object check misses these renders because the tracked object still moves as in the source, and the motion, ghost, and temporal checks look at the robot. The rest are robot paths (3--4), camera re-framings (2--3), and ghost parts (1--2). Because this failure was found on fresh test 1, that sample no longer tests a rule that targets it. We show Qwen3.8-27B the source at 1\% and 99\% and the render at 1\% and 10\%, rounding each fraction of the last frame index to the nearest integer. Given the task and edit, it ignores the arm and requested change and checks whether the object or a copy already shows the final state in the render but not at the start of the source. We compute $p_{\mathrm{leak}}$ as the probability mass for yes divided by the combined mass for yes and no among the returned first-token candidates (0.054 GPU-s per attempt). The threshold was chosen on the development audit by leave-one-collection-out over a grid $\{0.9,\dots,0.1\}$, minimizing weighted Opus action-invalid accepts plus half the weighted usable rejects; all 12 folds pick 0.3. The check leaves the reference-video results unchanged (synthetic negatives start as the source does) and costs 3 usable model-labeled videos (Sec.~\ref{sec:verifier}).

\paragraph{Fresh test 2 (tests the frozen full screening).}
After the bar was frozen, we drew 300 new audit-frame units (seed 20261013) from the full screening pick: 200 accepted, 50 rejected only by the start-state check (oversampled), and 50 other rejects, stratified as in fresh test 1; their 288 source trajectories are disjoint from the development audit, fresh test 1, and every other label set (2{,}594 trajectories excluded). Opus judges all 300 and GPT-5.6 a stratified 100 with the same prompt, extended by the two-part object question, so the A/B split is asked directly rather than re-asked. 

Before judging we fixed the adoption rule: adopt full screening if the paired change in Opus action-invalid accepts (full screening $-$ pre-start-state, same videos; pre-start-state accepts the start-state-only rejects) has a 95\% upper bound below zero and the GPT point change is not positive. It holds: $-3.2$ points (interval: $-3.9$ to $-2.5$) under Opus, $-2.6$ (interval: $-3.9$ to $-1.3$) under GPT; on the \ftNov-unit overlap, $-1.8$ (interval: $-3.0$ to $-0.6$) for pairs both judges flag and $-3.7$ (interval: $-5.1$ to $-2.3$) for pairs either flags; appearance-only accepts are unchanged ($-0.3$ under each judge), and retention of Opus-usable units falls from 81.2\% to 79.6\%. 

Of the 50 start-state-only rejects, 37 of 49 are unusable under Opus (31 action-invalid) and 16 of 25 under GPT, so about one in four is a usable video. These intervals cover the sampling of these 300 videos, not judge error; the whole change comes from the oversampled stratum. The judges agree on usability for \ftAgree of the \ftNov units both answered (one Opus answer was unsure; $\kappa=\ftKappa$, Table~\ref{tab:judges}). In 19 only Opus calls the unit unusable, 15 of them for an object out of place or moving differently (14 action-invalid under Opus); in 10 only GPT does, 7 of them for an appearance or edit problem. Of the 22 units both call unusable, both judges call 13 action-invalid. Camera answers agree best ($\kappa=0.85$); the ghost and edit questions are rarely flagged, so their $\kappa$ is near zero. Table~\ref{tab:strata} gives the sample design. Table~\ref{tab:precision-full} gives every rule on both fresh samples; full screening on fresh test 1 replicates the direction (Opus action-invalid 9.6 to 7.9, GPT 4.9 to 3.8) but is not held out.

\begin{table*}[!tbp]
\centering
\captionsetup{skip=5pt}
\caption{\textbf{Precision and coverage across fresh samples.} Weighted percentages; daggered findings were not held out. Dashes mark inapplicable or unreported entries. Ranges in the unverified action-invalid row of test 1 bound uncertain labels; they are not sampling intervals. \cinote}
\label{tab:precision-full}
\footnotesize
\setlength{\tabcolsep}{4pt}
\footnotesize
\setlength{\tabcolsep}{2.5pt}
\renewcommand{\arraystretch}{1.295}
\renewcommand{\cival}[3]{\mbox{#1\textsubscript{\normalfont\color{scmuted}\fpeval{#3-#2}}}}
\begin{tabularx}{\linewidth}{@{}>{\hsize=1.8\hsize\raggedright\arraybackslash}X >{\hsize=0.55\hsize\centering\arraybackslash}X>{\hsize=0.8\hsize\centering\arraybackslash}X >{\hsize=0.975\hsize\centering\arraybackslash}X>{\hsize=0.975\hsize\centering\arraybackslash}X >{\hsize=0.975\hsize\centering\arraybackslash}X>{\hsize=0.975\hsize\centering\arraybackslash}X>{\hsize=0.975\hsize\centering\arraybackslash}X>{\hsize=0.975\hsize\centering\arraybackslash}X@{}}
\toprule
\rowcolor{scpaper}
 & \multicolumn{2}{c}{Coverage} & \multicolumn{2}{c}{All labelled units} & \multicolumn{4}{c}{\shortstack{Overlap: same units,\\weights and denominator}} \\
\cmidrule(lr){2-3}\cmidrule(lr){4-5}\cmidrule(lr){6-9}
\rowcolor{scpaper}
Condition & census & sample & Opus & GPT & Opus & GPT & both flag & either flags \\
\midrule
\multicolumn{9}{@{}l}{\emph{Fresh test 2} · unusable among released (overlap: 99 units)} \\
No screening & 99.0 & \cival{100.0}{98}{100} & \cival{34.3}{28}{41} & \cival{26.5}{17}{38} & \cival{37.8}{27}{50} & \cival{26.5}{17}{38} & \cival{16.2}{9}{27} & \cival{48.1}{37}{60} \\
Basic + rescue & 75.3 & \cival{73.5}{67}{79} & \cival{24.3}{19}{31} & \cival{21.6}{13}{33} & \cival{32.1}{22}{44} & \cival{21.6}{13}{33} & \cival{11.0}{5}{21} & \cival{42.7}{31}{55} \\
Extended checks & 71.3 & \cival{68.5}{62}{74} & \cival{21.5}{16}{28} & \cival{20.6}{13}{32} & \cival{28.2}{19}{40} & \cival{20.5}{12}{32} & \cival{8.8}{4}{18} & \cival{39.9}{29}{52} \\
Pre-start-state & 65.4 & \cival{66.1}{60}{72} & \cival{19.3}{14}{25} & \cival{22.5}{14}{34} & \cival{24.2}{15}{36} & \cival{22.4}{14}{34} & \cival{9.6}{5}{19} & \cival{36.9}{26}{49} \\
\rowcolor{scaccentsoft!66!white}
\textbf{Full screening} & 61.5 & \cival{62.1}{56}{68} & \cival{15.8}{11}{22} & \cival{19.8}{11}{32} & \cival{20.4}{12}{33} & \cival{19.8}{11}{32} & \cival{6.4}{2}{16} & \cival{33.8}{23}{47} \\
\midrule
\multicolumn{9}{@{}l}{\emph{Fresh test 2} · action-label-invalid among released (overlap: 99 units)} \\
No screening & --- & --- & \cival{25.0}{20}{31} & \cival{12.4}{6}{22} & \cival{28.0}{19}{40} & \cival{12.3}{6}{22} & \cival{10.5}{5}{20} & \cival{29.8}{20}{42} \\
Basic + rescue & --- & --- & \cival{13.7}{10}{19} & \cival{6.1}{2}{15} & \cival{23.4}{15}{35} & \cival{6.0}{2}{15} & \cival{3.7}{1}{12} & \cival{25.7}{17}{38} \\
Extended checks & --- & --- & \cival{12.8}{9}{18} & \cival{6.8}{3}{16} & \cival{21.9}{14}{33} & \cival{6.6}{3}{15} & \cival{4.1}{1}{12} & \cival{24.4}{16}{36} \\
Pre-start-state & --- & --- & \cival{10.2}{7}{15} & \cival{7.4}{3}{16} & \cival{17.3}{10}{28} & \cival{7.2}{3}{16} & \cival{4.5}{1}{13} & \cival{20.1}{12}{31} \\
\rowcolor{scaccentsoft!66!white}
\textbf{Full screening} & --- & --- & \cival{7.0}{4}{12} & \cival{4.8}{2}{14} & \cival{14.3}{7}{26} & \cival{4.8}{2}{14} & \cival{2.7}{1}{11} & \cival{16.4}{9}{28} \\
\midrule
\multicolumn{9}{@{}l}{\emph{Fresh test 1} · unusable among released (overlap: 100 units; $^{\dagger}$ retrospective)} \\
No screening & 99.0 & \cival{100.0}{99}{100} & \cival{29.9}{25}{36} & \cival{18.9}{12}{28} & \cival{28.3}{20}{38} & \cival{18.9}{12}{28} & \cival{11.4}{6}{19} & \cival{35.8}{27}{46} \\
Basic + rescue & 75.3 & \cival{75.7}{70}{80} & \cival{20.0}{15}{26} & \cival{15.1}{9}{25} & \cival{18.2}{11}{29} & \cival{15.1}{9}{25} & \cival{7.7}{3}{16} & \cival{25.7}{17}{37} \\
Extended checks & 71.3 & \cival{72.7}{67}{78} & \cival{17.5}{13}{23} & \cival{14.2}{8}{24} & \cival{15.7}{9}{26} & \cival{14.2}{8}{24} & \cival{6.5}{3}{15} & \cival{23.4}{15}{34} \\
Pre-start-state & 65.4 & \cival{66.5}{61}{72} & \cival{15.5}{11}{21} & \cival{15.5}{9}{26} & \cival{15.6}{9}{26} & \cival{15.5}{9}{26} & \cival{7.1}{3}{16} & \cival{24.0}{15}{36} \\
\rowcolor{scaccentsoft!66!white}
\textbf{Full screening}$^{\dagger}$ & 61.5 & \cival{63.7}{58}{69} & \cival{13.1}{9}{18} & \cival{14.8}{8}{26} & \cival{14.9}{8}{26} & \cival{14.8}{8}{26} & \cival{6.1}{2}{15} & \cival{23.6}{15}{36} \\
\midrule
\multicolumn{9}{@{}l}{\emph{Fresh test 1} · action-label-invalid among released (overlap: 100 units; $^{\dagger}$ retrospective)} \\
No screening & --- & --- & 21.9--23.0 & 8.9--9.9 & 17.5--18.8 & 8.9--9.9 & 6.2--7.5 & 20.2--21.2 \\
Basic + rescue & --- & --- & \cival{14.8}{11}{20} & \cival{5.8}{2}{14} & \cival{11.7}{6}{21} & \cival{5.8}{2}{14} & \cival{3.8}{1}{11} & \cival{13.7}{8}{23} \\
Extended checks & --- & --- & \cival{12.1}{8}{17} & \cival{4.5}{2}{12} & \cival{9.0}{4}{18} & \cival{4.5}{2}{12} & \cival{2.5}{1}{9} & \cival{11.0}{6}{20} \\
Pre-start-state & --- & --- & \cival{9.6}{6}{14} & \cival{4.9}{2}{13} & \cival{8.2}{4}{17} & \cival{4.9}{2}{13} & \cival{2.8}{1}{10} & \cival{10.4}{5}{20} \\
\rowcolor{scaccentsoft!66!white}
\textbf{Full screening}$^{\dagger}$ & --- & --- & \cival{7.9}{5}{12} & \cival{3.8}{1}{12} & \cival{7.2}{3}{16} & \cival{3.8}{1}{12} & \cival{1.5}{0}{8} & \cival{9.5}{4}{19} \\
\bottomrule
\end{tabularx}

\end{table*}

\begin{table}[!htbp]
\centering
\captionsetup{skip=5pt}
\caption{\textbf{Opus vs.\ GPT-5.6 on the overlap} (fresh test 2: \ftNov units, fresh test 1: 100; unweighted). Agree: share of units with the same answer; $\kappa$: Cohen's kappa; Opus / GPT: \% of fresh-test-2 units each judge flags. Rare flags (ghost, edit) give $\kappa$ near zero despite high agreement.}
\label{tab:judges}
\footnotesize
\setlength{\tabcolsep}{3pt}
\renewcommand{\arraystretch}{1.28}
\begin{tabularx}{\linewidth}{@{}>{\hsize=1.8\hsize\raggedright\arraybackslash}X >{\hsize=0.8667\hsize\centering\arraybackslash}X>{\hsize=0.8667\hsize\centering\arraybackslash}X >{\hsize=0.8667\hsize\centering\arraybackslash}X>{\hsize=0.8667\hsize\centering\arraybackslash}X >{\hsize=0.8667\hsize\centering\arraybackslash}X>{\hsize=0.8667\hsize\centering\arraybackslash}X@{}}
\toprule
\rowcolor{scpaper}
 & \multicolumn{4}{c}{Fresh test 2} & \multicolumn{2}{c}{Fresh test 1} \\
\cmidrule(lr){2-5}\cmidrule(lr){6-7}
\rowcolor{scpaper}
Flag & Agree & $\kappa$ & Opus & GPT & Agree & $\kappa$ \\
\midrule
Unusable & 71\% & 0.38 & --- & --- & 76\% & 0.31 \\
Action-invalid & 78\% & 0.41 & --- & --- & 87\% & 0.42 \\
\midrule
Robot different & 91\% & 0.36 & 10 & 5 & 88\% & 0.11 \\
Camera different & 99\% & 0.85 & 4 & 3 & 99\% & 0.85 \\
Object different & 78\% & 0.47 & 36 & 20 & 87\% & 0.41 \\
Ghost part & 96\% & 0.00 & 4 & 0 & 97\% & 0.00 \\
Edit not done & 95\% & -0.02 & 2 & 3 & 92\% & 0.29 \\
\bottomrule
\end{tabularx}

\end{table}

\begin{table}[!htbp]
\centering
\caption{\textbf{Fresh-test-2 sampling design} by decision group and domain. $N_h$: population units; $n_h$: reviewed units; $n_{\mathrm{eff}}$: Kish effective sample size; GPT superscripts identify the GPT subset.}
\label{tab:strata}
\footnotesize
\setlength{\tabcolsep}{3pt}
\renewcommand{\arraystretch}{1.24}
\begin{tabularx}{\linewidth}{@{}>{\hsize=2.0\hsize\raggedright\arraybackslash}X>{\hsize=1.0\hsize\raggedright\arraybackslash}X >{\hsize=0.8\hsize\centering\arraybackslash}X>{\hsize=0.8\hsize\centering\arraybackslash}X>{\hsize=0.8\hsize\centering\arraybackslash}X >{\hsize=0.8\hsize\centering\arraybackslash}X>{\hsize=0.8\hsize\centering\arraybackslash}X@{}}
\toprule
\rowcolor{scpaper}
Group & Domain & $N_h$ & $n_h$ & $n_h^{\mathrm{GPT}}$ & $n_{\mathrm{eff}}$ & $n_{\mathrm{eff}}^{\mathrm{GPT}}$ \\
\midrule
Final gate: accept & real & 13{,}205 & 127 & 38 & 123.4 & 37.3 \\
Final gate: accept & sim & 5{,}805 & 73 & 22 & 68.4 & 20.2 \\
Start-state-only reject & real & 954 & 32 & 17 & 31.7 & 16.9 \\
Start-state-only reject & sim & 260 & 18 & 8 & 17.4 & 7.7 \\
Other reject & real & 6{,}120 & 27 & 10 & 26.5 & 9.8 \\
Other reject & sim & 4{,}275 & 23 & 5 & 22.3 & 4.9 \\
\midrule
\rowcolor{scaccentsoft!66!white}
All (46 strata) & & 30{,}619 & 300 & 100 & 224.9 & 66.7 \\
\bottomrule
\end{tabularx}

\end{table}

\begin{table}[!t]
\centering
\caption{\textbf{Evidence tiers among pairs released by full screening} (weighted percentages). Share gives each evidence tier\textquoteright s fraction of released pairs; domain shares are not reported. \cinote}
\label{tab:precision-tiers}
\footnotesize
\renewcommand{\arraystretch}{1.16}
\setlength{\tabcolsep}{3pt}
\renewcommand{\arraystretch}{1.24}
\begin{tabularx}{\linewidth}{@{}>{\hsize=0.55\hsize\raggedright\arraybackslash}X>{\hsize=1.65\hsize\raggedright\arraybackslash}X >{\hsize=0.96\hsize\centering\arraybackslash}X >{\hsize=0.96\hsize\centering\arraybackslash}X>{\hsize=0.96\hsize\centering\arraybackslash}X >{\hsize=0.96\hsize\centering\arraybackslash}X>{\hsize=0.96\hsize\centering\arraybackslash}X@{}}
\toprule
\rowcolor{scpaper}
& & & \multicolumn{2}{c}{Unusable (\%)} & \multicolumn{2}{c}{Action-invalid (\%)} \\
\cmidrule(lr){4-5}\cmidrule(lr){6-7}
\rowcolor{scpaper}
Test & Evidence / domain & Share (\%) & Opus & GPT & Opus & GPT \\
\midrule
Test 2 & strict tier & 39 & \cival{11.8}{6}{21} & \cival{8.0}{2}{26} & \cival{4.9}{2}{12} & \cival{4.5}{1}{21} \\
Test 2 & all checks, non-strict & 44 & \cival{17.9}{11}{28} & \cival{24.0}{12}{43} & \cival{9.1}{4}{18} & \cival{6.4}{2}{22} \\
Test 2 & partial evidence & 17 & \cival{19.4}{9}{37} & \cival{36.3}{13}{68} & \cival{6.2}{2}{21} & \cival{0.0}{0}{33} \\
Test 2 & sim & --- & \cival{11.7}{6}{21} & \cival{24.9}{11}{47} & \cival{3.3}{1}{11} & \cival{10.2}{3}{30} \\
Test 2 & real & --- & \cival{17.6}{12}{25} & \cival{17.5}{9}{33} & \cival{8.7}{5}{15} & \cival{2.4}{0}{13} \\
\midrule
Test 1 & strict tier & 40 & \cival{9.0}{5}{17} & \cival{11.4}{4}{29} & \cival{7.9}{4}{15} & \cival{0.0}{0}{13} \\
Test 1 & all checks, non-strict & 43 & \cival{16.4}{10}{26} & \cival{25.9}{13}{46} & \cival{8.7}{4}{17} & \cival{9.4}{3}{27} \\
Test 1 & partial evidence & 16 & \cival{14.6}{6}{31} & \cival{0.0}{0}{25} & \cival{6.0}{2}{20} & \cival{0.0}{0}{25} \\
Test 1 & sim & --- & \cival{10.8}{6}{20} & \cival{2.3}{0}{18} & \cival{7.5}{3}{16} & \cival{0.0}{0}{14} \\
Test 1 & real & --- & \cival{14.2}{9}{21} & \cival{19.7}{10}{34} & \cival{8.1}{5}{14} & \cival{5.3}{2}{17} \\
\bottomrule
\end{tabularx}

\end{table}

\paragraph{Human calibration (fresh test 2, four-question protocol).}
\label{app:people}
The primary reviewer assessed 100 H3 videos from distinct sources. We use the latest complete answers and fixed design weights, treating unsure answers as missing. The 60 accepts have a Kish effective sample size of 57.0. Table~\ref{tab:human-calibration} reports four separate judgments. The reviewer could find a pair usable even when the edit was partial. Counting partial edits as complete lowers the estimated incomplete share among accepts to 3.8\% (95\% interval from 0.0 to 9.5).

For Table~\ref{tab:joint-utility} we intersect two answers per video. All 100 have both answers. Of the 74 positive on both, the same reviewer flagged four for premature progress and judged five unusable. All four with premature progress were rejected. We resample with replacement within each group of 60 accepts, 25 start-state-only rejects and 15 other rejects, preserving group sizes and item weights. We recompute Eq.~\eqref{eq:selection-quality} and the change from the full sample within each of 2,000 draws, then report the central 95\% of each distribution. These intervals cover sampling variation for one reviewer.

On the double-reviewed subset, unweighted agreement is 97.5\% for action compatibility ($\kappa=0.92$), start-state leakage 92.5\% ($\kappa=0.63$), edit completion 87.5\% ($\kappa=0.26$), and overall usability 76.9\% on 39 evaluable pairs ($\kappa=0.26$). 

The reviewers agree on the joint judgment in 35 of 40 cases. Against the human start-state labels the checker has 32.0\% precision and 88.9\% recall on 85 scored units. 

Against the primary reviewer, the Verifier\textquoteright s release decisions agree on action compatibility for 80.5\% of the weighted frame ($\kappa=0.56$, 95\% bootstrap interval from 0.31 to 0.78): they reject 91.6\% of action-incompatible videos and keep 77.0\% of compatible ones. On overall usability the Verifier agrees on 73.2\% ($\kappa=0.39$, interval from 0.12 to 0.63). Opus agrees on 75.2\% ($\kappa=0.42$). GPT-5.6 has $\kappa=-0.01$. 

On fresh test 2, the decisions agree with Opus on 76.8\% of the 295 units it judged ($\kappa=0.50$; 78.4\%, $\kappa=0.51$ for action validity) and with GPT-5.6 on 63.2\% of its 100 units ($\kappa=0.20$). All are weighted with the frozen design weights.

The Verifier rejects a weighted 39.3\% of the human sample. The reviewer marks 23.9\% action-incompatible and 21.3\% unusable. These marginals cap agreement at 84.5\% for action compatibility ($\kappa=0.65$) and 82.0\% for usability ($\kappa=0.59$). On action compatibility, 17.5\% of the weighted sample was rejected yet compatible and 2.0\% accepted yet incompatible. For usability the corresponding shares were 22.4\% and 4.4\%. The edit check accounts for 53.6\% of the rejected yet compatible mass. Removing it raises action-compatibility agreement to $\kappa=0.74$ (Table~\ref{tab:abl-human}). Allowing partial edits raises the joint estimate from 67.2\% to 70.8\% overall and from 87.7\% to 92.9\% among accepts.
\begin{table}[!b]
\centering
\caption{\textbf{Human-assessed residual risk.} Weighted percentages; subscripts give 95\% stratified-bootstrap interval lengths (upper minus lower). 100 primary reviews include 60 accepted videos; 40 independent second reviews measure agreement. The four questions are answered separately, so their rates are not additive.}
\label{tab:human-calibration}
\footnotesize
\renewcommand{\arraystretch}{1.18}
\setlength{\tabcolsep}{3pt}
\begin{tabularx}{\linewidth}{@{}>{\raggedright\arraybackslash}X>{\centering\arraybackslash}X>{\centering\arraybackslash}X@{}}
\toprule
\rowcolor{scpaper}
Human outcome & Unverified & \armV \\
\midrule
Action incompatible & \cival{23.9}{14.6}{33.3} & \cival{3.3}{0.0}{8.5} \\
Start-state leakage & \cival{2.1}{0.6}{4.5} & \cival{1.6}{0.0}{5.0} \\
Edit incomplete & \cival{15.9}{6.9}{26.4} & \cival{10.6}{3.2}{19.6} \\
Overall unusable & \cival{21.3}{11.3}{31.6} & \cival{7.2}{1.6}{14.9} \\
\bottomrule
\end{tabularx}
\end{table}

Main-paper Fig.~\ref{fig:qc-tradeoff} plots the corresponding residual judged risk against released coverage for the discrete screening rules.

\subsection{Controlled Reference Faults for Quality Screening}
\label{app:reference}

The reference faults in Table~\ref{tab:reference} calibrate the thresholds used in Sec.~\ref{sec:metrics} (Table~\ref{tab:thresholds}).

\begin{table*}[!tbp]
\centering
\caption{\textbf{Reference videos} used to calibrate and audit the checkers.}
\label{tab:reference}
\footnotesize
\setlength{\tabcolsep}{4pt}
\begin{tabular}{@{}l>{\raggedright\arraybackslash}p{0.41\linewidth}l@{}}
\toprule
\rowcolor{scpaper}
Type & Construction & Expected outcome \\
\midrule
Edited positive & replay recorded states under a simulator edit of each family and strength & preserve \cmark\ \quad edit \cmark \\
EE offset & replay with the end effector offset by 1, 2, 4, 8\,cm (IK, same edit) & robot metrics fail \\
Time warp & replay with the arm motion time-warped by $\pm$10--30\% (same edit) & robot metrics fail \\
Gripper shift & shift open/close transitions by 3, 6, 12 frames (same edit) & not gated \\
Object removed / displaced & delete the object or move it by 5--20\,cm (same edit) & object metrics fail \\
Object left behind & keep the object static while the gripper lifts (same edit) & contact fails \\
Object swapped & replace the object with a different one (same edit) & object and fidelity checks flag it \\
Object sliding & translate the resting object by 2--10\,cm without contact (same edit) & passive stability fails \\
Object scaling & scale the object by $\pm$10--40\% over the episode (same edit) & shape consistency fails \\
Background warp & apply a smooth time-varying warp field to the background (same edit) & background stability fails \\
Unedited control & replay the source unchanged & preserve \cmark\ \quad edit \xmark \\
Real footage & held-out real robot videos of many embodiments & realism \cmark; robot metrics at ceiling \\
\bottomrule
\end{tabular}

\end{table*}

The keypoint threshold is the cut that maximizes balanced accuracy between RoboCasa edited positives and their targeted negatives subject to at least 90\% of positives passing ($\mathrm{PCK}_{0.05}\ge0.628$: 96\% of positives pass, 41\% of targeted negatives are rejected); it now serves only as the fallback of the symmetric check (App.~\ref{app:motion}). The object-trajectory and camera thresholds were then loosened on the calibration labels in App.~\ref{app:human} (one model-based annotator, Claude Opus 5.5), which penalize rejecting usable videos (Table~\ref{tab:thresholds}); with the released rule, 88\% of RoboCasa edited positives pass and 38\% of end-effector offsets and 50\% of time warps are rejected. Replays never move the camera, so the camera check was calibrated on photometric and geometric perturbations of frames from 40 real sources: the error separates them perfectly (median photometric error $9\times10^{-5}$, every geometric error $\ge0.023$), and a bar of 0.02 rejects every geometric perturbation. The released bar of 0.10 keeps generated videos with small framing jitter but rejects none of these perturbations (zoom up to 20\%, shift up to 10\%, rotation up to 6$^\circ$); it catches only larger re-framings.

\subsection{Temporal and Contact Evidence}
\label{app:temporal}

Figure~\ref{fig:temporal} shows case B. Figure~\ref{fig:temporal-action} shows the accepted control (A) and the other rejection (C). We cropped the corresponding source and generated frames in each case. Source-side events come from simulator ground truth (gripper, contact, and rest channels); generated-side event times are pixel-change and Farneback optical-flow peaks inside a ground-truth-object crop window, mapped through the same nearest-frame resampling as the motion check. Accept/reject labels and failure reasons are automatic verdicts of the frozen release rule, not human labels; the selected cases were not human-audited. Generated videos carry no joint-level records, and the source HDF5 files have no per-frame timestamps, so times assume uniform frames at 16.67\,fps. The pixel-change mistiming detector separates controlled $\pm$6/12-frame replays at AUROC $\le 0.53/0.58$ with median lag estimated at zero, so the reported lags are qualitative visible-change signals, not a validated mistiming measurement. The authors selected the cases for legibility from 826 screened first attempts (seed 42) of the production generator: one accepted unit with zero global cross-correlation lag (A: Lift Pot, episode 24, mild lighting) and two rejects dominated by the symmetric motion check rather than the ghost-arm mechanism (B, also shown in main-paper Fig.~\ref{fig:temporal}: Pick Dual Bottles, episode 33, moderate lighting, global lag $+0.84$\,s; C: Lift Pot, episode 12, strong scene, $+0.36$\,s). They do not estimate a population error rate.

\subsection{Auditing Motion Timing in Accepted Pairs}
\label{app:timing-audit}

In a Galaxea clip on our project page, the arm followed the right path nine frames late at 24\,fps despite passing the motion and warp checks. We replaced eight clips on the page and kept the released pairs unchanged. How often would a timing check flag a pair for review?

\paragraph{Two estimates of the same delay.}
On the generator's frame grid, we take absolute differences between adjacent $96\times54$ grayscale frames. For motion energy, we subtract the 20th percentile from the frame means, clip at zero and smooth over five samples. For motion maps, we average differences in $4\times4$ cells, subtract the spatial mean per frame and then the temporal mean per cell.

We search integer lags within $\pm16$ frames for peak Pearson correlation of energy and cosine similarity of overlapping maps. Positive lag means the render trails its source. We flag a pair when both peaks are nonnegative, their lags agree within two frames and each lag differs by at least four frames from the expected lag. We expect zero for replays and $-1$ for H3, which typically leads its input by one frame. Table~\ref{tab:phase} uses source frames instead.

\paragraph{Local changes in speed.}
We also search $\pm12$ frames in windows of 32 differences at stride eight, keeping the most variable quarter of source cells. Two consecutive windows with measurable motion must satisfy the rule, with peaks of at least 0.3 for energy and 0.5 for maps.

\paragraph{What warrants review?}
Both tests flagged 3,119 pairs (Table~\ref{tab:timing-audit}). Of 5,998 flagged only by short windows, we inspected 24, two per affected collection. We saw ten clear shifts, two likely shifts and one false alarm. In eleven pairs the arm moved too little to judge. These counts measure the volume of footage to review. Estimating the error rate would also require inspecting unflagged pairs.

\begin{table}[!ht]
\centering
\caption{\textbf{Short windows detect speed changes but miss most shifts in finger timing.} Each test counts flags independently after the release decisions.}
\label{tab:timing-audit}
\footnotesize
\begin{tabularx}{\linewidth}{@{}Xrrr@{}}
\toprule
\rowcolor{scpaper}
Comparison & Pairs & Whole clip & Short windows \\
\midrule
Edited replay with timing intact & 1,560 & 0 & 0 \\
Time warp ($\pm10$, $\pm20$, $\pm30\%$) & 936 & 399 & 727 \\
Gripper shift ($\pm3$, $\pm6$, $\pm12$ frames) & 936 & 0 & 3 \\
\midrule
Released pairs & 80,894 & 3,726 & 9,117 \\
\bottomrule
\end{tabularx}
\end{table}

Of 1,000 released clips, 895 passed a stricter two-frame whole-clip check. We delayed each render by repeating its first frame and trimming the end. For delays of four and six frames, the whole-clip test flagged 601 and 863 clips. Counting a flag from either test raised these counts to 834 and 890, respectively.

\paragraph{Can we isolate finger motion?}
Measured gripper opening predicts when the fingers would look different under a delay. For each nonzero shift within $\pm16$ frames, we correlate the absolute change in opening with local contrast differences between source and render. We subtract each tile's median discrepancy over time and average the eight largest residuals per frame.

We split the replays by source trajectory, 26 for calibration and 26 for evaluation. We set the cutoff at the 99th percentile of peak correlations on 780 intact calibration edits, ranking clips without a lag estimate below all clips with an estimate. On held-out trajectories, the aperture check flagged 186 of 468 shifts and 18 of 780 intact edits. The check returned no lag for 29 shifts and 296 intact edits. We counted these as unflagged and kept them in the denominators. Short windows alone flagged one shift and no intact edits. Of 156 shifts paired with a visual edit, the new check caught 43. It identified the direction of 183 of the 186 shifts it flagged overall. These tests cover simulator replays only.

\section{Full Policy Tables and Auxiliary Protocols}
\label{app:policy-root}
For the matched comparison in Sec.~\ref{sec:main-results}, the key distinction is how we sample variants for each demonstration. We give the sampling and evaluation protocols below, followed by the results for each task. The physical trials in Sec.~\ref{sec:real-robot} use a separate evaluation protocol.
\subsection{Downstream Policy Evaluation: Protocol and Limits}
\label{app:policy}

\paragraph{Research question and data arms.}
The four RoboTwin~2.0 tasks summarized in Sec.~\ref{sec:policy-eval} are Hammer, Bell, Pot, and Bottles. Each begins with the same 50 official clean demonstrations. Source uses their original observations; 2D Aug adds episode-consistent photometric/crop variants: per variant one parameter set, constant over the episode, draws brightness offset $\pm0.25$, contrast $\times[0.7,1.3]$, saturation $\times[0.6,1.4]$, hue $\pm12^\circ$, gamma $[0.75,1.33]$, per-frame Gaussian noise $\sigma\le0.02$, and a random resized crop (area $[0.8,1]$, aspect $[0.92,1.08]$) of the head camera. A stronger rule-based arm, 2D Aug+, keeps these exact variants and adds the illumination jitter of InternW0-Delta~\cite{internw0delta}: with probability 0.7 a mean-normalized RGB gain in $[0.8,1.2]$ (a light-color change), and with probability 0.7 a smooth Gaussian shadow (depth $[0.15,0.35]$, width $[0.25,0.6]$ of the image), both constant over the episode; the real-robot 2D arm uses this stronger recipe on the third-person view. 

On the same 600 episodes per setting as Table~\ref{tab:policy-main}, 2D Aug+ improves on 2D Aug under Strong light (37.8\% versus 28.7\%) and background (12.0\% versus 7.0\%) but stays far below Verified on background (30.7\%) and Mixed (2.2\% versus 18.2\%). Adding the 2D Aug variants to Verified (MW\,+\,2D, count-matched) changes success most on Mixed ($-2.3$ points). In each setting the paired 95\% interval includes zero. We compute it from the mean episode difference plus or minus 1.96 standard errors over the 600 pairs. 

Verified adds released videos. The original Unfiltered arm independently samples first attempts from the request pool. The primary main-paper comparator is instead Unverified from the matched candidate-pool study: its per-source counts equal Verified. All current verified videos in this policy pool come from first attempts; the historical recipe allowed retries, but the frozen selection summary records zero released retries. Thus an extra retry budget does not explain the observed current selection gap.

\paragraph{Optimization, evaluation, and aggregation.}
Diffusion Policies~\cite{chi2023diffusionpolicy} are trained from scratch with DDPM, three training seeds, head-camera and joint-state input, and approximately matched optimizer updates. We scale the 300 source epochs by the ratio of source to training-set frames and round to whole epochs. The two selection arms match counts per source and use the same epoch schedule. Inference uses DDIM-10. For Table~\ref{tab:policy-main}, we match all six arms by task, training seed, and test seed within each setting. We fill missing trials and keep the original outcome if the same trial was repeated. Each task contributes 50 test seeds for each of three training seeds, or 600 episodes per arm across four tasks. We evaluate auxiliary arms and simulator references separately and retain their actual episode counts. Each task pools its available episodes, then macro means weight tasks equally. Wilson intervals describe pooled episode sampling, not training-seed uncertainty; same-index seed differences are descriptive. Nominal seed IDs alone do not certify identical realized states.

\noindent\textbf{Real-robot arms.}\;Scene edits enter the real-robot arms only at mild strength, because stronger ones duplicated the arm. Generated videos ($\le$243 frames) are interpolated to the recorded length with RIFE~\cite{huang2022rife}. Generated wrist views did not follow the camera's own motion (2 of 410 passed), so only the third-person view is edited.

\paragraph{Configuration validity and additional-trajectory reference.}
The old background and clutter configurations did not realize the intended independent changes and are excluded from every claim; main-paper Table~\ref{tab:extra-conditions} still lists their results, together with the two evaluated non-appearance shifts (a new camera pose and a new table height). Re-rendering does not target those two shifts, and Verified does not beat 2D Aug on them; it exceeds the original Unfiltered arm on both shifts. Standard Mixed Randomized changes physical and appearance factors together, including table height. Simulator DR adds newly recorded randomized demonstrations and shares this factor family; it is not a comparator with fixed action trajectories. Adding the verified variants to the DR data (DR\,+\,MW, Table~\ref{tab:policy-dr}) helps where DR varies appearance least (Lighting $+7.3$, Strong light $+7.3$, robot look $+8.5$ points) and costs 3.7 to 5.7 points on Clean, Mixed, and Background, so the two sources of variation are complementary but not additive. Simulated-policy results use Diffusion Policy; the physical-robot study (Sec.~\ref{sec:real-robot}) pools $\pi_{0.5}$, Diffusion Policy, and Fast-WAM. On the physical robot we first re-rendered both views with one request and verified each separately. Recalibrated on the wrist camera (positives: re-encoded recordings; negatives: $\pm6$/$\pm12$-frame shifts, $0.7\times$/$1.3\times$ speed, wrong source), the motion and background-warp checks separate the two classes (AUROC 0.99 and 1.00), yet generated wrist views score below a six-frame shift (keypoint agreement 0.52--0.64 against a 0.94 threshold) and only 2 of 410 pass both. All augmented real-robot arms therefore edit the third-person view only.

\begin{table*}[!t]
\centering
\caption{\textbf{Policy success by task and training seed.} Each seed column reports success (\%) on 50 test episodes. Pooled columns combine the three training seeds and show successes over 150 episodes. The four arms share test seeds within each task and setting, as in Table~\ref{tab:policy-main}. Seed rates describe variation across runs.}
\label{tab:policy-task-seed}
\footnotesize
\setlength{\tabcolsep}{3pt}
\scriptsize\setlength{\tabcolsep}{2.5pt}
\renewcommand{\resultcell}[2]{\makecell{#1\\{\scriptsize\color{scmuted} #2}}}
\begin{tabular}{@{}ll*{12}{r}@{}}
\toprule
\rowcolor{scpaper}
& & \multicolumn{4}{c}{Clean} & \multicolumn{4}{c}{Lighting} & \multicolumn{4}{c}{Mixed randomized} \\
\cmidrule(lr){3-6}\cmidrule(lr){7-10}\cmidrule(lr){11-14}
\rowcolor{scpaper}
Task & Training data & Pooled & Seed 0 & Seed 1 & Seed 2 & Pooled & Seed 0 & Seed 1 & Seed 2 & Pooled & Seed 0 & Seed 1 & Seed 2 \\
\midrule
\multirow{4}{*}{Hammer} & Source & \resultcell{8.0}{12/150} & 8.0 & 4.0 & 12.0 & \resultcell{3.3}{5/150} & 2.0 & 4.0 & 4.0 & \resultcell{0.0}{0/150} & 0.0 & 0.0 & 0.0 \\
 & 2D Aug & \resultcell{30.0}{45/150} & 24.0 & 30.0 & 36.0 & \resultcell{27.3}{41/150} & 24.0 & 22.0 & 36.0 & \resultcell{1.3}{2/150} & 2.0 & 0.0 & 2.0 \\
 & Unverified & \resultcell{28.7}{43/150} & 28.0 & 36.0 & 22.0 & \resultcell{17.3}{26/150} & 10.0 & 26.0 & 16.0 & \resultcell{1.3}{2/150} & 0.0 & 2.0 & 2.0 \\
 & \armV & \resultcell{\textcolor{scaccent}{43.3}}{65/150} & 46.0 & 54.0 & 30.0 & \resultcell{\textcolor{scaccent}{23.3}}{35/150} & 14.0 & 30.0 & 26.0 & \resultcell{\textcolor{scaccent}{2.7}}{4/150} & 2.0 & 2.0 & 4.0 \\
\midrule
\multirow{4}{*}{Bell} & Source & \resultcell{78.0}{117/150} & 78.0 & 82.0 & 74.0 & \resultcell{40.7}{61/150} & 50.0 & 36.0 & 36.0 & \resultcell{0.0}{0/150} & 0.0 & 0.0 & 0.0 \\
 & 2D Aug & \resultcell{82.7}{124/150} & 80.0 & 80.0 & 88.0 & \resultcell{68.7}{103/150} & 70.0 & 62.0 & 74.0 & \resultcell{3.3}{5/150} & 2.0 & 4.0 & 4.0 \\
 & Unverified & \resultcell{94.0}{141/150} & 94.0 & 96.0 & 92.0 & \resultcell{75.3}{113/150} & 78.0 & 80.0 & 68.0 & \resultcell{28.0}{42/150} & 28.0 & 30.0 & 26.0 \\
 & \armV & \resultcell{\textcolor{scaccent}{96.0}}{144/150} & 92.0 & 98.0 & 98.0 & \resultcell{\textcolor{scaccent}{86.7}}{130/150} & 78.0 & 92.0 & 90.0 & \resultcell{\textcolor{scaccent}{34.0}}{51/150} & 32.0 & 34.0 & 36.0 \\
\midrule
\multirow{4}{*}{Pot} & Source & \resultcell{52.7}{79/150} & 48.0 & 56.0 & 54.0 & \resultcell{8.7}{13/150} & 2.0 & 6.0 & 18.0 & \resultcell{0.0}{0/150} & 0.0 & 0.0 & 0.0 \\
 & 2D Aug & \resultcell{68.7}{103/150} & 60.0 & 74.0 & 72.0 & \resultcell{53.3}{80/150} & 50.0 & 52.0 & 58.0 & \resultcell{0.0}{0/150} & 0.0 & 0.0 & 0.0 \\
 & Unverified & \resultcell{22.0}{33/150} & 26.0 & 8.0 & 32.0 & \resultcell{11.3}{17/150} & 12.0 & 10.0 & 12.0 & \resultcell{2.0}{3/150} & 2.0 & 0.0 & 4.0 \\
 & \armV & \resultcell{\textcolor{scaccent}{51.3}}{77/150} & 52.0 & 52.0 & 50.0 & \resultcell{\textcolor{scaccent}{39.3}}{59/150} & 34.0 & 38.0 & 46.0 & \resultcell{\textcolor{scaccent}{13.3}}{20/150} & 10.0 & 12.0 & 18.0 \\
\midrule
\multirow{4}{*}{Bottles} & Source & \resultcell{28.0}{42/150} & 24.0 & 34.0 & 26.0 & \resultcell{24.0}{36/150} & 22.0 & 20.0 & 30.0 & \resultcell{0.0}{0/150} & 0.0 & 0.0 & 0.0 \\
 & 2D Aug & \resultcell{46.7}{70/150} & 52.0 & 36.0 & 52.0 & \resultcell{20.0}{30/150} & 18.0 & 20.0 & 22.0 & \resultcell{0.0}{0/150} & 0.0 & 0.0 & 0.0 \\
 & Unverified & \resultcell{21.3}{32/150} & 30.0 & 8.0 & 26.0 & \resultcell{22.7}{34/150} & 26.0 & 16.0 & 26.0 & \resultcell{12.0}{18/150} & 14.0 & 10.0 & 12.0 \\
 & \armV & \resultcell{\textcolor{scaccent}{35.3}}{53/150} & 38.0 & 42.0 & 26.0 & \resultcell{\textcolor{scaccent}{32.7}}{49/150} & 42.0 & 36.0 & 20.0 & \resultcell{\textcolor{scaccent}{22.7}}{34/150} & 24.0 & 24.0 & 20.0 \\
\bottomrule
\end{tabular}

\par\medskip
\begin{minipage}{\linewidth}
\textbf{Reading Fig.~\ref{fig:policy-variation}.}
For Pot under Clean, Verified succeeds 77 times and Unverified 33 times. Their difference is 44 successes in 150 trials, or 29.3 percentage points. The three seed differences are 26, 44 and 18 points. Each seed contributes equally because each has 50 trials. The pooled difference is positive in every task and setting shown, but the individual differences are negative for Bell under Clean (seed 0) and Bottles under Lighting (seed 2).

\smallskip
\textbf{Interpreting the smallest gain.}
For Hammer under Mixed, successes increase from two to four. Although the rate doubles, the absolute change is only 1.3 points. By contrast, Bell accounts for 51 of the 109 Verified successes under Mixed. Reporting the four task counts makes clear how little the aggregate rate says about Hammer.
\end{minipage}
\end{table*}

\paragraph{Additional appearance test conditions.}
Table~\ref{tab:e5-ood} breaks down three appearance changes by task. We confirm the changes using camera frames and texture and material parameters. Background and lighting randomization consume random numbers before object sampling, so identical seed numbers can yield different initial objects or poses. We compare policies within each setting. Robot material changes take place after setup. We keep this condition separate from Clean. Each cell reports 150 episodes and the width of the pooled Wilson interval. We retain per-episode application and capture errors. The recorded frames document appearance changes only.

\subsection{Task Results and Auxiliary Comparisons}
\label{app:policy-all}
Complementing Table~\ref{tab:policy-main}, this subsection records complete task-level tables and auxiliary comparisons. Source, 2D Aug, Unverified (same pool), and Verified use the paired episodes of Table~\ref{tab:policy-main}. Other rows use separate evaluations with the available trials shown below each success rate (\%). A dash denotes a task not evaluated in that study: scaling and 100-demo rows cover Hammer and Bell only, while reduced-count rows appear only when the rejected pool is shorter than $K$ (Bottles has $K_r=K=91$, so its reduced-count rows coincide with the full-count rows). We report two-task studies separately from four-task comparisons.
\begin{paperfloat}[!t]{table}{}
\centering
\caption{\textbf{Appearance shifts by task.} Each cell gives success in percent with subscript Wilson 95\% interval lengths (upper minus lower), with successes/trials on the second line, pooling the same three training seeds as Table~\ref{tab:policy-main}. Mean weights the four tasks equally; rates are percentages. Strong light is random lighting with a 30\% extreme-light rate (Lighting in Table~\ref{tab:policy-main} uses 2\%). Background and light are configured during setup, and their random draws can change initial object states relative to Clean despite shared seed identifiers; use these results for within-condition comparisons. Robot appearance is changed after setup. Saved frames/parameters verify appearance changes, not state matching.}
\label{tab:e5-ood}
\footnotesize
\setlength{\tabcolsep}{3pt}
\renewcommand{\resultcell}[2]{\makecell{#1\\{\scriptsize\color{scmuted} #2}}}
\begin{tabularx}{\linewidth}{@{}>{\raggedright\arraybackslash}X>{\raggedright\arraybackslash}X>{\centering\arraybackslash}X>{\centering\arraybackslash}X>{\centering\arraybackslash}X>{\centering\arraybackslash}X >{\centering\arraybackslash}X@{}}
\toprule
\rowcolor{scpaper}
Variant & \makecell{Training\\data} & Hammer & Bell & Pot & Bottles & Mean \\
\midrule
\multirow{4}{*}{Strong light} & Source & \resultcell{\cival{2.7}{1.0}{6.7}}{4/150} & \resultcell{\cival{27.3}{20.8}{35.0}}{41/150} & \resultcell{\cival{3.3}{1.4}{7.6}}{5/150} & \resultcell{\cival{16.7}{11.6}{23.4}}{25/150} & 12.5 \\
 & 2D Aug & \resultcell{\cival{24.7}{18.5}{32.1}}{37/150} & \resultcell{\cival{55.3}{47.3}{63.1}}{83/150} & \resultcell{\cival{26.0}{19.6}{33.6}}{39/150} & \resultcell{\cival{8.7}{5.1}{14.3}}{13/150} & 28.7 \\
 & Unverified & \resultcell{\cival{10.7}{6.7}{16.6}}{16/150} & \resultcell{\cival{73.3}{65.7}{79.8}}{110/150} & \resultcell{\cival{6.0}{3.2}{11.0}}{9/150} & \resultcell{\cival{24.7}{18.5}{32.1}}{37/150} & 28.7 \\
\rowcolor{scaccentsoft!66!white}
 & \textbf{\armV} & \resultcell{\cival{16.0}{11.0}{22.7}}{24/150} & \resultcell{\cival{80.0}{72.9}{85.6}}{120/150} & \resultcell{\cival{12.0}{7.7}{18.2}}{18/150} & \resultcell{\cival{33.3}{26.3}{41.2}}{50/150} & 35.3 \\
\midrule
\multirow{4}{*}{Background} & Source & \resultcell{\cival{0.0}{0.0}{2.5}}{0/150} & \resultcell{\cival{0.0}{0.0}{2.5}}{0/150} & \resultcell{\cival{0.0}{0.0}{2.5}}{0/150} & \resultcell{\cival{0.0}{0.0}{2.5}}{0/150} & 0.0 \\
 & 2D Aug & \resultcell{\cival{2.7}{1.0}{6.7}}{4/150} & \resultcell{\cival{22.7}{16.7}{30.0}}{34/150} & \resultcell{\cival{2.7}{1.0}{6.7}}{4/150} & \resultcell{\cival{0.0}{0.0}{2.5}}{0/150} & 7.0 \\
 & Unverified & \resultcell{\cival{14.7}{9.9}{21.2}}{22/150} & \resultcell{\cival{63.3}{55.4}{70.6}}{95/150} & \resultcell{\cival{6.7}{3.7}{11.8}}{10/150} & \resultcell{\cival{22.0}{16.1}{29.3}}{33/150} & 26.7 \\
\rowcolor{scaccentsoft!66!white}
 & \textbf{\armV} & \resultcell{\cival{8.7}{5.1}{14.3}}{13/150} & \resultcell{\cival{75.3}{67.9}{81.5}}{113/150} & \resultcell{\cival{13.3}{8.8}{19.7}}{20/150} & \resultcell{\cival{25.3}{19.0}{32.8}}{38/150} & 30.7 \\
\midrule
\multirow{4}{*}{Robot look} & Source & \resultcell{\cival{0.0}{0.0}{2.5}}{0/150} & \resultcell{\cival{56.7}{48.7}{64.3}}{85/150} & \resultcell{\cival{9.3}{5.6}{15.1}}{14/150} & \resultcell{\cival{15.3}{10.4}{22.0}}{23/150} & 20.3 \\
 & 2D Aug & \resultcell{\cival{0.0}{0.0}{2.5}}{0/150} & \resultcell{\cival{71.3}{63.6}{78.0}}{107/150} & \resultcell{\cival{62.7}{54.7}{70.0}}{94/150} & \resultcell{\cival{35.3}{28.1}{43.3}}{53/150} & 42.3 \\
 & Unverified & \resultcell{\cival{6.0}{3.2}{11.0}}{9/150} & \resultcell{\cival{92.0}{86.5}{95.4}}{138/150} & \resultcell{\cival{26.7}{20.2}{34.3}}{40/150} & \resultcell{\cival{19.3}{13.8}{26.4}}{29/150} & 36.0 \\
\rowcolor{scaccentsoft!66!white}
 & \textbf{\armV} & \resultcell{\cival{0.7}{0.1}{3.7}}{1/150} & \resultcell{\cival{94.0}{89.0}{96.8}}{141/150} & \resultcell{\cival{56.7}{48.7}{64.3}}{85/150} & \resultcell{\cival{24.0}{17.9}{31.4}}{36/150} & 43.8 \\
\bottomrule
\end{tabularx}
\end{paperfloat}

\paragraph{Matched candidate-pool selection study.}
The protocol was fixed before the new Unverified selection and training, after historical Verified-arm results already existed. Both arms draw from the same 1,104 first attempts. The separate compositional pool happens to have the same size. Verified takes the frozen accepted units, with task counts 187/165/182/91 for Hammer/Bell/Pot/Bottles. Unverified draws the same count per source from all first attempts regardless of quality, using a deterministic source-keyed selection seed. Its 12 policies (four tasks, three seeds) are newly trained; Verified-arm data and recipes are verified against the historical runs, which are reused. Optimizer steps match the source recipe (epochs 63/70/65/108 in this task order). Sources with no accepted candidate contribute no added variants to either arm (7/1/1/14 per task). The two arms cover the same sources but differ in edit-family composition. The comparison tests the selection rule as a whole. Both arms use the screened counts, so their difference cannot price verification. Table~\ref{tab:policy-task-seed} reports per-seed success rates across Clean, Lighting, and Mixed randomized.

\paragraph{Auxiliary studies and interpretation.}
Hammer, Bell, and Pot have fewer rejected variants than accepted ones. We therefore repeated the Verified and original Unfiltered comparisons at the lower counts. Across these three tasks, the mean advantages of Verified are 4.4 points on Clean, 6.8 on Lighting, and 6.1 on Mixed (Tables~\ref{tab:all-clean}--\ref{tab:all-randomized}). Unfiltered samples independently of the matched Unverified arm. The scaling and 100-demonstration studies cover only Hammer and Bell. The latter adds new action sequences. Compositional edits combine two or three families in one video. We show the actual episode counts in each cell. For example, the reduced-count Mixed result for Hammer draws on 36 trials per arm, while Pot contributes 106 trials for Verified and 112 for Unfiltered. The equal task weights keep the number of available trials from determining the reported average.

\begingroup
\begin{paperfloat}[!t]{table}{}
\centering
\caption{\textbf{Complete Clean policy results.} Success (\%) over three seeds with counts below each rate. Table~\ref{tab:policy-task-seed} gives seed results. We show reduced rows when $K_r<K$.}
\label{tab:all-clean}
\footnotesize
\captionsetup{skip=5pt}
\renewcommand{\arraystretch}{1.08}
\setlength{\aboverulesep}{0.15ex}\setlength{\belowrulesep}{0.25ex}
\renewcommand{\resultcell}[2]{\makecell{#1\\{\scriptsize\color{scmuted} #2}}}
\setlength{\tabcolsep}{3pt}
\begin{tabularx}{\linewidth}{@{}>{\hsize=1.76\hsize\raggedright\arraybackslash}X>{\hsize=0.81\hsize\centering\arraybackslash}X>{\hsize=0.81\hsize\centering\arraybackslash}X>{\hsize=0.81\hsize\centering\arraybackslash}X>{\hsize=0.81\hsize\centering\arraybackslash}X@{}}
\toprule
\rowcolor{scpaper}
Training data & Hammer & Bell & Pot & Bottles \\
\midrule
Source & \resultcell{8.0}{12/150} & \resultcell{78.0}{117/150} & \resultcell{52.7}{79/150} & \resultcell{28.0}{42/150} \\
2D Aug & \resultcell{30.0}{45/150} & \resultcell{82.7}{124/150} & \resultcell{68.7}{103/150} & \resultcell{46.7}{70/150} \\
Unfiltered (original) & \resultcell{29.3}{44/150} & \resultcell{86.0}{129/150} & \resultcell{24.7}{37/150} & \resultcell{22.7}{34/150} \\
Unverified (same pool) & \resultcell{28.7}{43/150} & \resultcell{94.0}{141/150} & \resultcell{22.0}{33/150} & \resultcell{21.3}{32/150} \\
\rowcolor{scaccentsoft!66!white}
\armV & \resultcell{43.3}{65/150} & \resultcell{96.0}{144/150} & \resultcell{51.3}{77/150} & \resultcell{35.3}{53/150} \\
\midrule
Rejected only & \resultcell{32.0}{48/150} & \resultcell{77.3}{116/150} & \resultcell{26.1}{31/119} & \resultcell{14.7}{22/150} \\
\armV, reduced count & \resultcell{35.3}{53/150} & \resultcell{97.3}{146/150} & \resultcell{54.8}{74/135} & --- \\
Unfiltered, reduced count & \resultcell{47.3}{71/150} & \resultcell{89.3}{134/150} & \resultcell{37.7}{52/138} & --- \\
Compositional & \resultcell{22.0}{33/150} & \resultcell{89.3}{134/150} & \resultcell{30.7}{46/150} & \resultcell{28.7}{43/150} \\
\midrule
Up to 1 variant/source & \resultcell{37.3}{56/150} & \resultcell{99.3}{149/150} & --- & --- \\
Up to 3 variants/source & \resultcell{44.7}{67/150} & \resultcell{96.7}{145/150} & --- & --- \\
Up to 6 variants/source & \resultcell{46.7}{70/150} & \resultcell{97.3}{146/150} & --- & --- \\
\midrule
100 source demos & \resultcell{13.3}{20/150} & \resultcell{92.7}{139/150} & --- & --- \\
Simulator DR & \resultcell{51.3}{77/150} & \resultcell{96.7}{145/150} & \resultcell{53.3}{80/150} & \resultcell{64.7}{97/150} \\
\bottomrule
\end{tabularx}
\end{paperfloat}
\begin{paperfloat}[!htbp]{table}{}
\centering
\caption{\textbf{Complete Lighting policy results.} Rates and counts follow Table~\ref{tab:all-clean}.}
\label{tab:all-light}
\footnotesize
\captionsetup{skip=5pt}
\renewcommand{\arraystretch}{0.98}
\setlength{\aboverulesep}{0.15ex}\setlength{\belowrulesep}{0.25ex}
\renewcommand{\resultcell}[2]{\makecell{#1\\[-1pt]{\scriptsize\color{scmuted} #2}}}
\setlength{\tabcolsep}{3pt}
\begin{tabularx}{\linewidth}{@{}>{\hsize=1.76\hsize\raggedright\arraybackslash}X>{\hsize=0.81\hsize\centering\arraybackslash}X>{\hsize=0.81\hsize\centering\arraybackslash}X>{\hsize=0.81\hsize\centering\arraybackslash}X>{\hsize=0.81\hsize\centering\arraybackslash}X@{}}
\toprule
\rowcolor{scpaper}
Training data & Hammer & Bell & Pot & Bottles \\
\midrule
Source & \resultcell{3.3}{5/150} & \resultcell{40.7}{61/150} & \resultcell{8.7}{13/150} & \resultcell{24.0}{36/150} \\
2D Aug & \resultcell{27.3}{41/150} & \resultcell{68.7}{103/150} & \resultcell{53.3}{80/150} & \resultcell{20.0}{30/150} \\
Unfiltered (original) & \resultcell{19.3}{29/150} & \resultcell{76.0}{114/150} & \resultcell{16.0}{24/150} & \resultcell{16.7}{25/150} \\
Unverified (same pool) & \resultcell{17.3}{26/150} & \resultcell{75.3}{113/150} & \resultcell{11.3}{17/150} & \resultcell{22.7}{34/150} \\
\rowcolor{scaccentsoft!66!white}
\armV & \resultcell{23.3}{35/150} & \resultcell{86.7}{130/150} & \resultcell{39.3}{59/150} & \resultcell{32.7}{49/150} \\
\midrule
Rejected only & \resultcell{21.3}{32/150} & \resultcell{61.1}{88/144} & \resultcell{12.0}{18/150} & \resultcell{10.0}{15/150} \\
\armV, reduced count & \resultcell{25.5}{35/137} & \resultcell{78.7}{118/150} & \resultcell{45.3}{68/150} & --- \\
Unfiltered, reduced count & \resultcell{28.7}{43/150} & \resultcell{71.8}{102/142} & \resultcell{28.7}{43/150} & --- \\
Compositional & \resultcell{16.7}{25/150} & \resultcell{56.0}{84/150} & \resultcell{26.2}{33/126} & \resultcell{29.3}{44/150} \\
\midrule
Up to 1 variant/source & \resultcell{26.5}{35/132} & \resultcell{88.7}{133/150} & --- & --- \\
Up to 3 variants/source & \resultcell{28.2}{37/131} & \resultcell{78.7}{118/150} & --- & --- \\
Up to 6 variants/source & \resultcell{30.7}{46/150} & \resultcell{80.0}{120/150} & --- & --- \\
\midrule
100 source demos & \resultcell{4.7}{6/129} & \resultcell{39.0}{55/141} & --- & --- \\
Simulator DR & \resultcell{34.7}{52/150} & \resultcell{81.3}{122/150} & \resultcell{28.7}{43/150} & \resultcell{48.0}{72/150} \\
\bottomrule
\end{tabularx}
\end{paperfloat}
\begin{paperfloat}[!htbp]{table}{}
\centering
\caption{\textbf{Complete Mixed randomized policy results.} Rates and counts follow Table~\ref{tab:all-clean}.}
\label{tab:all-randomized}
\footnotesize
\captionsetup{skip=5pt}
\renewcommand{\arraystretch}{0.98}
\setlength{\aboverulesep}{0.15ex}\setlength{\belowrulesep}{0.25ex}
\renewcommand{\resultcell}[2]{\makecell{#1\\[-1pt]{\scriptsize\color{scmuted} #2}}}
\setlength{\tabcolsep}{3pt}
\begin{tabularx}{\linewidth}{@{}>{\hsize=1.76\hsize\raggedright\arraybackslash}X>{\hsize=0.81\hsize\centering\arraybackslash}X>{\hsize=0.81\hsize\centering\arraybackslash}X>{\hsize=0.81\hsize\centering\arraybackslash}X>{\hsize=0.81\hsize\centering\arraybackslash}X@{}}
\toprule
\rowcolor{scpaper}
Training data & Hammer & Bell & Pot & Bottles \\
\midrule
Source & \resultcell{0.0}{0/150} & \resultcell{0.0}{0/150} & \resultcell{0.0}{0/150} & \resultcell{0.0}{0/150} \\
2D Aug & \resultcell{1.3}{2/150} & \resultcell{3.3}{5/150} & \resultcell{0.0}{0/150} & \resultcell{0.0}{0/150} \\
Unfiltered (original) & \resultcell{7.3}{9/123} & \resultcell{21.1}{24/114} & \resultcell{0.9}{1/113} & \resultcell{6.3}{8/127} \\
Unverified (same pool) & \resultcell{1.3}{2/150} & \resultcell{28.0}{42/150} & \resultcell{2.0}{3/150} & \resultcell{12.0}{18/150} \\
\rowcolor{scaccentsoft!66!white}
\armV & \resultcell{2.7}{4/150} & \resultcell{34.0}{51/150} & \resultcell{13.3}{20/150} & \resultcell{22.7}{34/150} \\
\midrule
Rejected only & \resultcell{7.1}{3/42} & \resultcell{15.6}{7/45} & \resultcell{2.2}{2/91} & \resultcell{1.0}{1/99} \\
\armV, reduced count & \resultcell{2.8}{1/36} & \resultcell{25.0}{14/56} & \resultcell{15.1}{16/106} & --- \\
Unfiltered, reduced count & \resultcell{2.8}{1/36} & \resultcell{15.6}{7/45} & \resultcell{6.2}{7/112} & --- \\
Compositional & \resultcell{1.5}{2/135} & \resultcell{14.8}{17/115} & \resultcell{10.5}{12/114} & \resultcell{19.7}{25/127} \\
\midrule
Up to 1 variant/source & \resultcell{0.0}{0/46} & \resultcell{12.0}{6/50} & --- & --- \\
Up to 3 variants/source & \resultcell{1.4}{1/73} & \resultcell{26.3}{25/95} & --- & --- \\
Up to 6 variants/source & \resultcell{0.0}{0/68} & \resultcell{36.1}{35/97} & --- & --- \\
\midrule
100 source demos & \resultcell{0.0}{0/91} & \resultcell{0.0}{0/114} & --- & --- \\
Simulator DR & \resultcell{50.4}{64/127} & \resultcell{62.6}{77/123} & \resultcell{36.3}{41/113} & \resultcell{38.4}{48/125} \\
\bottomrule
\end{tabularx}
\end{paperfloat}

\endgroup

\Needspace{10\baselineskip}
\paragraph{How much does the source budget matter?}
On Clean, increasing the number of original demonstrations from 50 to 100 raises success on Bell from 78.0\% to 92.7\%, but on Hammer it moves from 8.0\% to 13.3\% (Table~\ref{tab:all-clean}). With the original 50 demonstrations and up to one verified variant per source, the corresponding rates are 99.3\% and 37.3\%. Increasing the cap to six raises Hammer to 46.7\% while Bell falls to 97.3\%. The small average gain from more variants hides these different responses. Since we tested only two tasks, these data do not establish a general exchange rate between a new demonstration and an edited video.

\paragraph{Reconstructing the Mixed result.}
The four Verified rows in Table~\ref{tab:all-randomized} contribute 4, 51, 20 and 34 successes. With 150 episodes per task, the four-task mean equals $109/600=18.2\%$ after rounding. The same calculation gives $65/600=10.8\%$ for Unverified. In contrast, the rejected-only arm has 42, 45, 91 and 99 evaluable episodes. Pooling those trials would give the last two tasks more than twice the weight of the first. We therefore average the four rates:
\[
  \frac{1}{4}\left(\frac{3}{42}+\frac{7}{45}+
  \frac{2}{91}+\frac{1}{99}\right)=6.5\%\quad\text{(rounded).}
\]
The rejected-only result describes a different training set and a different evaluation sample. The comparison between Verified and Unverified holds both the per-source counts and the evaluation episodes fixed.

\clearpage
\subsection{Policy Gains Across Tasks and Settings}
\label{app:utility}

We reuse the six evaluations of each policy to ask how performance changes with the task and setting weights (Sec.~\ref{sec:mix}). Table~\ref{tab:utility-counts} reports matched counts. The \href{https://github.com/Suchenl/ManyWorlds/tree/8539d6cd21e6765adc85c6efa6dd81046be3843a/paper_results}{reproduction script} recomputes these comparisons and the human audit point estimates from aggregate counts.

\par\medskip
\noindent\begin{minipage}{\linewidth}
\captionsetup{type=table}
\caption{\textbf{Averaging across tasks hides two reversals on Hammer.} Each cell counts successes in 150 trials (50 test seeds for each of three training seeds). Totals use 900 trials per row. Shading identifies the screened arm. Background and Robot refer to new backgrounds and robot appearance.}
\label{tab:utility-counts}
\footnotesize
\renewcommand{\arraystretch}{1.13}
\setlength{\tabcolsep}{5pt}
\begin{tabularx}{\linewidth}{@{}l>{\raggedright\arraybackslash}Xrrrrrrr@{}}
\toprule
Task & Training set & Clean & Lighting & Strong light & Background & Robot & Mixed & Total \\
\midrule
\textbf{Hammer} & Unverified & 43 & 26 & 16 & 22 & 9 & 2 & 118 \\
 & 2D Aug & 45 & 41 & 37 & 4 & 0 & 2 & 129 \\
 & 2D Aug+ & 57 & 43 & 57 & 15 & 0 & 1 & 173 \\
\rowcolor{scaccentsoft!66!white} & \textbf{Verified} & 65 & 35 & 24 & 13 & 1 & 4 & 142 \\
\arrayrulecolor{scrule}\midrule\arrayrulecolor{black}
\textbf{Bell} & Unverified & 141 & 113 & 110 & 95 & 138 & 42 & 639 \\
 & 2D Aug & 124 & 103 & 83 & 34 & 107 & 5 & 456 \\
 & 2D Aug+ & 121 & 107 & 105 & 37 & 103 & 9 & 482 \\
\rowcolor{scaccentsoft!66!white} & \textbf{Verified} & 144 & 130 & 120 & 113 & 141 & 51 & 699 \\
\arrayrulecolor{scrule}\midrule\arrayrulecolor{black}
\textbf{Pot} & Unverified & 33 & 17 & 9 & 10 & 40 & 3 & 112 \\
 & 2D Aug & 103 & 80 & 39 & 4 & 94 & 0 & 320 \\
 & 2D Aug+ & 102 & 78 & 38 & 14 & 99 & 1 & 332 \\
\rowcolor{scaccentsoft!66!white} & \textbf{Verified} & 77 & 59 & 18 & 20 & 85 & 20 & 279 \\
\arrayrulecolor{scrule}\midrule\arrayrulecolor{black}
\textbf{Bottles} & Unverified & 32 & 34 & 37 & 33 & 29 & 18 & 183 \\
 & 2D Aug & 70 & 30 & 13 & 0 & 53 & 0 & 166 \\
 & 2D Aug+ & 68 & 41 & 27 & 6 & 54 & 2 & 198 \\
\rowcolor{scaccentsoft!66!white} & \textbf{Verified} & 53 & 49 & 50 & 38 & 36 & 34 & 260 \\
\bottomrule
\end{tabularx}
\end{minipage}\par

\paragraph{Reconstructing a gain.}
For each task and setting, subtract the control count from the Verified count, divide by 150 and weight the difference by the frequency of that task and setting in $w$ (Eq.~\ref{eq:learning-utility}). With equal weights, Verified has 1,380 successes against 1,052 for Unverified in 3,600 trials per arm. Against 2D Aug, $(1{,}380-1{,}071)/3{,}600$ gives a gain of 8.6 percentage points.

\paragraph{Sensitivity to the task mix.}
Against Unverified, Verified gains on 22 of the 24 task and setting combinations. The two reversals occur on Hammer with a new background or robot appearance. Omitting one task at a time leaves a mean gain of 6.0 to 11.3 points. Against 2D Aug+, Bell alone contributes 217 more successes. Without Bell the other three tasks together yield 22 fewer successes in 2,700 trials per arm. If we first average over settings for each task and training seed, Verified beats Unverified in 10 of 12 comparisons and 2D Aug+ in 5 of 12. These counts describe variation across the trained policies.

\paragraph{Sensitivity to the setting mix.}
Let $q$ be the combined weight of New background and Mixed, with settings equally weighted within each group and tasks equally weighted throughout. The estimated gain over 2D Aug+ becomes
\begin{equation}
\label{eq:mixture}
  \widehat{\Delta}_w=q\,\frac{208}{1200}-(1-q)\,\frac{13}{2400}.
\end{equation}
This gain changes sign at $q=1/33$. Without Bell, the corresponding estimate is $q(90/900)-(1-q)(112/1800)$ and changes sign at $q=28/73$. We chose the groups after seeing the outcomes. Mixed changes physics as well as appearance. Both estimates exclude costs.

\clearpage
\subsection{How Many Videos Can a Matched Control Replace?}
\label{app:selection}

The two training sets in Table~\ref{tab:selection-mix} share 400 generated videos. How much overlap would the selection rules alone imply? We use the candidate list and training set membership. We did not train any policies on the alternative selections below.

\paragraph{What we hold fixed.}
Each of the 184 demonstrations with candidates has six first attempts, two each for scene and lighting, one for material and one for distractors. The remaining 16 demonstrations have no candidates. For each source $s$, we require exactly the number $k_s$ of variants that passed screening. Uniformly drawing $k_s$ of six videos yields an expected overlap of $k_s^2/6$ on that source. Summing over the 184 sources gives 401.5, close to the observed 400. We then impose a second quota within each task, matching totals by family or by family and request variant. The variant specifies a request such as mild lighting. The size of the visible change can vary.

\paragraph{Computing the largest possible replacement.}
For candidate $i$, let $v_i$ indicate membership in Verified and $z_i$ indicate selection for a control. Write $s(i)$ for the source and $g(i)$ for the request group. For each task we minimize the number of shared videos,
\begin{equation}
\label{eq:selection-overlap}
  \min_{z_i\in\{0,1\}}\sum_i v_i z_i
  \quad\text{subject to}\quad
  \sum_{i:s(i)=s}z_i=k_s,\qquad
  \sum_{i:g(i)=g}z_i=\sum_{i:g(i)=g}v_i .
\end{equation}
We send $k_s$ units of flow from each source through its candidates to the request groups. Each candidate can carry one unit at cost $v_i$. The group totals constrain the incoming flow. Subtracting the minimum cost from $\sum_s k_s$ gives the maximum number of replacements. With only source quotas, we can instead count the smaller of the passing and failing sets for each source and sum across sources.

\par\medskip
\noindent\begin{minipage}{\linewidth}
\captionsetup{type=table}
\caption{\textbf{Matching request variants permits at most 77 replacements.} The observed column counts videos in Unverified but absent from Verified. The last three columns give separate maxima under progressively tighter constraints. Every column keeps the quota for each source.}
\label{tab:overlap}
\small
\setlength{\tabcolsep}{3.2pt}
\renewcommand{\arraystretch}{1.16}
\begin{tabularx}{\linewidth}{@{}Xrrrrrr@{}}
\toprule
& & & & \multicolumn{3}{c}{Maximum replacements} \\
\cmidrule(l){5-7}
Task & Pool & Per set & Observed & Source only & + Family & + Family and variant \\
\midrule
Hammer & 258 & 187 & 51 & 71 & 58 & 14 \\
Bell & 300 & 165 & 68 & 107 & 86 & 33 \\
Pot & 294 & 182 & 62 & 106 & 66 & 6 \\
Bottles & 252 & 91 & 44 & 75 & 62 & 24 \\
\midrule
\rowcolor{scaccentsoft!66!white}
\textbf{Total} & 1,104 & 625 & 225 & 359 & 272 & 77 \\
\bottomrule
\end{tabularx}
\end{minipage}\par

\paragraph{Why the choice of requests matters.}
On Pot, all 33 mild lighting edits pass, while all 34 strong scene edits fail. Matching the counts for those requests forces every selection to keep the first group and discard the second. Across tasks, any selection that matches the request variants must share at least 548 of 625 videos with Verified (Table~\ref{tab:overlap}). The identities can vary. Replacing $v_i$ by random costs in 32 runs gave overlaps of 565 to 580. These draws need not sample feasible sets uniformly.

Matching just the family totals would allow up to 272 replacements. A future training comparison could hold the frequency of scene edits fixed while varying which ones the policy sees. Differences in the mix of requests within each family would remain.

\clearpage
\subsection{Does a Three-Frame Shift Matter More During Grasping?}
\label{app:interaction-probe}
A bottle can rise before the gripper closes in an edited video. Would a policy learn less from a timing error during closure than from the same shift during approach? We isolated the timing change in the original RoboTwin Bottles demonstrations so that appearance stayed fixed.

\paragraph{What we shifted.}
We used the 50 original demonstrations, holding out the last one as in the policy loader. In each of the 49 training trajectories, we replaced ten consecutive head-camera frames at indices $t$ with frames at $t+3$. We kept the joint state at $t$ and the action target at $t+1$. Each policy saw a shift in just one phase. The control used aligned frames throughout.

We located the start of closure when either gripper first fell below 99\% open. The approach window began 16 frames before that point and the closure window one frame after it. We centered the lift interval on a 5\,cm rise in mean hand height after closure. For transport we chose the subsequent interval with the largest mean horizontal hand displacement. Each interval spans 13 frames including the shifted images. The hands held the bottles through the end of the task.

\paragraph{Paired evaluation.}
We trained five Diffusion Policies from scratch for 14,100 updates each with the same seed and online color and geometric augmentation. Each model faced the same 50 Clean initial states with matched diffusion noise seeds. Table~\ref{tab:interaction-probe} reports all five outcomes. The pixel differences measure the size of the visual change before augmentation.

\begin{table}[h]
\centering
\caption{\textbf{Local timing shifts on Bottles.} Each shift changes 490 training images. Pixel error averages absolute differences across channels and pixels on a 0 to 255 scale. Wins and losses count initial states where only one policy succeeded, relative to the aligned control.}
\label{tab:interaction-probe}
\begin{tabular*}{\linewidth}{@{\extracolsep{\fill}}lrrrr@{}}
\toprule
Shifted phase & Pixel error & Success & Wins & Losses \\
\midrule
None & 0.00 & 20/50 & & \\
Approach & 13.39 & 23/50 & 5 & 2 \\
Closure & 2.07 & 20/50 & 3 & 3 \\
Lift & 15.67 & 24/50 & 5 & 1 \\
Transport & 31.46 & 26/50 & 7 & 1 \\
\bottomrule
\end{tabular*}
\end{table}

Only the closure policy succeeded on four initial states and only the approach policy succeeded on seven. The difference was $-6$ percentage points, with a paired 95\% bootstrap interval from $-18$ to $+6$ over initial states. This interval omits variation across training runs. Equal shifts changed the images least during closure and most during transport. The window boundaries also introduce jumps in the video. These results leave the relative sensitivity to closure and approach unresolved.

\paragraph{When did contact begin?}
We separately examined the held-out simulator replays in App.~\ref{app:timing-audit}. Using gripper aperture and local optical flow near the fingers and object, we located the start of the longest sustained contact within three frames in only 3 of 26 trajectories. In one pick-and-place example, contact began at frame 80, the fingers reached half closure at 88 and sustained object motion began at 89.

Detecting a missing movement proved easier. We compared local image detail inside the source object masks against the replay, using the initial discrepancy as a reference. At the 99th percentile of normal calibration scores, this check flagged 59 of 63 object-freeze faults from 21 trajectories and 7 of 780 normal edits. We counted 45 unscorable normal edits in the denominator. This diagnostic requires source masks and played no role in release decisions.

\clearpage

\FloatBarrier
\section{Historical Ablations and Component Studies}
\label{app:checks}
Section~\ref{sec:ablations-main} summarizes the released-rule ablations; this section archives the broader historical and component studies.
\subsection{Verifier and Component Ablations}
\label{app:ablations}
Complementing Sec.~\ref{sec:mechanisms} and Table~\ref{tab:abl-main}, this subsection collects component, threshold, and pipeline ablations. Where an experiment replays an earlier development snapshot rather than the frozen v11 rule, the table caption notes the historical scope explicitly.

\begin{paperfloat}[!htbp]{table}{*}
\centering
\caption{\textbf{Pipeline ablations.} These are separate development studies of individual design choices, not a single controlled end-to-end comparison. Criteria and labels are historical and not human-calibrated. \cinote}
\label{tab:ablation}
\footnotesize
\setlength{\tabcolsep}{3pt}
\begin{tabularx}{\textwidth}{@{}>{\raggedright\arraybackslash}p{0.20\textwidth}>{\raggedright\arraybackslash}p{0.30\textwidth}>{\raggedright\arraybackslash}X@{}}
\toprule
\rowcolor{scpaper}
Choice & Alternative / failure mode & Effect \\
\midrule
Describe visible arms only & All arms described: unseen arm is drawn (Fig.~\ref{fig:ghost-arm}) & \nHiddenArm/\nRtSrc RoboTwin sources affected; same seed: ghost arm 4/5$\to$1/5; accepted by basic screening with motion rescue: \cival{2.8\%}{1.2}{5.4} (model labels); enabled in the extended-checks condition \\
Resample the seed & Trim long clips: failures are not length-driven & Trim 16$\to$22/41; two seeds 30/41; PCK corr.\ 0.23 across seeds \\
Gate the edit & Preservation only: copies of the source pass & 13/18 mild lighting edits unchanged; pilot 253$\to$230/304 \\
Robot-visibility rule & Ratio to source: rejects night edits of white sim scenes & dark renders kept if the robot is readable: 155/164 usable, 5/15 unusable \\
Tracker-ceiling PCK & Fixed PCK: rejects sources the tracker cannot follow & Pilot 63.5$\to$69.4\%; flipped units usable (6/6) \\
Realism prompt & ``Change only X'': keeps the CG look & Realism $+0.06$, fidelity unchanged (48 units) \\
Gate-only verifier & Full report metrics at release time & $1.7\times$ faster, 48/48 decisions identical \\
\bottomrule
\end{tabularx}

\end{paperfloat}

To separate the effects of screening from those of generation (Sec.~\ref{sec:mechanisms}), we first change the decision on fixed videos. We then vary how requests are made and judged. Table~\ref{tab:ablation} lists the ManyWorlds design choices found by inspecting renders. Production numbers come from the basic screening with motion rescue ablation snapshot of the \nFrame audit-frame requests (36{,}139 attempts; Table~\ref{tab:snapshots}), taken while 2{,}191 units still awaited the rescue VLM, so its release rates are lower bounds and differences between rules are what matter; the later the pre-start-state and final screening configurations (released; Sec.~\ref{sec:metrics}) were chosen on the development audit and tested on fresh samples (App.~\ref{app:human}), so these ablations describe the basic + rescue-era checks, not the released rule. Numbers on reference videos, model labels, and VLM re-scoring do not depend on the snapshot. Percentages carry 95\% Wilson intervals, AUROCs 1{,}000-sample bootstrap intervals.

\paragraph{Ablations against human labels.}
Table~\ref{tab:v10-dev} uses development-set model labels. Table~\ref{tab:abl-human} re-decides the fresh test 2 human-audit videos under each rule from their recorded check failures. Every check that fires in this sample contributes: removing any one raises the human-judged unusable share among accepted videos from 7.2\% to 9.0--11.0\%, and removing the motion check raises the action-incompatible share from 3.3\% to 11.8\%. A single-question $\kappa$ can mislead for a multi-criterion gate. Removing the edit check raises action-compatibility $\kappa$ from 0.56 to 0.74, because that check rejects videos whose actions are valid but whose edits are unfinished; yet it is the only check that catches them (it rejects 57.9\% of edits the reviewer marks as not done; without it, 3.8\%). The start-state check is likewise unrelated to action compatibility ($\kappa=0.00$ when used alone) and is calibrated against its own question (32.0\% precision, 88.9\% recall). Opus labels on 295 units move in the same direction for every removal. The historical basic and extended rules cannot be re-derived this way: their thresholds and rescue differ, and their decisions were not recorded for this sample.

\begin{table*}[!tbp]
\centering
\caption{\textbf{Historical verifier ablation.} Rows remove one check (top) or retain one check (bottom); results use the archived snapshot. All rates are percentages except the final column (accepted unusable videos / 29). EE: end-effector offsets; T-warp: time warps; gross: gross motion errors; model agreement compares gate and development labels. Edited-positive references lack edit scores, and usability labels are development-set model judgments.}
\label{tab:abl-verifier}
\footnotesize
\setlength{\tabcolsep}{2pt}
\begin{tabular}{@{}lccccccccc@{}}
\toprule
\rowcolor{scpaper}
Rule & Release & Pos. non-reject & EE off. & T-warp & Gross & Object & Model agr. & Usable kept & Unus.\ acc. \\
\midrule
Full rule & 71.3 & 94.2 & 30.8 & 58.3 & 60.0 & 6.9 & 83.3 & 80.2 & 2/29 \\
$-$ camera & 75.5 & 94.2 & 30.8 & 58.3 & 60.0 & 6.9 & 82.5 & 85.7 & 8/29 \\
$-$ motion & 83.7 & 94.2 & 6.7 & 8.3 & 8.9 & 6.0 & 86.7 & 84.6 & 2/29 \\
$-$ object & 71.6 & 100.0 & 28.3 & 53.9 & 58.9 & 0.9 & 85.0 & 82.4 & 2/29 \\
$-$ edit & 76.6 & 94.2 & 30.8 & 58.3 & 60.0 & 6.9 & 85.0 & 82.4 & 2/29 \\
$-$ exposure & 71.5 & 94.2 & 30.8 & 58.3 & 60.0 & 6.9 & 83.3 & 80.2 & 2/29 \\
$-$ rescue & 70.4 & 94.2 & 31.7 & 58.3 & 60.0 & 6.9 & 83.3 & 80.2 & 2/29 \\
\midrule
None (score file only) & 99.9 & 100.0 & 0.0 & 0.0 & 0.0 & 0.0 & 75.8 & 100.0 & 29/29 \\
Only camera & 90.2 & 100.0 & 0.0 & 0.0 & 0.0 & 0.0 & 90.0 & 90.1 & 3/29 \\
Only motion (+rescue) & 81.4 & 100.0 & 28.3 & 53.9 & 58.9 & 0.9 & 86.7 & 92.3 & 9/29 \\
Only object & 99.5 & 94.2 & 6.7 & 8.3 & 8.9 & 6.0 & 75.0 & 95.6 & 26/29 \\
Only edit & 94.2 & 100.0 & 0.0 & 0.0 & 0.0 & 0.0 & 73.3 & 95.6 & 28/29 \\
Only exposure & 99.5 & 100.0 & 0.0 & 0.0 & 0.0 & 0.0 & 75.8 & 100.0 & 29/29 \\
\bottomrule
\end{tabular}

\end{table*}

\begin{table*}[!tbp]
\centering
\caption{\textbf{Reference outcomes under verifier ablations.} Entries are percentages. Negative rows report rejection; the edited-positive row reports non-rejection, not edit-completion accuracy. Gripper-mistime references have no scores.}
\label{tab:abl-verifier-types}
\footnotesize
\setlength{\tabcolsep}{3pt}
\begin{tabular}{@{}lccccccc@{}}
\toprule
\rowcolor{scpaper}
Reference type ($n$) & Full rule & $-$ camera & $-$ motion & $-$ object & $-$ edit & $-$ exposure & $-$ rescue \\
\midrule
Edited positive (non-reject) (156) & 94.2 & 94.2 & 94.2 & 100.0 & 94.2 & 94.2 & 94.2 \\
ee offset (120) & 30.8 & 30.8 & 6.7 & 28.3 & 30.8 & 30.8 & 31.7 \\
time warp (180) & 58.3 & 58.3 & 8.3 & 53.9 & 58.3 & 58.3 & 58.3 \\
object delete (30) & 6.7 & 6.7 & 6.7 & 0.0 & 6.7 & 6.7 & 6.7 \\
object left behind (30) & 6.7 & 6.7 & 6.7 & 0.0 & 6.7 & 6.7 & 6.7 \\
object move (90) & 10.0 & 10.0 & 5.6 & 4.4 & 10.0 & 10.0 & 10.0 \\
object replace (30) & 10.0 & 10.0 & 10.0 & 0.0 & 10.0 & 10.0 & 10.0 \\
object scale (180) & 6.7 & 6.7 & 6.7 & 0.0 & 6.7 & 6.7 & 6.7 \\
object slide (90) & 3.3 & 3.3 & 3.3 & 0.0 & 3.3 & 3.3 & 3.3 \\
background warp (90) & 12.2 & 12.2 & 8.9 & 3.3 & 12.2 & 12.2 & 12.2 \\
control (44) & 9.1 & 9.1 & 9.1 & 0.0 & 9.1 & 9.1 & 9.1 \\
\bottomrule
\end{tabular}

\end{table*}

\begin{table*}[!tbp]
\centering
\caption{\textbf{Ablated verifier rules against human labels.} Each rule re-decides the same fresh test 2 videos from their recorded check failures (no seed retries are simulated); removing the start-state check reproduces the recorded pre-start-state decision on all 100 human-audited videos. Human columns use the primary reviewer and the frozen design weights ($n=100$); Opus columns use its 295 judged units. Release: weighted share of the audited frame accepted. Resid.: share of accepted videos the reference labels bad. $\kappa$ is measured against the stated question. Edit rej.: share of videos the reviewer marks as edit not done that the rule rejects. The object and exposure checks never fire in this sample, so removing them changes nothing and is omitted. Appendix~\ref{app:people} gives sampling uncertainty for agreement with the primary reviewer.}
\label{tab:abl-human}
\footnotesize
\setlength{\tabcolsep}{3pt}
\begin{tabular}{@{}lc cc ccc c cc@{}}
\toprule
\rowcolor{scpaper}
 & & \multicolumn{2}{c}{Human: action incomp.} & \multicolumn{3}{c}{Human: overall unusable} & Human: edit & \multicolumn{2}{c}{Opus: unusable} \\
\cmidrule(lr){3-4}\cmidrule(lr){5-7}\cmidrule(lr){8-8}\cmidrule(l){9-10}
\rowcolor{scpaper}
Rule & Release & $\kappa$ & Resid. & $\kappa$ & Resid. & Usable kept & Edit rej. & $\kappa$ & Resid. \\
\midrule
No screening & 100.0 & 0.00 & 23.9 & 0.00 & 21.3 & 100.0 & 0.0 & 0.00 & 34.3 \\
\textbf{Full screening} & \textbf{60.7} & \textbf{0.56} & \textbf{3.3} & \textbf{0.39} & \textbf{7.2} & \textbf{71.5} & \textbf{57.9} & \textbf{0.50} & \textbf{15.8} \\
\midrule
$-$ camera & 65.6 & 0.52 & 7.4 & 0.33 & 11.0 & 74.2 & 57.9 & 0.48 & 18.2 \\
$-$ motion & 66.5 & 0.39 & 11.8 & 0.38 & 9.8 & 76.3 & 57.9 & 0.42 & 21.6 \\
$-$ ghost & 62.8 & 0.50 & 6.6 & 0.32 & 10.4 & 71.5 & 57.9 & 0.45 & 18.7 \\
$-$ temporal & 65.8 & 0.54 & 6.6 & 0.33 & 10.9 & 74.5 & 57.9 & 0.44 & 18.7 \\
$-$ edit & 70.0 & 0.74 & 2.9 & 0.39 & 10.5 & 79.7 & 3.8 & 0.51 & 17.7 \\
$-$ start state & 64.8 & 0.59 & 4.6 & 0.38 & 9.0 & 75.0 & 54.0 & 0.44 & 19.3 \\
\midrule
Only camera & 89.7 & 0.39 & 17.4 & 0.23 & 17.8 & 93.7 & 0.0 & 0.21 & 29.9 \\
Only motion & 86.4 & 0.67 & 11.9 & 0.13 & 19.2 & 88.7 & 0.0 & 0.31 & 26.8 \\
Only temporal & 89.9 & 0.33 & 18.5 & 0.24 & 17.7 & 94.1 & 0.0 & 0.14 & 31.5 \\
Only edit & 90.6 & $-$0.16 & 26.3 & 0.07 & 20.3 & 91.9 & 54.0 & 0.04 & 33.4 \\
Only start state & 95.8 & 0.00 & 23.9 & 0.05 & 20.7 & 96.6 & 3.8 & 0.09 & 32.7 \\
\bottomrule
\end{tabular}
\end{table*}

\begin{figure*}[!tbp]
\centering
\includegraphics[width=\textwidth]{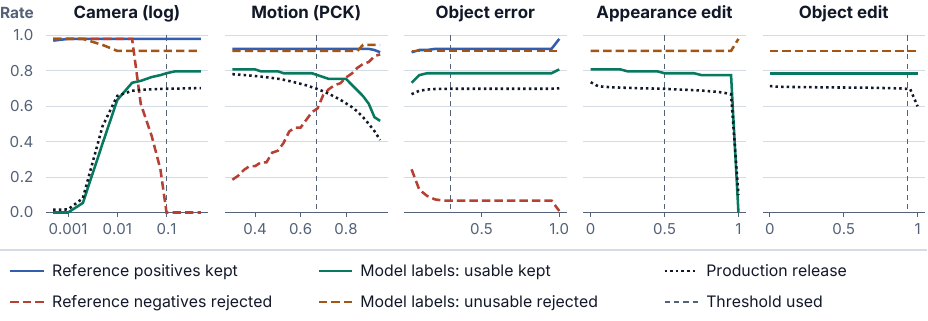}
\caption{\textbf{Threshold sensitivity.} Motion uses symmetric $\mathrm{PCK}_{0.03}$. Both edit checks use $p_{\mathrm{yes}}$.}
\label{fig:abl-thresholds}
\end{figure*}

\paragraph{Verifier checks.}
Do action-preservation and edit-completion checks contribute different production gates, and how much do the other bars matter? We drop one check from the release rule or keep only one (Tables~\ref{tab:abl-verifier}, \ref{tab:abl-verifier-types}) and move each bar with the others fixed (Fig.~\ref{fig:abl-thresholds}), on production units, reference videos, and the 120 model labels. A retrospective replay of the archived v8r attempt pool applies no QC, preservation-only, edit-only, and joint preservation-plus-edit arms with the established evaluator (Table~\ref{tab:qc-dual-condition}); its unit pool and attempt order are held fixed, though a gate can select a different retry.

Preservation-only checks reject 60\% of gross motion corruptions (8\,cm offsets and 0.3 time warps), while adding edit completion reduces production release from 76.8\% to 71.5\%. This is a release-rate effect, not independent evidence that the edit check detects edits: the synthetic references lack $p_{\mathrm{edit}}$ scores. Without the motion check, gross-error rejection falls from 60\% to 9\% and 12.4 points more production units are released; without the camera check, 8 instead of 2 of 29 unusable videos are accepted. On the 120 in-sample Claude Opus labels, the full rule accepts 2 of 29 labeled unusable videos, versus 8 with the camera check removed; these are not human judgments. The object check (0.3 points) and exposure floor (0.2) are nearly inactive in production, and the rescue releases 0.9 points more (pre-start-state drops it, App.~\ref{app:motion}).
\emph{Thresholds:} the motion bar sits where gross-error rejection still rises (36\%, 60\%, 78\% at 0.50, 0.67, 0.80) and before release falls steeply (77.0\%, 71.1\%, 62.9\%). At 0.30 the object check rejects edited positives (5.8\%) and unedited controls (9.1\%) about as often as object negatives (6.9\%), whose median errors (0.004--0.055) lie far below the bar, so it catches only gross failures; a bar of 0.10 doubles object-negative rejection (13.1\%) for 1.2 points of release. Edit scores are bimodal: release is flat for appearance bars between 0.3 and 0.9. A camera bar of 0.02 rejects all 320 synthetic geometric perturbations and the released 0.10 none, but 0.10 keeps 80\% instead of 75\% of usable videos with the same rejection of unusable ones (27 of 29). The start-state check (final rule) is measured on fresh test 2: 37 of 49 of its rejects are unusable under Opus (16 of 25 under GPT), and it removes 3.2 points of Opus action-invalid accepts for 6\% of the release and 3 of 91 usable model-labeled videos; it never fires on the reference videos, whose first frames are the source's.

All five checks stay (pre-start-state adds the ghost, temporal, and visibility checks, full screening the start state); the camera and object bars are loose by design and catch only failures visible to the eye, so the per-check operating points above, not AUROC, describe what the gate guarantees.

\begin{table}[!htbp]
\centering
\caption{\textbf{Two-condition verifier ablation} on a shared archived attempt pool. Unscored columns count units missing required check evidence; release rates are lower bounds. Rejected and accepted fractions retain their scored denominators. Development labels are not held out, and synthetic references do not independently validate the edit check. \cinote}
\label{tab:qc-dual-condition}
\footnotesize
\setlength{\tabcolsep}{3pt}
\begin{tabularx}{\linewidth}{@{}>{\raggedright\arraybackslash}p{0.25\columnwidth}>{\centering\arraybackslash}X>{\centering\arraybackslash}X>{\centering\arraybackslash}X>{\centering\arraybackslash}X>{\centering\arraybackslash}X@{}}
\toprule
\rowcolor{scpaper}
& & \multicolumn{2}{c}{\shortstack{Motion\\references}} & \multicolumn{2}{c}{\shortstack{Unusable\\model labels}} \\
\cmidrule(lr){3-4}\cmidrule(lr){5-6}
\rowcolor{scpaper}
Gate checks & Release (\%) & Rejected & Unscored & \makecell{Not\\rejected} & Unscored \\
\midrule
No QC & \cival{99.9}{99.9}{100.0} & 0/90 & 1 & 29/29 & 24 \\
Action preservation only & \cival{76.8}{76.0}{77.6} & 54/90 & 1 & 2/29 & 14 \\
Edit completion only & \cival{94.2}{93.9}{94.5} & 0/90 & 90 & 28/29 & 23 \\
Preservation + edit & \cival{71.5}{70.7}{72.3} & 54/90 & 36 & 2/29 & 14 \\
Full screen (+ exposure) & \cival{71.3}{70.5}{72.1} & 54/90 & 36 & 2/29 & 14 \\
\bottomrule
\end{tabularx}

\end{table}

\begin{table}[!t]
\centering
\caption{\textbf{Request-source ablation} under the historical screening rule. Adapted uses VLM-edited requests; fallback uses library text after a failed re-check; attempted is the intent-to-treat group. Object rows compare library choices with planner proposals. \cinote}
\label{tab:abl-request}
\footnotesize
\setlength{\tabcolsep}{3pt}
\begin{tabularx}{\linewidth}{@{}>{\raggedright\arraybackslash}X>{\raggedright\arraybackslash}X>{\centering\arraybackslash}X>{\centering\arraybackslash}X>{\centering\arraybackslash}X>{\centering\arraybackslash}X@{}}
\toprule
\rowcolor{scpaper}
Family & Request & $n$ & \makecell{Edit pass\\seed 0 (\%)} & $\bar p_{yes}$ & Released (\%) \\
\midrule
scene & library & 3,726 & \cival{98.2}{98}{99} & 0.98 & \cival{56.5}{55}{58} \\
 & adapted & 1,474 & \cival{97.5}{97}{98} & 0.97 & \cival{58.3}{56}{61} \\
 & fallback & 123 & \cival{99.2}{96}{100} & 0.99 & \cival{59.3}{51}{68} \\
\midrule
lighting & library & 3,726 & \cival{81.9}{81}{83} & 0.82 & \cival{62.1}{61}{64} \\
 & adapted & 1,449 & \cival{76.1}{74}{78} & 0.77 & \cival{58.1}{56}{61} \\
 & fallback & 148 & \cival{92.6}{87}{96} & 0.93 & \cival{70.9}{63}{78} \\
\midrule
material & library & 3,726 & \cival{97.1}{97}{98} & 0.97 & \cival{78.3}{77}{80} \\
 & adapted & 1,201 & \cival{95.2}{94}{96} & 0.95 & \cival{80.5}{78}{83} \\
 & fallback & 396 & \cival{96.7}{94}{98} & 0.97 & \cival{69.9}{65}{74} \\
\midrule
clutter & library & 3,726 & \cival{98.1}{98}{98} & 0.98 & \cival{78.3}{77}{80} \\
 & adapted & 1,342 & \cival{96.0}{95}{97} & 0.95 & \cival{79.4}{77}{82} \\
 & fallback & 255 & \cival{99.2}{97}{100} & 0.98 & \cival{73.3}{68}{78} \\
\midrule
robot appearance & library & 3,726 & \cival{97.2}{97}{98} & 0.97 & \cival{81.4}{80}{83} \\
 & adapted & 1,548 & \cival{96.3}{95}{97} & 0.96 & \cival{77.5}{75}{79} \\
 & fallback & 49 & \cival{100.0}{93}{100} & 1.00 & \cival{91.8}{81}{97} \\
\midrule
object & library & 3,304 & \cival{84.8}{84}{86} & 0.90 & \cival{74.5}{73}{76} \\
 & planner & 995 & \cival{81.4}{79}{84} & 0.90 & \cival{66.8}{64}{70} \\
\midrule
appearance (5) & library & 18,630 & \cival{94.5}{94}{95} & 0.94 & \cival{71.3}{71}{72} \\
 & adapted & 7,014 & \cival{92.1}{91}{93} & 0.92 & \cival{70.3}{69}{71} \\
 & fallback & 971 & \cival{97.2}{96}{98} & 0.97 & \cival{70.8}{68}{74} \\
 & attempted & 7,985 & \cival{92.7}{92}{93} & 0.92 & \cival{70.4}{69}{71} \\
\bottomrule
\end{tabularx}

\end{table}

\paragraph{Request source.}
Do VLM-adapted requests lower the release rate? 30\% of the appearance units are routed to adaptation by hash rank, which is quasi-random; 87.8\% of them are adapted and 12.2\% fall back to the library text after the deterministic re-check, so routed units versus library units is an intent-to-treat comparison (Table~\ref{tab:abl-request}).

The edit check passes 1.8 points less often (interval: $-2.4$ to $-1.1$), mostly for lighting (76.1\% vs.\ 81.9\%), where adapted requests name specific light sources that the judge confirms less often; release is unchanged ($-0.9$ points, interval from $-2.1$ to $+0.3$). The Proposer's object-swap plan is rejected for 692 of 1{,}687 sources (41\%: no candidate 448, synonym 197, blocked category 59; reasons overlap), and surviving swaps are released 7.7 points less often than color and material edits, confounded with the variant, since swaps are always the strong variant.

Adaptation does not detectably lower the release rate; its added variety is not measured.

\begin{table}[!htbp]
\centering
\caption{\textbf{Edit-check VLM swap} using the same frames, prompt, and thresholds. Production results use random seed-0 attempts. \cinote}
\label{tab:abl-vlm}
\footnotesize
\setlength{\tabcolsep}{3pt}
\begin{tabularx}{\linewidth}{@{}>{\hsize=1.7\hsize\raggedright\arraybackslash}X>{\hsize=0.86\hsize\centering\arraybackslash}X>{\hsize=0.86\hsize\centering\arraybackslash}X>{\hsize=0.86\hsize\centering\arraybackslash}X>{\hsize=0.86\hsize\centering\arraybackslash}X>{\hsize=0.86\hsize\centering\arraybackslash}X@{}}
\toprule
\rowcolor{scpaper}
Set & $n$ & Agree (\%) & $\kappa$ & \makecell{Qwen3-VL\\AUROC} & \makecell{Qwen3.8\\AUROC} \\
\midrule
model labels & 120 & 92.5 & 0.36 & \cival{0.49}{0.38}{0.61} & \cival{0.44}{0.33}{0.55} \\
other generators & 60 & 86.7 & 0.73 & \cival{0.62}{0.48}{0.77} & \cival{0.62}{0.47}{0.76} \\
object & 36 & 75.0 & 0.51 & \cival{0.93}{0.84}{1.00} & \cival{0.83}{0.67}{0.97} \\
production sample & 2000 & 90.3 & 0.51 & -- & -- \\
\bottomrule
\end{tabularx}

\end{table}

\begin{table}[!htbp]
\centering
\caption{\textbf{Number of side-by-side frame pairs} given to the edit check (Qwen3-VL-32B). Agreement and pass rates use production units.}
\label{tab:abl-k}
\footnotesize
\setlength{\tabcolsep}{3pt}
\begin{tabularx}{\linewidth}{@{}>{\centering\arraybackslash}X>{\centering\arraybackslash}X>{\centering\arraybackslash}X>{\centering\arraybackslash}X>{\centering\arraybackslash}X@{}}
\toprule
\rowcolor{scpaper}
$F$ & \makecell{Object\\AUROC} & \makecell{Model labels\\AUROC} & \makecell{Agreement with\\$F{=}6$ (\%)} & \makecell{Edit pass\\(\%)} \\
\midrule
2 & 0.91 & 0.44 & 96.5 & 89.8 \\
4 & 0.93 & 0.46 & 98.7 & 91.7 \\
6 & 0.93 & 0.49 & 100.0 & 92.0 \\
8 & 0.94 & 0.50 & 98.3 & 91.7 \\
12 & 0.94 & 0.53 & 98.5 & 91.5 \\
\bottomrule
\end{tabularx}

\end{table}

\paragraph{Edit judge.}
Is a stronger general VLM a better edit judge? Qwen3.8-27B (thinking off) replaces Qwen3-VL-32B with the same $F=6$ side-by-side frame pairs, prompt, and $p_{\mathrm{yes}}$ readout, on 36 object pilot units labeled for a visibly applied edit, the 120 model labels, 60 videos of other generators, and 2{,}000 random seed-0 production attempts (Table~\ref{tab:abl-vlm}); re-scoring 600 production units with Qwen3-VL-32B reproduces all 600 decisions (max.\ $|\Delta p_{\mathrm{yes}}|=0.031$).

Qwen3-VL-32B separates the edit labels better (AUROC 0.93 vs.\ 0.83; with $n=36$ the intervals overlap). At the frozen bars Qwen3.8-27B flips 7.5\% (interval: $6.5$ to $8.8$) of seed-0 release decisions, 141 of 151 from accepted to rejected, and lowers seed-0 acceptance from 66.3\% to 59.8\%; most flips are object edits (91 of 211 accepted become rejected), because it rarely reaches the 0.93 bar. With bars recalibrated to the same pass rates, 12.5\% of object and 3.3\% of appearance decisions still differ. The model labels and other generators judge whole-video usability, not the edit, so both models are near chance there.

The edit judge stays Qwen3-VL-32B; switching would need new edit labels and re-scoring every attempt. Qwen3.8-27B keeps the planning roles, whose outputs pass deterministic checks.

\paragraph{Frame pairs.}
We varied the number of frame pairs shown to the judge, using $F\in\{2,4,6,8,12\}$ pairs on the labeled sets and 600 production units (Table~\ref{tab:abl-k}).

$F=6$ is on the plateau: $F=4$ gives the same decision on 98.7\% of production units with two thirds of the image tokens, and $F=2$ loses two AUROC points. More frames help Qwen3.8-27B slightly (0.79 at $F=2$, 0.86 at $F=12$) but do not close its gap.

\begin{table}[!tbp]
\centering
\caption{\textbf{Sensitivity to reference-set size.} Motion thresholds are medians; their subscripts summarize 95\% intervals. Same cut gives the fraction retaining the full-data threshold. Motion thresholds are refit on random subsets while other pools remain fixed; release is measured on the production snapshot. Subscripts give the motion-threshold interval length; release subscripts give the absolute rate difference between the two threshold endpoints.}
\label{tab:abl-refsize}
\footnotesize
\setlength{\tabcolsep}{3pt}
\begin{tabularx}{\linewidth}{@{}>{\raggedright\arraybackslash}p{0.34\columnwidth}>{\centering\arraybackslash}X>{\centering\arraybackslash}X>{\centering\arraybackslash}X>{\centering\arraybackslash}X@{}}
\toprule
\rowcolor{scpaper}
Subsampled pool & $n$ & \makecell{Motion\\threshold} & \makecell{Same\\cut (\%)} & \makecell{Release\\(\%)} \\
\midrule
edited positives 50\% & 59 & \cival{0.670}{0.670}{0.670} & 100\% & \thresholdends{71.3}{71.3}{71.3} \\
edited positives 75\% & 88 & \cival{0.670}{0.670}{0.670} & 100\% & \thresholdends{71.3}{71.3}{71.3} \\
model-labeled usable videos 50\% & 38 & \cival{0.670}{0.479}{0.719} & 16\% & \thresholdends{71.3}{77.4}{68.7} \\
model-labeled usable videos 75\% & 56 & \cival{0.670}{0.654}{0.711} & 52\% & \thresholdends{71.3}{72.0}{69.2} \\
all pools (bootstrap) & 118 & \cival{0.670}{0.479}{0.719} & 17\% & \thresholdends{71.3}{77.4}{68.7} \\
\bottomrule
\end{tabularx}

\end{table}

\begin{table}[!tbp]
\centering
\caption{\textbf{Effect of seed retries} under the historical screening rule, measured on non-risky production units. A retry is rendered only if the unit has not yet passed. \cinote}
\label{tab:abl-retry}
\footnotesize
\setlength{\tabcolsep}{3pt}
\begin{tabularx}{\linewidth}{@{}>{\raggedright\arraybackslash}X>{\centering\arraybackslash}X>{\centering\arraybackslash}X>{\centering\arraybackslash}X>{\centering\arraybackslash}X@{}}
\toprule
\rowcolor{scpaper}
Attempts & Rendered & \makecell{Newly\\released} & \makecell{Released\\cumulative (\%)} & \makecell{Releases /\\attempts} \\
\midrule
seed 0 & 25,225 & 17,074 & \cival{67.7}{67}{68} & 0.68 \\
seed 1 & 5,185 & 1,262 & \cival{72.7}{72}{73} & 0.60 \\
seed 2 & 40 & 4 & \cival{72.7}{72}{73} & 0.60 \\
\bottomrule
\end{tabularx}

\end{table}

\paragraph{Reference-set size and threshold uncertainty.}
How uncertain is the motion bar, given small calibration pools? We re-freeze the bar with the same rule (App.~\ref{app:motion}) on random halves and three-quarters of one pool with the others fixed, and on bootstrap resamples of all pools, 500 draws each (Table~\ref{tab:abl-refsize}).

The edited positives never bind (all 118 pass at 0.67), so halving them leaves the bar unchanged; the bar is set by the 90\% pass constraint on the 75 usable labeled videos, and its bootstrap range (0.48--0.72) corresponds to 69--77\% production release.

This range is the threshold uncertainty of the release rate; more labeled generated videos, not more replays, would narrow it.

\paragraph{Seed retries.}
We tested retries on 25{,}225 non-risky production units. Only requests without a passing attempt were eligible (Table~\ref{tab:abl-retry}).

The first retry adds 5.0 points (67.7\% to 72.7\%); retried units are released at a third of the seed-0 rate (24\% vs.\ 68\%), so failures concentrate on hard sources, and a second retry releases 4 of 40 units. Seed 1 was rendered for 5{,}185 of the 8{,}151 units not released at seed 0, so the gain is a lower bound.

The first retry increased yield, but the 40 second retries do not establish whether a third seed is cost-effective.

\begin{table*}[!tbp]
\centering
\caption{\textbf{Release and rejection by family} under the historical screening rule. Rates are percentages of all requests, and check failures may overlap; ``unscored'' denotes a missing input, mostly the motion-rescue score. \cinote}
\label{tab:abl-family}
\footnotesize
\setlength{\tabcolsep}{3pt}
\begin{tabularx}{\linewidth}{@{}>{\raggedright\arraybackslash}X>{\centering\arraybackslash}X>{\centering\arraybackslash}X>{\centering\arraybackslash}X>{\centering\arraybackslash}X>{\centering\arraybackslash}X>{\centering\arraybackslash}X>{\centering\arraybackslash}X>{\centering\arraybackslash}X@{}}
\toprule
\rowcolor{scpaper}
Family & $n$ & Released & Camera & Motion & Object & Edit & Exposure & Unscored \\
\midrule
scene & 5,323 & \cival{57.1}{56}{58} & 33.0 & 27.3 & 0.4 & 1.3 & 0.0 & 4.9 \\
lighting & 5,323 & \cival{61.2}{60}{63} & 9.7 & 11.9 & 0.5 & 16.8 & 2.9 & 6.5 \\
material & 5,323 & \cival{78.2}{77}{79} & 9.1 & 8.5 & 0.4 & 2.1 & 0.2 & 6.0 \\
clutter & 5,323 & \cival{78.3}{77}{79} & 3.2 & 10.2 & 0.5 & 1.3 & 0.0 & 9.1 \\
robot appearance & 5,323 & \cival{80.3}{79}{81} & 2.3 & 3.1 & 0.5 & 2.1 & 0.0 & 13.6 \\
object & 4,299 & \cival{72.7}{71}{74} & 1.7 & 9.1 & 0.9 & 12.8 & 0.0 & 7.8 \\
\midrule
all & 30,914 & \cival{71.3}{71}{72} & 10.1 & 11.8 & 0.5 & 5.8 & 0.5 & 8.0 \\
\bottomrule
\end{tabularx}

\end{table*}

\paragraph{Release and rejection by family (historical snapshot).}
For each family, we measured the share of units whose selected attempt fails each check under the historical rescue rule (Table~\ref{tab:abl-family}; final frozen-rule family rates appear in Table~\ref{tab:family-gate}).

Release ranges from 57\% (scene) to 80\% (robot appearance). Scene edits fail mostly the camera check (33\%), because a new background makes the generator re-frame the view, and the motion check (27\%). Lighting fails mostly the edit check (17\%: slight tints are invisible) and causes 155 of 163 exposure rejections. Object edits fail the edit check at 13\%, at the 0.93 bar. Under the historical rescue rule, robot appearance has the most unscored units (14\%), because it lies outside the motion check's domain and its motion rejections wait for the rescue VLM.

\paragraph{Historical verifier-development snapshot.}
Table~\ref{tab:metric-validation} summarizes the earlier development study. On recoloring and relighting controls, an appearance-invariant metric should have AUROC near 0.5. We measured 0.63/0.53 for motion PCK, 0.53/0.60 for view error, and 0.52/0.49 for mean luma. Robot SSIM reached 0.63/0.77 and LPIPS 0.91/0.72, indicating sensitivity to appearance. We later recalibrated the checks for H3. The final rule uses one-way PCK as a fallback. The historical study reports its discrimination separately. This distinction matters when comparing Table~\ref{tab:metric-validation} with the release thresholds in Table~\ref{tab:thresholds}.
\begin{paperfloat}[!htbp]{table}{}
\centering
\caption{\textbf{Historical verifier-development snapshot.} This compact cross-metric summary overlaps current fault-specific validation and motion-score tables; it is not an independent evaluation or the frozen release rule. Reference AUROC compares edited positives with targeted broken references pooled over magnitudes (156 positives where defined; camera uses photometric/geometric perturbations from 40 real sources; motion targets 8\,cm end-effector offsets and 0.3 time warps). Model-label AUROC uses 120 generated videos and one model-based usability annotator (Claude Opus 5.5); these labels do not judge edit completion. The object-edit metric used 36 labeled renders; both edit checks reject 2 of 91 model-labeled usable videos. Values are diagnostic, not human-calibrated validity estimates.}
\label{tab:metric-validation}
\footnotesize
\setlength{\tabcolsep}{3pt}
\begin{tabularx}{\linewidth}{@{}>{\hsize=1.8\hsize\raggedright\arraybackslash}X>{\hsize=0.7333\hsize\centering\arraybackslash}X>{\hsize=0.7333\hsize\centering\arraybackslash}X>{\hsize=0.7333\hsize\centering\arraybackslash}X@{}}
\toprule
\rowcolor{scpaper}
Check / metric & \makecell{Reference\\AUROC $\uparrow$} & \makecell{Model-label\\AUROC $\uparrow$} & Gated \\
\midrule
Camera (SIFT / ECC) & 1.00 & 0.93 & Yes \\
Motion, symmetric PCK$_{0.03}$ & 0.99 & 0.88 & Yes \\
PCK$_{0.05}$ vs. source keypoints & 0.90 & 0.80 & No \\
Object trajectory & 0.87 & 0.74 & Yes \\
Edit, object (VLM) & -- & 0.93 & Yes \\
Edit, other (VLM) & -- & -- & Yes \\
Robot mask IoU & 0.65 & 0.75 & No \\
Contact F1 vs. source & 0.76 & 0.87 & No \\
Object rest stability / shape & 0.63 / 0.77 & 0.51 / 0.77 & No \\
Background drift & 0.98 & 0.63 & No \\
$Q_{\mathrm{fid}}$ & 0.89 & 0.32 & No \\
\midrule
\multicolumn{4}{@{}l}{\emph{Prior metrics reported for comparison}} \\
Source SSIM & 0.57 & 0.91 & No \\
Holistic VLM judge (robot) & -- & 0.50 & No \\
Sparse trajectory DTW~\cite{fan2026wowwoval} & 0.65 & 0.59 & No \\
\bottomrule
\end{tabularx}
\end{paperfloat}

\section{Generator Pilots and Multi-View Exploration}
\label{app:generators}
Sections~\ref{sec:motivation-inputs} and~\ref{sec:motivation-generators} draw on two independent design choices. We first changed the input while holding H3 fixed. We then compared four systems using the inputs each supports. We also document reproducibility limits and an exploratory multi-view study.
\subsection{What H3 Sees in the Paired Input Study}
\label{app:conditioning-route}
For each of 180 matched requests, we gave H3 the edit text and one of two videos (Table~\ref{tab:conditioning-route}). The recorded RGB video shows both the robot and its surroundings. The FK video projects the moving robot through the calibrated camera using the recorded trajectory. Both routes retain the original actions as labels. Neither supplies an action tensor to H3 or generates a new action sequence.

We measure robot-mask intersection over union against simulator ground truth and depth correlation in a ring around the robot. Qwen3-VL-32B judged the requested change and severe failures without seeing the input route. The pilot rule accepted 128 of 180 source-video edits and 5 of 180 FK edits. The paired difference was 68.3 percentage points (95\% bootstrap interval from 61.7 to 75.0). These figures describe the earlier model-assisted screen. The apparent interpenetrations mentioned in Sec.~\ref{sec:motivation-inputs} have no separate frequency estimate or 3D contact annotation.

\subsection{Four Generators on Shared Requests}
\label{app:rvbench-history}

This subsection expands the generator pilot in Sec.~\ref{sec:generator-choice} and main-paper Table~\ref{tab:generator-choice}. The source-video comparison used a common pool of 200 RoboCasa source/request units (149 source trajectories, five appearance families). Under the historical pilot gate, MiniMax-H3 passed both preservation and the model-judged edit check on 126/200 units (0.630), compared with 85/200 (0.425) for Cosmos-Transfer2.5; the paired H3-minus-Cosmos difference is 0.205 (95\% source-cluster bootstrap interval from 0.129 to 0.279). Cosmos has the higher preservation-only rate (170/200 vs. 134/200), but lower edit-check pass rate (103/200 vs. 185/200). These are system-level comparisons with model-native conditioning and a model-judged edit check; they do not isolate training effects or establish human-validated correctness. The accompanying PCK, object, contact, and style scores for the same four systems are in Table~\ref{tab:rvbench-generator-pilot}, and main-paper Fig.~\ref{fig:qual-compare} shows matched-request examples.

Figure~\ref{fig:generator-tradeoff} compares the gain in the real-style classifier score with the joint pass rate on these same requests. We used 40-step H3 in this pilot. Table~\ref{tab:throughput} compares that model with the four-step production model on a separate set of 72 requests.

A separate action-conditioned shared-floor comparison uses the same 118 units from 98 RoboCasa source trajectories. AnchorDream receives four views and the end-effector path, whereas Cosmos-Predict2 cannot read the robot rendering. The base PCK row and both PCK gains use 104 units; the H3-vs.-base paired mask-IoU gain uses 116 units with both masks. Other row means use their available cases. Paired deltas do not isolate a fine-tuning effect. This action-conditioned diagnostic is separate from the source-video track (Table~\ref{tab:samebase}).

\begin{table}[!tbp]
\centering
\caption{\textbf{Historical action-track shared-floor comparison.} All systems render 118 RoboCasa units (98 sources). Paired deltas are means over jointly scored units: $^{a}$the base PCK row and both PCK gains use 104 units; $^{b}$the H3-vs.-base mask-IoU gain uses 116 units with both masks.}
\label{tab:samebase}
\footnotesize
\setlength{\tabcolsep}{3pt}
\begin{tabularx}{\linewidth}{@{}>{\raggedright\arraybackslash}p{0.32\columnwidth}>{\centering\arraybackslash}X>{\centering\arraybackslash}X>{\centering\arraybackslash}X>{\centering\arraybackslash}X>{\centering\arraybackslash}X@{}}
\toprule
\rowcolor{scpaper}
Action track & PCK & \makecell{Mask\\IoU} & $Q_{\mathrm{fid}}$ & \makecell{Preserve\\rate} & \makecell{Joint\\pass} \\
\midrule
Cosmos-Predict2 (base) & 0.147$^{a}$ & 0.106 & 0.905 & 0.000 & 0.000 \\
AnchorDream (base + FT) & 0.744 & 0.359 & 0.093 & 0.381 & 0.017 \\
H3 (frozen) & 0.650 & 0.614 & 0.898 & 0.017 & 0.017 \\
\midrule
$\Delta_{\mathrm{AnchorDream-base}}$ & +0.611$^{a}$ & +0.254 & $-$0.812 & +0.381 & +0.017 \\
$\Delta_{\mathrm{H3-base}}$ & +0.533$^{a}$ & +0.507$^{b}$ & $-$0.007 & +0.017 & +0.017 \\
\bottomrule
\end{tabularx}
\end{table}

\begin{paperfloat}[!t]{table}{}
\centering
\caption{\textbf{Historical source-video generator pilot: motion, object, and style scores.} Same 200 RoboCasa source/request units, 149 trajectories, and five appearance families as Table~\ref{tab:generator-choice}, which reports the preservation/edit gate rates. PCK is PCK$_{0.05}$; $Q_{\mathrm{fid}}$ is a separate transfer score; $p_{\mathrm{real}}$ measures real-vs-simulator style, with $\Delta$ relative to the source. G/S/R: general video / sim-to-real / robot-trained systems. Input protocols differ, so this is not a causal architecture or training comparison. RoboTransfer uses a local wrapper. These pilot decisions predate the frozen release rule.}
\label{tab:rvbench-generator-pilot}
\footnotesize
\setlength{\tabcolsep}{3pt}
\begin{tabularx}{\linewidth}{@{}>{\hsize=1.9\hsize\raggedright\arraybackslash}X>{\hsize=0.85\hsize\centering\arraybackslash}X>{\hsize=0.85\hsize\centering\arraybackslash}X>{\hsize=0.85\hsize\centering\arraybackslash}X>{\hsize=0.85\hsize\centering\arraybackslash}X>{\hsize=0.85\hsize\centering\arraybackslash}X>{\hsize=0.85\hsize\centering\arraybackslash}X@{}}
\toprule
\rowcolor{scpaper}
Model & PCK & IoU & Contact & $Q_{\mathrm{fid}}$ & $p_{\mathrm{real}}$ & $\Delta p_{\mathrm{real}}$ \\
\midrule
MiniMax-H3, 40-step (G) & 0.71 & 0.64 & 0.71 & 0.86 & 0.16 & +0.13 \\
Wan2.1-VACE (G) & 0.79 & 0.69 & 0.73 & 0.55 & 0.50 & +0.47 \\
Cosmos-Transfer2.5 (S) & 0.78 & 0.70 & 0.80 & 0.47 & 0.38 & +0.35 \\
RoboTransfer wrapper (R) & 0.71 & 0.06 & 0.56 & 0.19 & 0.65 & +0.62 \\
\bottomrule
\end{tabularx}
\end{paperfloat}

\paragraph{Trimming versus resampling.} Long RoboTwin clips fail the keypoint check more often, which suggests trimming them: trimming $41$ such clips to $112$ frames raises the pass count from $16$ to $22$. Either of two generations of the full-length clip passes for $30$ of the $41$, so ManyWorlds keeps full trajectories and resamples. Gating every family on the edit check lowers the pilot pass count from $253$ to $230$ of $304$; in the dataset it removes mostly unchanged lighting edits (4{,}285$\to$3{,}383 under basic + rescue) and edits of the wrong target.

\paragraph{What the action-conditioned pilot can tell us.}
On the 118 requests in Table~\ref{tab:samebase}, AnchorDream and H3 have the same joint pass rate (1.7\%) despite different preservation rates (38.1\% and 1.7\%). AnchorDream has the higher keypoint score, while H3 has the higher mask overlap. Neither measure alone tells us whether the requested edit succeeded. These systems received different inputs. To isolate the effect of replacing the source video with a robot rendering, we use the 180 paired requests with H3 held fixed in App.~\ref{app:conditioning-route}. Both experiments ask whether a rendering fits a known trajectory. Testing a new command as in Sec.~\ref{sec:future} would require observing what happened after the intervention.

\subsection{External Engine Reproducibility and Applicability Audit}
\label{app:external-engine-audit}

For the scope comparison in Sec.~\ref{sec:generator-choice}, Table~\ref{tab:external-engine-audit} screens recent systems that explicitly augment robot demonstrations. The audit separates method scope from practical reproducibility: an absent checkpoint, annotation, or native input is reported as unavailable or not applicable, never as a low-quality result. The repositories and checkpoints were checked on 21 October 2026. We used only available implementations and model outputs.

\paragraph{Which inputs are available?}
For RoboRender we could supply the native inputs on a RoboTwin Piper microwave-opening episode. Its head camera recorded 113 frames at 16.67 fps with aligned simulator depth and robot segmentation. We ran the first 81 frames successfully. This establishes that inference runs on these inputs. We have no paired quality estimate for this system. For SRS the paper specifies source video, depth and a rewritten caption. Its public script lacks runtime assets and omits the reported velocity cache. Our Cosmos-Transfer results therefore apply only to the generator pilot. We could not score complete systems independently on matched sources and edits. A policy comparison would also require enough variants from each system to match the counts per source in Sec.~\ref{sec:policy-eval}.

\begin{table}[!ht]
\centering
\caption{\textbf{Public robot-augmentation engines differ sharply in scope and reproducibility.} Each row separates native scope and inputs, released implementation and assets, and the outcome in this paper. Running RoboRender on one example establishes feasibility only; we did not measure its quality on matched requests.}
\label{tab:external-engine-audit}
\footnotesize
\setlength{\tabcolsep}{4pt}
\renewcommand{\arraystretch}{1.08}
\begin{tabularx}{\textwidth}{@{}>{\raggedright\arraybackslash}p{0.185\textwidth}>{\raggedright\arraybackslash}X@{}}
\toprule
\rowcolor{scpaper}
Engine & Audited scope, released assets, and outcome \\
\midrule
\textbf{ReShoot}~\cite{kim2026reshoot} &
\textbf{Scope.} Real multi-camera demonstrations with synchronized state/action and edge-conditioned video generation.\newline
\textbf{Assets.} The paper describes a Wan2.2-T2V-A14B pipeline; the audit found no official runnable code or matching checkpoint.\newline
\textbf{Outcome.} Not compared, because no reproducibility package was identified. This is not a method failure. \\
\arrayrulecolor{scrule}\midrule\arrayrulecolor{black}
\textbf{RoboRender}~\cite{huang2026roborender} &
\textbf{Scope.} Simulation-to-real video transfer with per-view depth and RGB robot-mask videos, the task instruction, and an optional first-frame reference.\newline
\textbf{Assets.} Official inference code is public (commit \texttt{16850eb}). The official code with native depth/mask conditioning ran on an 81-frame RoboTwin source with the Control-specific checkpoint and LoRA.\newline
\textbf{Outcome.} Single-view canary succeeded (416$\times$240, 50 steps; 32.0\,s measured forward pass on one GPU). The edit request was not matched to our cached source output; no independent action/edit score. \\
\arrayrulecolor{scrule}\midrule\arrayrulecolor{black}
\textbf{RoboTransfer}~\cite{liu2025robotransfer}\newline
{\color{scmuted}Cached system} &
\textbf{Scope.} Geometry-conditioned robot video transfer using a reference image, metric depth, and surface normals; the model has no text input.\newline
\textbf{Assets.} The local adapter uses Qwen-Image-Edit-2511 to construct the edited first-frame reference, then conditions RoboTransfer on that reference and geometry. This is the benchmark wrapper, not the paper's exact reference-construction pipeline.\newline
\textbf{Outcome.} 1,521 successful source/request pairs overlap with cached raw H3 outputs (1,413 RoboCasa). A matched raw case is shown in Fig.~\ref{fig:robotransfer-cache-audit}; no independent quality score or full-paper reproduction is claimed. \\
\arrayrulecolor{scrule}\midrule\arrayrulecolor{black}
\textbf{RoboAug}~\cite{wang2026roboaug} &
\textbf{Scope.} Real robot HDF5 demonstrations with RGB/depth and task-specific annotated reference keyframes; segmentation and image-generation models support region editing.\newline
\textbf{Assets.} Public code covers visual region extraction and augmentation; its later policy-learning stage is not released. No matching annotated HDF5 episode is in the audited project data.\newline
\textbf{Outcome.} Not applicable to the available inputs in this run; no failed score is assigned. \\
\arrayrulecolor{scrule}\midrule\arrayrulecolor{black}
\textbf{Seeing Realism from Simulation}~\cite{hui2026seeingrealism} &
\textbf{Scope.} Simulation video, depth, caption, and rewritten prompt; Cosmos-Transfer 2.5 with Embed1/RDT-1B coreset selection.\newline
\textbf{Assets.} Repo \texttt{506c482}; Cosmos-Transfer2.5-2B weights are local. The release requires external captioning assets that were incomplete in the audited runtime, the launcher has empty inputs, and the released code lacks the paper's velocity cache. Paper: VideoChat2; code: VideoChat-Flash-Qwen2-7B.\newline
\textbf{Outcome.} Eligible simulation pipeline, but no complete and faithfully reproduced output was available at the audit. Using its underlying Cosmos backbone alone is not equivalent to the published end-to-end pipeline. \\
\arrayrulecolor{scrule}\midrule\arrayrulecolor{black}
\textbf{RoboEngine}~\cite{yuan2025roboengine} &
\textbf{Scope.} Frame-level robot segmentation and text-conditioned background generation.\newline
\textbf{Assets.} Public image augmentation code and checkpoint download are available.\newline
\textbf{Outcome.} Excluded from video-engine tracks because it lacks a temporally conditioned video protocol; framewise augmentation requires separate temporal evaluation. \\
\bottomrule
\end{tabularx}
\end{table}

\begin{figure*}[!t]
\centering
\includegraphics[width=\textwidth]{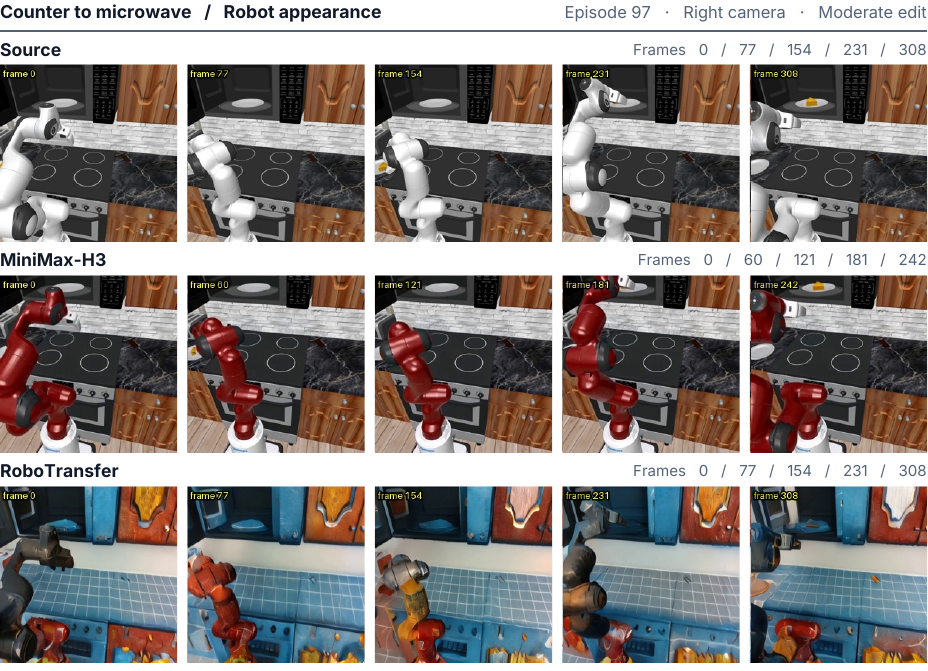}
\caption{\textbf{Cached raw outputs for one matched source and edit request.} Top: source sampled at frames 0, 77, 154, 231, and 308. Middle: raw MiniMax-H3 (RGB and text, 243 frames, 480$\times$480); bottom: local RoboTransfer wrapper (edited first frame, metric depth and normals, 309 frames, 384$\times$640), aligned to the nearest sampled source indices. This single case is illustrative and not a quality ranking.}
\label{fig:robotransfer-cache-audit}
\end{figure*}

\FloatBarrier
\paragraph{Cached outputs on shared requests.}
We matched 1,521 successful RoboTransfer runs to raw H3 outputs by source and request. Of these, 1,413 come from RoboCasa and the rest span 13 other tagged domains. H3 receives RGB video and text. Our local RoboTransfer wrapper receives a first-frame reference from Qwen-Image-Edit-2511, metric depth and surface normals, without text. The reference construction differs from the original paper. Figure~\ref{fig:robotransfer-cache-audit} shows one unfiltered pair at corresponding source frames. The outputs differ in length and resolution and we timed the systems on different hardware. This comparison cannot rank their quality or speed.

\FloatBarrier
\subsection{Multi-View Conditioning Exploration: Source-Robot Masks}
\label{app:robot-mask-multiview}

The released videos use a single view (Sec.~\ref{sec:dataset}). We also tested whether keeping the source robot pixels helps views agree. On 36 simulated cases (seed 42), the baseline warps known tokens using scene geometry and fills each view independently. The variant restores robot pixels using ground-truth segmentation and marks their tokens as known. We subtract the source-video floor from cross-view reprojection errors ($dE_x$ and the non-circular free-region measure $dEf_x$, lower is better). We also measure robot-edge normalized cross-correlation (NCC) and edit success with Qwen3.8-27B (higher is better). We include a joint generation baseline for comparison.

\begin{table}[!htbp]
\centering
\caption{\textbf{Source-robot mask ablation} on 36 simulated multi-view edits (one seed). The mask restores source robot pixels and makes their tokens known to H3.}
\label{tab:robot-mask-multiview}
\footnotesize
\setlength{\tabcolsep}{3pt}
\begin{tabularx}{\linewidth}{@{}>{\hsize=2.0\hsize\raggedright\arraybackslash}X>{\hsize=0.75\hsize\centering\arraybackslash}X>{\hsize=0.75\hsize\centering\arraybackslash}X>{\hsize=0.75\hsize\centering\arraybackslash}X>{\hsize=0.75\hsize\centering\arraybackslash}X@{}}
\toprule
\rowcolor{scpaper}
Condition & $dE_x\downarrow$ & $dEf_x\downarrow$ & NCC$\uparrow$ & Edit$\uparrow$ \\
\midrule
Warp + independent fill & 1.62 & 4.01 & 0.515 & 0.956 \\
\textbf{+ source robot pixels (GT mask)} & \textbf{1.41} & \textbf{3.64} & \textbf{0.696} & 0.948 \\
Consistency-oriented joint + SDEdit & 1.13 & 3.33 & 0.714 & 0.814 \\
\bottomrule
\end{tabularx}
\end{table}

Table~\ref{tab:robot-mask-multiview} reports the comparison: adding the robot mask raises NCC from 0.515 to 0.696 while retaining a similar edit-success score (0.948 vs. 0.956); the consistency-oriented joint configuration has slightly lower reprojection error but substantially lower edit score. The simulator comparison uses ground-truth masks; we separately test the estimated-mask path on real RH20T videos below (Table~\ref{tab:robot-mask-rh20t}).

\paragraph{Estimated masks on real robot videos.}
To test whether the mask path transfers beyond simulator annotations, we run the matched independent-fill baseline and estimated source-robot-mask variant on 12 synchronized RH20T cfg1 episodes, with scene, material, and lighting edits for each episode (36 paired cases, seed 42). Masks come from a Grounding-DINO + SAM~2.1 estimator prompted with ``robotic arm''; the same estimated masks define the robot region for both methods during scoring. We report paired changes (estimated-mask minus baseline) and 95\% episode-cluster bootstrap intervals. These intervals capture episode sampling uncertainty for this seed, not generation-seed variability.

\begin{table}[!htbp]
\centering
\caption{\textbf{Estimated robot-mask ablation on real RH20T videos.} Change is the paired estimated-mask minus no-mask difference; 95\% intervals bootstrap episodes (12 clusters). $\downarrow$: lower is better.}
\label{tab:robot-mask-rh20t}
\footnotesize
\setlength{\tabcolsep}{3pt}
\begin{tabularx}{\linewidth}{@{}>{\raggedright\arraybackslash}X>{\centering\arraybackslash}X>{\centering\arraybackslash}X@{}}
\toprule
\rowcolor{scpaper}
Outcome & Change & 95\% CI \\
\midrule
$dE_x$ (cross-view error)$\downarrow$ & +1.021 & [$-0.321$, $+3.181$] \\
$dEf_x$ (free-region error)$\downarrow$ & +0.013 & [$-0.694$, $+0.767$] \\
$bg\_dE$ (edit strength) & $-1.044$ & [$-1.634$, $-0.458$] \\
Robot-edge NCC in est.\ mask$^*$ & +0.282 & [$+0.234$, $+0.342$] \\
\bottomrule
\end{tabularx}
\end{table}

The estimated-mask variant does not establish a cross-view or free-region benefit: the $dE_x$ interval includes zero and its point estimate is worse, while $dEf_x$ is near zero. The $dE_x$ mean is strongly influenced by one episode (RH20T task 38, user 1, scene 1): its three paired changes average +11.88; excluding it, the mean over 33 cases is +0.034 (median $-0.018$). This sensitivity supports an inconclusive, rather than generally harmful, interpretation of the cross-view result. Background edit strength decreases by 1.044 points. Robot-edge NCC rises, but this score is diagnostic only because the estimated mask both conditions generation and defines the scoring region ($^*$). Visual inspection shows that masks generally follow the arm but include background in some views. RH20T has no pixel-level mask ground truth here, so this experiment tests the editing effect of estimated masks on real clips, not segmentation accuracy.

\paragraph{What the two views can test.}
For the streaming model proposed in Sec.~\ref{sec:future}, agreement on the visible robot is only one requirement. Consider the moment when a wrist camera loses sight of a bottle behind the fingers. The external view can still show the bottle slipping. A model should reproduce that displacement in the wrist view when the bottle reappears. The estimated-mask experiment illustrates why we would measure this on the object and the newly visible region separately from the robot edges.

\end{document}